\documentclass{article} %
\usepackage{iclr2027_conference,times}

\usepackage{etoolbox}
\makeatletter
\newcommand{\iclrpreprint}{%
  \iclrfinalcopy
  \patchcmd{\@maketitle}{Published as a conference paper at ICLR 2027}{OmniSeg - Preprint}{}%
    {\PackageError{omniseg}{Preprint header patch failed}{}}%
}
\makeatother

\iclrpreprint      %

\usepackage{amsmath,amsfonts,bm}

\newcommand{\captiona}{{\em (a)}}
\newcommand{\captionb}{{\em (b)}}

\def\eqref#1{equation~\ref{#1}}

\def\1{\bm{1}}

\DeclareMathAlphabet{\mathsfit}{\encodingdefault}{\sfdefault}{m}{sl}
\SetMathAlphabet{\mathsfit}{bold}{\encodingdefault}{\sfdefault}{bx}{n}

\DeclareMathOperator*{\argmax}{arg\,max}

\usepackage[utf8]{inputenc} %
\usepackage[T1]{fontenc}    %
\usepackage[colorlinks,allcolors=blue]{hyperref}       %
\usepackage{url}            %
\usepackage{booktabs}       %
\usepackage{amsfonts}       %
\usepackage{nicefrac}       %
\usepackage{microtype}      %
\usepackage{xcolor}         %
\usepackage{enumitem}

\usepackage{amsmath}
\usepackage{graphicx}
\usepackage{tabularx}
\usepackage{multirow}
\usepackage[table]{xcolor}
\usepackage{algorithm}
\usepackage{algpseudocode}
\usepackage{siunitx}
\usepackage{wrapfig}
\usepackage{caption}
\usepackage[capitalize,noabbrev]{cleveref}
\usepackage[dvipsnames]{xcolor}
\usepackage{overpic}

\usepackage{todonotes}
\usepackage{fontawesome5}   %

\crefname{section}{Section}{Sections}
\crefname{subsection}{Section}{Sections}
\crefname{equation}{Eq.}{Eqs.}
\crefname{figure}{Fig.}{Figs.}
\crefname{table}{Table}{Tables}
\crefname{appendix}{Appendix}{Appendices}
\makeatletter
\g@addto@macro\appendix{%
  \crefalias{section}{appendix}%
  \crefalias{subsection}{appendix}%
}
\makeatother

\DeclareMathOperator*{\Softmax}{Softmax}
\DeclareMathOperator{\Dice}{Dice}

\title{Local Attention Learns From Registration For In-Context Medical Image Segmentation}

\author{Arthur Ndoko$^{*1,2}$ \quad Maxellende Julienne$^{*2}$ \quad Clément Rambour$^{2}$ \\
\textbf{Mathieu De Craene}$^{1}$ \quad \textbf{Nicolas Thome}$^{2,3,4}$ \\
$^1$Dassault Systèmes, France \quad $^2$Sorbonne Université, CNRS, ISIR, F-75005 Paris, France \\
$^3$LLS, CNRS, Montreal, QC H2S 3H1 \quad $^4$Institut Universitaire de France (IUF) \\[0.6em]
{\color{blue}\faGlobe}~\href{https://maxellende.github.io/omniseg-universal-med-seg/}{\texttt{omniseg-universal-med-seg}} \quad \faGithub~\href{https://github.com/maxellende/omniseg}{\texttt{maxellende/omniseg}}
}

\begin{document}

\maketitle
{\renewcommand{\thefootnote}{\fnsymbol{footnote}}\footnotetext[1]{Equal contribution.}}

\begin{abstract}
In-Context Segmentation (ICS) uses a small set of annotated samples as a prompt and has proven to be a powerful paradigm for both domain and task generalization in medical image segmentation.
However, current ICS models often assume that the query image and the provided context are spatially aligned---a condition frequently unmet in real-world clinical scenarios.
This paper introduces OmniSeg, a novel ICS model that dynamically aligns context and query representations, with two core contributions: SpotBlock, a new module combining spatial and contextual dense attention, and a deep registration scheme that supervises this attention with a registration loss. 
Our method better leverages the context set, which is crucial for out-of-distribution scenarios, and thus achieves strong generalization.
OmniSeg significantly outperforms state-of-the-art ICS methods, yielding an average gain of 9.8 Dice points against the best baseline across 10 held-out datasets. 
Our approach paves the way for a new generation of spatially-aware ICS models. 
Source code is available at \href{https://github.com/maxellende/omniseg}{\texttt{github.com/maxellende/omniseg}}; model weights will be released soon. \end{abstract}

\section{Introduction}

Medical image segmentation is a cornerstone of deep learning in healthcare.
However, clinical deployment is often hampered by poor generalization across acquisition centers and the scarcity of expert annotations. To address these hurdles,
\textit{universal} segmentation models have recently emerged. 
By training on diverse, aggregated datasets, these models generalize to a wide array of target classes and modalities, even in low-shot settings. 
They thus provide robust results in data-scarce scenarios and can significantly accelerate medical image annotation within semi-automatic workflows.

Because they are not tied to a fixed label set, they must be instructed on what to segment in a given image. 
Therefore, different categories of universal models can be defined based on the modality of the prompt conditioning the segmentation task:
spatial prompts (scribbles, clicks, etc.) around the target object for interactive models \citep{maSegmentAnythingMedical2024, wongScribblePrompt2024, isensee2025nninteractiveredefining3dpromptable},
a textual description of the task for text-guided models \citep{SAT2025,rokuss2026voxtell},
or examples of the expected segmentation results on a subset of images for in-context segmentation (ICS) models.  

\begin{figure}[t]
    \centering
    \small
    \begin{overpic}[height=0.42\linewidth]{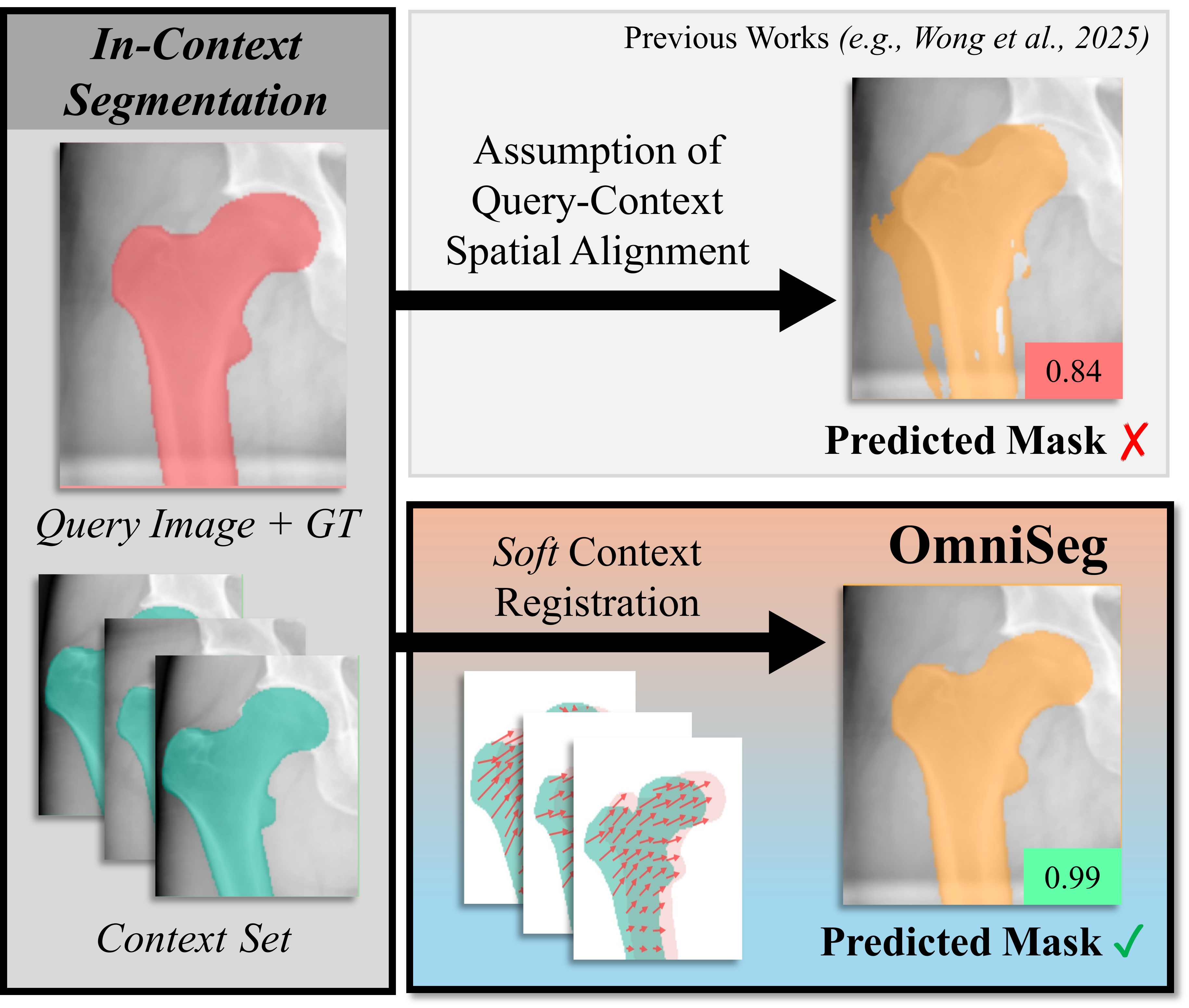}
        \put(-7,0){\captiona}
    \end{overpic}
    \begin{overpic}[height=0.42\linewidth]{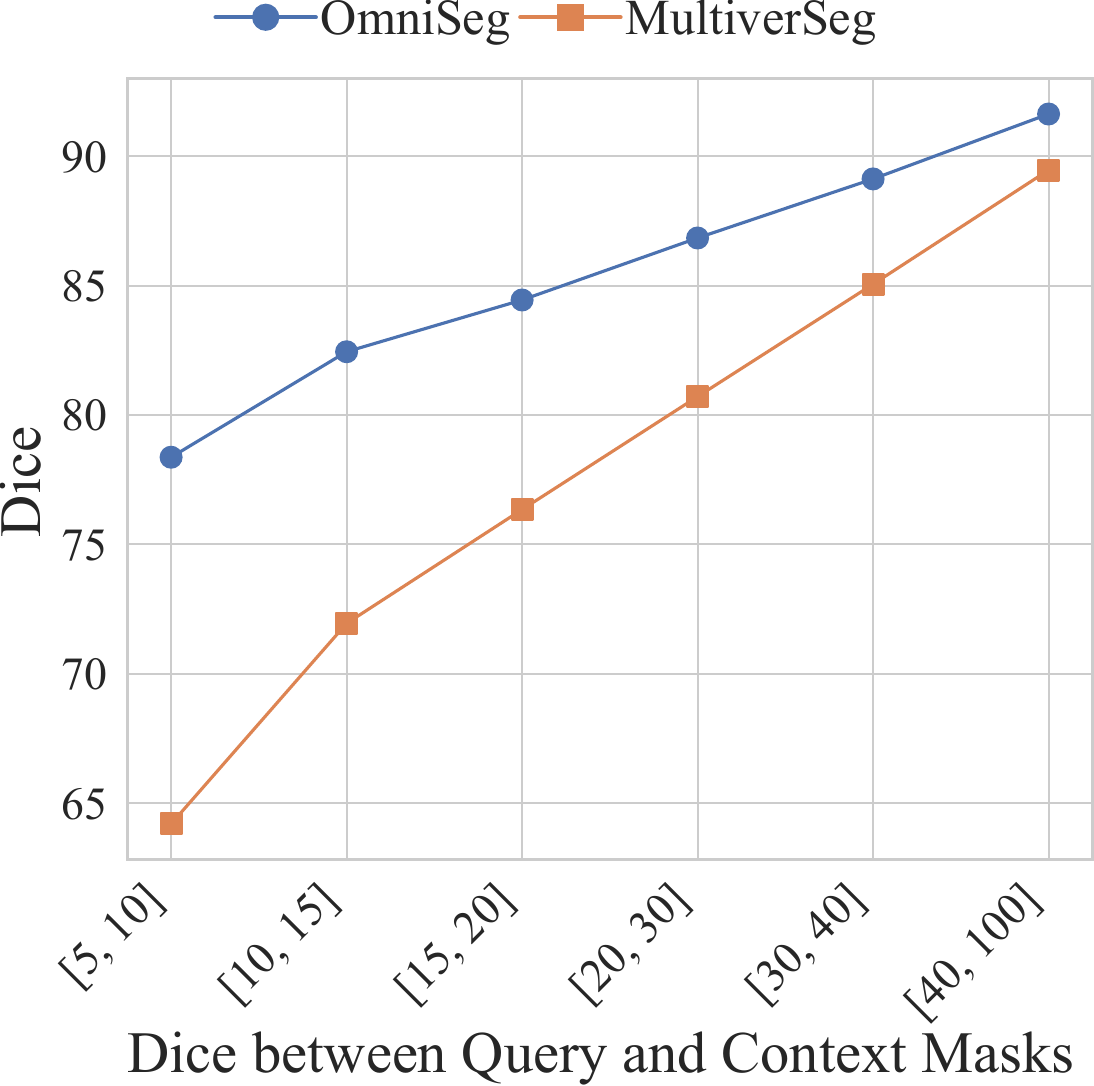}
        \put(0,0){\captionb}
    \end{overpic}
    \vspace{-0.1cm}
    \caption{ \textbf{In-context segmentation robust to query-context spatial misalignment.} \captiona\ We propose a new in-context segmentation model,
    using a soft registration mechanism supervised in a deep manner, yielding few-shot segmentation that is more robust to misalignment between context and query.
    \captionb\ Evaluated on a large and diverse test set, the performance gain of our method over MultiverSeg \citep{wong2025multiverseg} increases as the spatial misalignment between the context set and the query grows.}
    \label{fig:teaser}
    \vspace{-0.1cm}
\end{figure}

UniverSeg~\citep{butoi2023universeg}, MultiverSeg~\citep{wong2025multiverseg} or Tyche~\citep{Rakic_2024_CVPR} are successful two-dimensional ICS models able to generalize to unseen and diverse segmentation tasks.
They are based on a convolutional mechanism, the \textit{CrossBlock}, which fuses the features of the query image and context set at different scales of a U-shaped network. 
These ICS approaches assume that the query image and the context set of segmentation samples are spatially aligned and fuse them
in a pixel-wise fashion. 
However, this assumption is commonly violated in real conditions, as illustrated in \cref{fig:teaser} for hip segmentation in X-rays:
the misalignment between the three context masks and the query makes MultiverSeg inaccurate. 
Moreover, the context features are aggregated through simple averaging, disregarding the observation substantiated by \citet{Gao_2025_CVPR} that a \textit{good} context is better than a \textit{large} context. 

We propose OmniSeg, an ICS framework that registers context representations onto the query while spotting the most relevant information across the context.
As shown in \cref{fig:teaser}\captiona, OmniSeg infers displacement fields registering the context masks onto the query, 
enabling the fusion of similar semantic structures and the aggregation of relevant information from the context set.
As shown in \cref{fig:teaser}\captionb, OmniSeg's advantage over MultiverSeg increases with spatial misalignment. 
We make the following contributions:

\begin{itemize}[leftmargin=*]
\item We introduce SpotBlock, a new module fusing query and context features (\cref{sec:spotblock}). 
This module combines two dense attention mechanisms, first across local neighborhoods, then across the context examples.
On the one hand, the local attention relaxes the constraints of spatial alignment between query image and context examples.
On the other hand, dense context pooling enables the model to better leverage relevant signals relative to the query from the context set.
\item SpotBlock induces a Displacement Vector Field (DVF) approximating the spatial mapping between query and context feature maps, see red arrows in \cref{fig:teaser}.
To explicitly drive registration during training, we design a proxy for the unknown target DVF using an alignment loss based on segmentation masks (\cref{sec:supervision}).
We provide an analytical derivation demonstrating that this supervision has a dense contrastive effect on the query's representation learning,
supporting a collaboration between alignment and segmentation objectives.
\item We assemble a large and diverse dataset for universal medical ICS with a total of 1.8 million
image-mask pairs covering 8 medical imaging modalities. Extensive experiments reported in \cref{sec:expe} show that OmniSeg
clearly surpasses current state-of-the-art models. We validate our architectural and supervision contributions through a comprehensive ablation study.
OmniSeg remains effective with small context sizes and transfers particularly well to unseen tasks and domains.
\end{itemize}

\section{Related works}
\paragraph{Medical image segmentation} has evolved from U-Net~\citep{ronneberger2015u} and hybrid ConvNet-Transformer architectures~\citep{CHEN2024103280, Petit21, swinunet} to foundation models such as
SAM~\citep{kirillov2023segment} and its medical adaptations~\citep{maSegmentAnythingMedical2024, ma2025medsam2segment3dmedical},
which enable broad anatomical coverage but remain dependent on ambiguity-prone human annotations or interactions.
These models also fail to generalize across diverse tasks.

\paragraph{In-context segmentation (ICS) for medical images} can be organized into three families.
\textit{Prototype-based methods}~\citep{Wang_2019_ICCV, 9709261, cuttano2026insid3, sun2026trainingfreeCD} match class prototypes against query features but collapse spatial structure into compact representations.
\textit{Atlas-based methods}~\citep{Ding2020CrossModality, zhang2025atlassegfm,9842340} register an annotated reference onto the query, preserving spatial structure but depending on a separate registration step.
Recently, UniverSeg~\citep{butoi2023universeg} established a foundational framework:
a single in-context model can generalize to unseen medical segmentation tasks without task-specific fine-tuning, extending few-shot segmentation to universal segmentation.
It initiated the \textit{fusion-based methods} category, where models densely combine context and query features at multiple scales:
UniverSeg introduced the CrossBlock for this purpose within a U-shaped network, extended by MultiverSeg~\citep{wong2025multiverseg} and Tyche~\citep{Rakic_2024_CVPR}.
Other works augment ICS with generative objectives~\citep{wang2023seggptsegmentingcontext, Czolbe_2023_CVPR, hu2025neuroverse3d}, retrieval~\citep{Gao_2025_CVPR},
prompt conditioning~\citep{wuOnePromptSegmentAll2024}, or unified learning paradigms such as UniMedSeg~\citep{li2026unimedsegunifiedincontextlearning} or K-Prism~\citep{guo2025kprismknowledgeguidedpromptintegrated}.
These methods typically assume spatial alignment between query and context, moreover, they consider context examples as equally relevant, two assumptions commonly violated in practice.

\paragraph{Registration and query--context alignment.}
Registration has long been used to transfer labels from a few annotated images.
Atlas-based methods align a reference to the query with a separate registration module, either to propagate labels directly~\citep{Ding2020CrossModality} or to synthesize pseudo-labeled data for training task-specific models~\citep{9842340}. Other few-shot approaches avoid registration altogether~\citep{zhou2025efsmedseg}.
Closer to our setting, \citet{li2023crossinstitution} align support and query features before prototype comparison with a single global affine transform, supervised by base-class segmentations within one anatomical domain.
Recent ICS works handle query--context misalignment with external test-time procedures, such as atlas registration as a prompting step for foundation models~\citep{zhang2025atlassegfm} or cycle-consistent prompt optimization~\citep{hu2025ccv}.
COVER~\citep{He_2025_ICCV} learns features invariant to spatial transformations by supervising closed-form displacement fields computed from the feature maps of two augmented views of the \textit{same} image.
Our method is inspired by COVER, adapting the encoder, decoder and skip connections to register \textit{different} images in ICS, and adding a mask-based loss as a proxy for the unknown DVF.
OmniSeg thus integrates registration into universal ICS as an attention-induced, end-to-end learned component of the fusion blocks, rather than a separate model or preprocessing step.
 
\section{Method}\label{sec:method}

\paragraph{Problem setup}
An in-context segmentation (ICS) model \(f_\theta\) is trained on diverse datasets, i.e., image-mask pairs \(\Omega = \{(x,y)\}\) across multiple medical segmentation tasks \(\mathcal{T} = \{(\mathrm{modality}, \mathrm{axis}, \mathrm{target})\}\), to achieve task-agnostic generalization. 
At inference, the segmentation task \(t \in \mathcal{T}\) to perform is specified through a context set \(\mathcal{C}^t = \{(x_i^{\mathcal{C}}, y_i^{\mathcal{C}})\}_{i\in[1,S]} \subset \Omega^t\), and the segmentation of a query image \(x\) is given by \(\hat{y} = f_\theta(x, \mathcal{C}^t)\). 

However, context and query are often spatially misaligned, making it difficult for state-of-the-art ICS methods to transfer spatial information
specified by the context masks (see \cref{fig:teaser}). 
To overcome this, we introduce a new in-context architecture (\cref{sec:spotblock})
and supervision scheme (\cref{sec:supervision}) that register context and query in feature space. %
\paragraph{OmniSeg leverages \textit{soft} registration}\label{sec:omniseg}

\begin{figure}
    \centering
    \small
    \includegraphics[width=\linewidth]{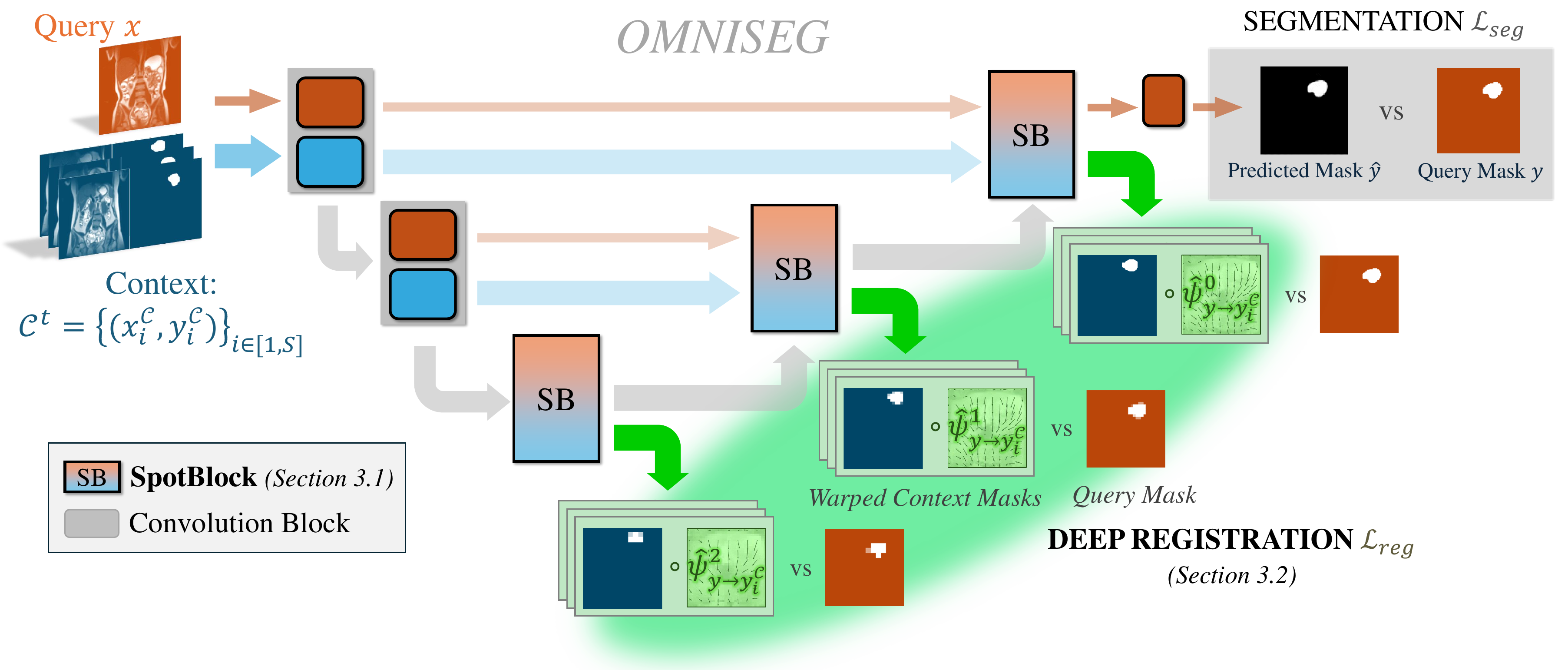}
    \vspace{-0.5cm}
    \caption{\textbf{OmniSeg overview}. Our U-shaped model takes as input a query image and a context set \(\mathcal{C}^t = \{(x_i^{\mathcal{C}}, y_i^{\mathcal{C}})\}_{i\in[1,S]}\) of image/mask pairs prompting the segmentation task.
    After feature extraction via a two-branch convolutional encoder, the decoder fuses the context and query representations using SpotBlocks, which apply successive neighbor-wise and context-wise attentions (\cref{sec:spotblock}).
    Each SpotBlock induces a DVF that registers context features onto the query grid.
    We employ deep supervision to explicitly support registration via \(\mathcal{L}_{\mathrm{reg}}\).
    We show in \cref{sec:supervision} that \(\mathcal{L}_{\mathrm{reg}}\) complements the segmentation loss \(\mathcal{L}_{\mathrm{seg}}\) for ICS.}
    \label{fig:archi}
    \vspace{-0.2cm}
\end{figure}

\Cref{fig:archi} gives an overview of OmniSeg. 
We adopt a U-shaped layout with a two-branch convolutional encoder which separately computes context and query dense representations. 
The bottleneck and decoder fuse context and query features through a succession of \textit{SpotBlocks},
a new module presented in \cref{sec:spotblock}. 
At each decoder level, the SpotBlock modules perform dense local attention between query and context features, both spatially and across the context set.
This dual mechanism provides robustness to spatial misalignment via soft registration while selecting relevant information from the context.

Each SpotBlock computes registration DVFs between the query and the context,
which are used to warp the context features passed through the skip connections. During training, we explicitly supervise the DVFs.
Since the target DVF is unknown, we use a sparse registration proxy loss, \(\mathcal{L}_{\mathrm{reg}}\), based on the alignment of segmentation masks.
Importantly, we propose a deep supervision scheme that applies \(\mathcal{L}_{\mathrm{reg}}\) at each level of the decoder.
A complete description of OmniSeg's architecture is provided in \cref{sec:oms_detail}.

\subsection{SpotBlock}\label{sec:spotblock}
\begin{figure}[ht]
    \centering\includegraphics[width=\linewidth]{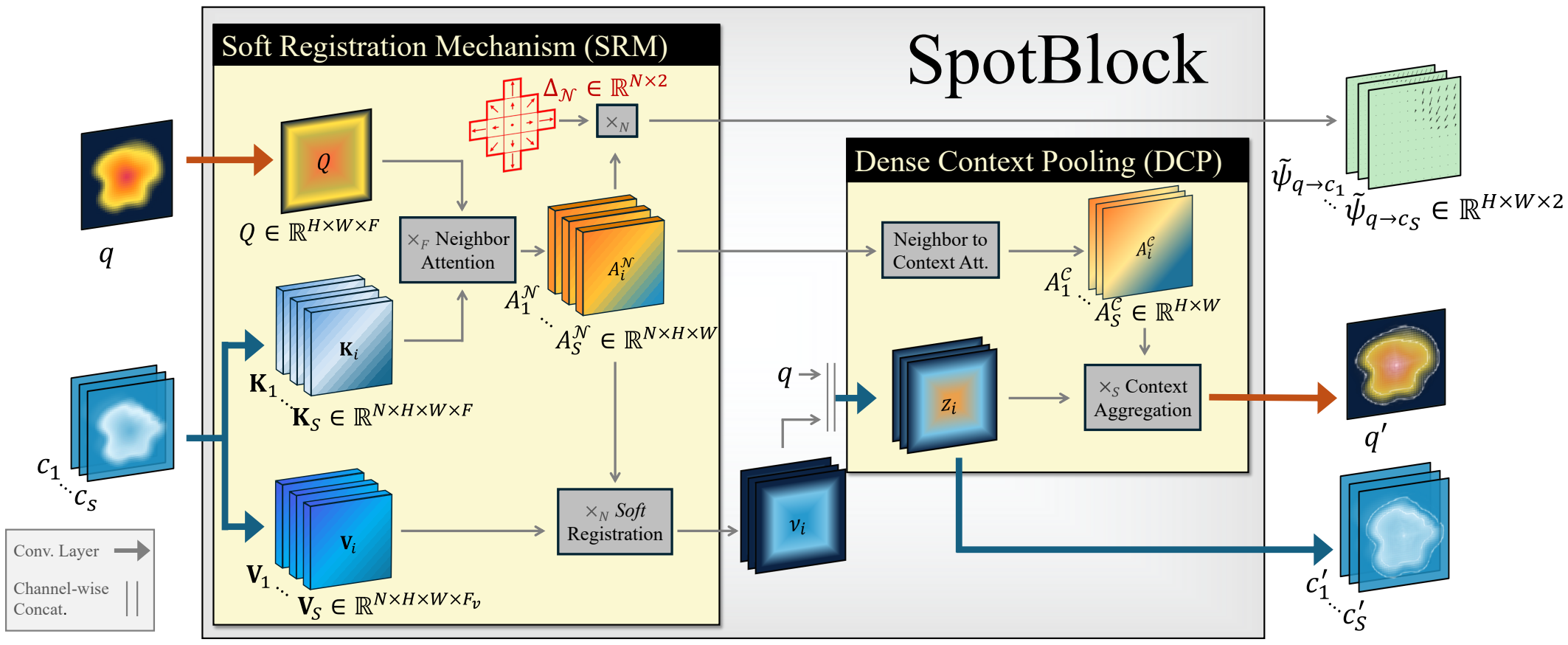}
    \small
\caption{\textbf{Overview of the SpotBlock}. First, the Soft Registration Mechanism (SRM) registers each
context feature map \(c_i\) for \(i=1,\dots, S\) onto the query feature map \(q\) through neighbor-wise cross-attention,
giving \(\nu_i\) (\cref{eq:soft_registration}). This translates into applying a DVF \(\tilde{\psi}_{q \rightarrow c_i}\) (\cref{eq:pullback_dvf}),
which we supervise at each SpotBlock with \(\mathcal{L}_{\mathrm{reg}}\) (\cref{sec:supervision}).
To select relevant registered context information, we perform Dense Context Pooling on fused query-context features \(Z_i\)
using context attention maps \(A^\mathcal{C}\) (\cref{eq:dcp}).}
    \label{fig:spotblock_simple}
    \vspace{-0.2cm}
\end{figure}

ICS models must handle spatial and contextual information effectively. 
The way the context is aggregated and combined with query features is key to segmentation performance. 
We therefore propose a \textit{Soft Registration Mechanism} (SRM) that matches features from the same anatomical region and avoids mixing unrelated information.
To efficiently aggregate context samples, we introduce a \textit{Dense Context Pooling} (DCP) mechanism that fetches, per pixel, the best features across the context set. 
SRM and DCP enable the model to better benefit from the context information, which is crucial in out-of-distribution scenarios where the model cannot solely rely on knowledge of seen tasks.
As shown in \cref{fig:spotblock_simple}, the combination of spatial and contextual re-embedding via SRM followed by DCP constitutes our proposed module: SpotBlock.
SpotBlock takes as input a query feature map \(q\) and a set of \(S\) context feature maps \(C=\{c_i\}_{i \in[1,S]}\)
and outputs fused versions of these feature maps \((q^\prime, C^\prime)\).

\paragraph{Soft Registration Mechanism (SRM)}\label{sec:srm}

SRM pulls local context features toward corresponding pixel locations in the query by applying neighbor-wise cross-attention between query and context features.
This can be interpreted as \textit{softly} registering the query and context representations.
First, convolution layers are applied to extract the query \(Q \in \mathbb{R}^{H \times W \times F}\) feature maps from \(q\) along with the keys \(K_i \in \mathbb{R}^{H \times W \times F}\)
and values \(V_i \in \mathbb{R}^{ H \times W \times F_\nu}\) from each \(c_i\). \(Q\) and \(K_i\) are then \(\ell_2\)-normalized.
We define \(\Delta_{\mathcal{N}} = \{\Delta_j, j\in[1,N]\} \in \mathbb{R}^{N\times2}\) as the set of offsets from the center of the neighborhood \(\mathcal{N}\).
We construct a key matrix \(\mathbf{K}_i\in \mathbb{R}^{N\times H \times W \times F}\) and a value matrix \(\mathbf{V}_i \in \mathbb{R}^{N\times  H \times W \times F_\nu}\) that replicate \(K_i\) and \(V_i\), respectively, with an offset of \(\Delta_j\), for all \(j \in [1,N]\).
We define the dense neighbor attention map \(A^{\mathcal{N}}_i\) as:
\begin{equation}\label{eq:match_func}
    A^{\mathcal{N}}_{i} = \Softmax_N\left(\frac{Q \times_F \mathbf{K}_i}{T} \right) \quad \in \mathbb{R}^{N \times H \times W}
\end{equation}
where \(\times_F\) denotes tensor contraction along the feature dimension, and \(\times_N\) and \(\Softmax_N\) denote contraction and softmax along the neighbor dimension (see \cref{sec:sb_details}).
\(T\) is a fixed temperature hyperparameter. Finally, the registered context feature maps \(\nu_i\) are obtained as the output of the dense local cross-attention:
\begin{equation}
    \nu_i = A^{\mathcal{N}}_{i} \times_N \mathbf{V}_i \quad \in \mathbb{R}^{ H \times W \times F_\nu}
    \label{eq:soft_registration} 
\end{equation}

\paragraph{Soft registration emerges from local attention}
The soft registration in \cref{eq:soft_registration} can be reinterpreted as computing a registration DVF from the query to each context sample \(i\).
The resulting DVF from the query feature map \(q\) to the context feature map \(c_i\) is given by:
\begin{align}
    \tilde{\psi}_{q \rightarrow c_i} &= A^{\mathcal{N}}_{i} \times_N \Delta_\mathcal{N} \quad \in \mathbb{R}^{H \times W \times 2}.
    \label{eq:pullback_dvf}   
\end{align}
Note that this DVF, when applied to the context feature maps, approximates the effect of the SRM, i.e.,
\(\nu_i[p] \approx V_i[p+\tilde{\psi}_{q \rightarrow c_i}[p]]\). 
Chaining the SpotBlocks across levels incrementally registers the context features onto the query
(see \cref{fig:qualitative_analysis_deep_registration} in \cref{sec:ablation-analysis}). 
The DVF computed from a given SpotBlock is thus the residual displacement at scale \(l\). 
The total displacement \(\hat{\psi}_{y \rightarrow y^{\mathcal{C}}_i}^{l}\) is obtained via composition.

\paragraph{Dense Context Pooling (DCP)}\label{sec:dcp}

While SRM pulls features within spatial neighborhoods, DCP pulls features across the softly registered context pool
to extract information relevant to the query. 
We reuse the neighbor-wise query--context attention from \cref{eq:match_func} to pool the fused query--context features.
Formally, the dense contextual attention \(A^{\mathcal{C}}\) is computed as:
\begin{equation}\label{eq:context_match_score}
 A^{\mathcal{C}} =\Softmax_{S} \left (A^{\mathcal{N}} \times_N \frac{Q \times_F \mathbf{K}}{T}  \right ) \quad \in \mathbb{R}^{S\times H\times W}
\end{equation}
This dense attention map \(A^{\mathcal{C}}_{i}\) indicates at a pixel level how much and where context sample \(i\) is similar to the query after registration.
The registered context feature maps are fused with the query via concatenation and convolution, 
defining \(Z = \{\mathrm{ConvLayer}(q \parallel \nu_i)\}_{i \in[1,S]} \in \mathbb{R}^{S \times  H \times W \times F_z}\).
The aggregated feature map \(\zeta\) across the context set is then obtained as:
\begin{equation}
    \zeta = A^{\mathcal{C}} \times_S Z \quad \in \mathbb{R}^{ H \times W \times F_z}.
    \label{eq:dcp}   
\end{equation}
The final outputs of a SpotBlock are the fused query \(q^\prime\) and context feature maps \((c^\prime_1, \dots, c^\prime_S)\),
obtained after applying a convolution layer to \(\zeta\) and to \((Z_1, \dots, Z_S)\) separately.
Further details regarding SpotBlock are provided in \cref{sec:sb_details}. 
\subsection{Supervision}\label{sec:supervision} 
\paragraph{OmniSeg loss} The loss supervising the training of OmniSeg consists of two objectives, segmentation and registration:
\begin{equation}
        \mathcal{L}(\theta, \mathcal{T}) = \mathbb{E}_{t \sim \mathcal{T}} \mathbb{E}_{\{(x,y), \mathcal{C}^t\} \sim \Omega^t} \big[ \mathcal{L}_{\mathrm{seg}}(\hat{y} \ ; \ y) +   \mathcal{L}_{\mathrm{reg}}(\hat{\psi} \ ; \  y, \mathcal{C}^t)\big],
\end{equation} 
where \(\hat{y}\) and \(\hat{\psi}\) are the predicted mask and the DVFs output by OmniSeg.

\paragraph{Segmentation supervision} As the segmentation loss \(\mathcal{L}_{\mathrm{seg}}\), we use the sum of the standard soft Dice \citep{softdice} and focal \citep{lin2017focal} losses to supervise the predicted mask.

\paragraph{Registration supervision} 

In the ICS setting, ground truth for the DVF is not directly available.
Therefore, supervision is obtained by measuring how well the computed DVFs register the context masks onto the query masks,
essentially evaluating the overlap between the warped context masks and the query mask through the soft Dice loss. 
We use masks rather than images to focus registration on the target shapes, since segmentation is the primary objective. 
We denote the associated loss as \(\mathcal{L}_{\mathrm{align}}\), defined for each context example \(i\in[1, S]\) as: 
\begin{equation}
\mathcal{L}_{\mathrm{align}}(\hat{\psi}_{y \rightarrow y^{\mathcal{C}}_i} \ ; \ y, y_i^{\mathcal{C}}) = \mathcal{L}_{\Dice}(  y_i^{\mathcal{C}} \circ \hat{\psi}_{y \rightarrow y^{\mathcal{C}}_i} \ ; \ y)
\end{equation}
Although \(\hat{\psi}_{y \rightarrow y^{\mathcal{C}}_i}\) is computed from the query and context feature maps (\cref{eq:pullback_dvf}), we reuse the same field here to warp the corresponding context mask \(y_i^{\mathcal{C}}\) onto the query mask \(y\).

The registration supervision is performed at each depth level \(l\) of OmniSeg's decoder and for each context example \(i\) with \(\mathcal{L}_{\mathrm{align}}\).
At each decoder level, we back-propagate only the alignment loss for the best-aligned context example to limit the impact of outliers in the context set: 
\begin{equation}\label{eq:loss_reg}
    \mathcal{L}_{\mathrm{reg}}(\hat{\psi} \ ; \  y, \mathcal{C}^t) = \frac{1}{\omega} \sum_{l=0}^L \alpha_l\min_{i\in[1, S]} \mathcal{L}_{\mathrm{align}}(\hat{\psi}^l_{y\rightarrow y^{\mathcal{C}}_i} \ ;   \ y, y_i^{\mathcal{C}}).
\end{equation}
where \(\alpha_l = \frac1{2^{L-l}}\) are the factors corresponding to resolution upscaling along the bottleneck and decoder, and \(\omega = \sum_l \alpha_l\) is the normalization factor.

\paragraph{Registration supervision complements the segmentation objective}
The DVFs output by SpotBlocks are calculated from the query and context feature maps rather than explicitly predicted.
Minimizing the registration loss therefore has a direct impact on the dense representations of query and context.
We derive the gradient of \(\mathcal{L}_{\mathrm{align}}\) in \cref{sec:contrastive_effect}, showing that it decomposes into pixel-wise terms:
\begin{equation}
    \nabla_\theta \mathcal{L}_{\mathrm{align}}(\hat{\psi}_{y \rightarrow y^{\mathcal{C}}_i} \ ; \ y, y_i^{\mathcal{C}}) \propto - \sum\limits_{p\in \text{pixels}} \lambda[p] \,  \sum_{j=1}^{N} (\Delta_j \cdot n^\ast[p] )  \nabla_\theta A^{\mathcal{N}}_{i, j}[p]  \label{eq:local_gradient_developped}
\end{equation}
where \(n^\ast[p]\) is the inward normal to the boundary of the registered context mask \(i\) and \(\lambda[p]\) is positive if \(p\) is in the query foreground and negative otherwise.
As further detailed in \cref{sec:contrastive_effect}, \cref{eq:local_gradient_developped} reveals that \(\mathcal{L}_{\mathrm{align}}\) encourages foreground query features to be similar to the foreground context features
and dissimilar to the background ones, with the opposite effect on background query features. Therefore, the loss induces a dense contrastive effect on query feature maps, pushing the features of the foreground and the background apart.
This effect intuitively supports the segmentation objective, consistent with our assumption that registration supervision benefits segmentation.

\section{Experiments}\label{sec:expe}
\subsection{Experimental settings}
\label{sec:experimental_settings_main}
\paragraph{Datasets}

There is no widely adopted, publicly available train-test split for evaluating foundation ICS methods. 
To create our 2D in-context dataset, we combined several open-source, task-specific segmentation datasets. 
Combining images from native 2D sources with slices extracted from 3D volumes, we assembled roughly 1.8 million image-mask pairs spanning 8 imaging modalities
(MRI, CT, PET, ultrasound, X-ray, microscopy, fundus imaging, and OCT) and a wide array of targets (e.g., organs, tumors, and blood vessels).
Detailed construction steps are described in \cref{sec:dataset_details} to ensure reproducibility of our results.
Our dataset is organized into 80 subsets mirroring the original data sources and modalities. 
Following \citet{butoi2023universeg,wong2025multiverseg}, we reserved a selection of these subsets as held-out validation and evaluation splits to assess generalization performance. 
Notably, the held-out evaluation set contains both unseen target classes and an unseen modality, namely PET. 
For information about the degree of generalization of the datasets, see \cref{tab:generalization_taxonomy} of \cref{sec:dataset_details}.

\paragraph{Setup}
Following \citet{wong2025multiverseg}, the final version of OmniSeg is trained  %
with a synthetic task augmentation scheme described in \cref{sec:training_details}.
During training, we uniformly sample a task \(t= (\mathrm{modality}, \mathrm{axis}, \mathrm{target})\),
then the query and the context set are sampled across all the related subsets to favor the model's generalization capability.
Following previous works, we perform model selection and hyperparameter tuning using seen and unseen validation subsets,
and we evaluate OmniSeg on subsets left completely held out during training, accounting for a total of more than 200,000 image samples. 
We set the temperature to \(T=0.1\) (see \cref{sec:ablation-analysis}) and the local neighborhood \(\mathcal{N}\) to a discrete disk with a diameter of 5 pixels (see \cref{sec:impact_of_diameter}). 
Our final model is trained with the Adam optimizer and a constant learning rate of \(\eta = 10^{-4}\) and a batch size of 32 for 5 epochs, on 4 H100 GPUs for \(\sim\)48 hours.

\paragraph{Baselines}
We compare our model against pretrained medical ICS baselines, including UniverSeg \citep{butoi2023universeg},
Tyche-TS \citep{Rakic_2024_CVPR}, and MultiverSeg \citep{wong2025multiverseg}.
These U-shaped convolutional networks leverage CrossBlock layers to fuse query and context data via feature concatenation and averaging.
We also include UniMedSeg \citep{li2026unimedsegunifiedincontextlearning}, a recent transformer-based universal medical segmentation model that supports in-context prompting.
In addition, we compare our method against generic, transformer-based ICS models, 
specifically SegGPT \citep{wang2023seggptsegmentingcontext} along with INSID3 \citep{cuttano2026insid3}, built upon the natural-image foundation model DINOv3 \citep{simeoni2025dinov3}.

\paragraph{Metrics}
We evaluate segmentation performance using the Dice score and the 95th percentile Hausdorff Distance (HD95),
with the latter normalized by the image diagonal.
Additionally, we employ these metrics to quantify the average alignment between the query mask and the context masks warped by the DVFs estimated by OmniSeg. 
For 3D imaging modalities, evaluation is performed on slices extracted along each of the three canonical axes as explained in \cref{sec:dataset_details}.
To account for performance variability induced by the context set selection, we report the average performance of each sample across five independent,
randomly sampled context sets, following \citet{butoi2023universeg,wong2025multiverseg,Rakic_2024_CVPR}.
We compute the overall average by aggregating scores at the task level.
Finally, we report 99\% confidence intervals (CIs) for each metric across the held-out subsets computed as explained in \cref{sec:CI}.

\subsection{State-of-the-art comparison} \label{sec:SOTA}
\begin{table}
    \small
    \centering
    \caption{\textbf{Dice and HD95 scores on held-out evaluation subsets.} All models are evaluated with a context set size \(S=16\). The best performance is reported in \textbf{bold}, the second best is \underline{underlined}. \(\ast\) indicates that metrics have been computed on 10,000 samples.}

    \resizebox{\textwidth}{!}{%
    \begin{tabular}{l *{6}{cc}} %
        \cmidrule[\heavyrulewidth]{1-11}
        \multirow{2}{*}{\textbf{Model}} & \multicolumn{2}{c}{\textbf{IBD (MRI)}} & \multicolumn{2}{c}{\textbf{ACDC (MRI)}} & \multicolumn{2}{c}{\textbf{TS Muscles (CT)}} & \multicolumn{2}{c}{\textbf{AMOS (CT)}} & \multicolumn{2}{c}{\textbf{autoPET (PET)}} \\
        \cmidrule(lr){2-3} \cmidrule(lr){4-5} \cmidrule(lr){6-7} \cmidrule(lr){8-9} \cmidrule(lr){10-11} 
        & Dice \(\uparrow\) & HD95 \(\downarrow\) & Dice \(\uparrow\) & HD95 \(\downarrow\) & Dice \(\uparrow\) & HD95 \(\downarrow\) & Dice \(\uparrow\) & HD95 \(\downarrow\) & Dice \(\uparrow\) & HD95 \(\downarrow\) \\

        \cmidrule{1-11} %

        SegGPT & 35.3 {\tiny\(\pm\) 0.6} & 31.1 {\tiny\(\pm\) 0.7} & 51.8 {\tiny\(\pm\) 0.8} & 25.6 {\tiny\(\pm\) 0.8} & 31.1 {\tiny\(\pm\) 0.7}* & 48.0 {\tiny\(\pm\) 0.8}* & 36.2 {\tiny\(\pm\) 0.3} & 41.1 {\tiny\(\pm\) 0.4} & 2.4 {\tiny\(\pm\) 0.1} & 83.8 {\tiny\(\pm\) 0.2} \\
        
        INSID3 & 3.2 {\tiny\(\pm\) 0.1} & 90.0 {\tiny\(\pm\) 0.3} & 2.9 {\tiny\(\pm\) 0.2} & 84.7 {\tiny\(\pm\) 0.5} & 1.9 {\tiny\(\pm\) 0.1} & 93.4 {\tiny\(\pm\) 0.1} & 2.4 {\tiny\(\pm\) 0.1} & 89.2 {\tiny\(\pm\) 0.2} & 0.0 {\tiny\(\pm\) 0.0} & 99.3 {\tiny\(\pm\) 0.0} \\
        
        \cmidrule{1-11} 

        UniverSeg & 53.8 {\tiny\(\pm\) 0.5} & 5.8 {\tiny\(\pm\) 0.2} & 71.6 {\tiny\(\pm\) 0.6} & 3.7 {\tiny\(\pm\) 0.1} & 59.9 {\tiny\(\pm\) 0.2} & 9.9 {\tiny\(\pm\) 0.1} & 58.3 {\tiny\(\pm\) 0.2} & 5.8 {\tiny\(\pm\) 0.1} & 9.2 {\tiny\(\pm\) 0.1} & 23.0 {\tiny\(\pm\) 0.1} \\
        
        Tyche-TS & 47.3 {\tiny\(\pm\) 0.6} & 11.9 {\tiny\(\pm\) 0.5} & 68.7 {\tiny\(\pm\) 0.7} & 4.1 {\tiny\(\pm\) 0.2} & 54.1 {\tiny\(\pm\) 0.2} & 15.5 {\tiny\(\pm\) 0.1} & 50.4 {\tiny\(\pm\) 0.3} & 15.8 {\tiny\(\pm\) 0.2} & \underline{19.1} {\tiny\(\pm\) 0.2} & 20.8 {\tiny\(\pm\) 0.2} \\
        
        MultiverSeg & \underline{58.6} {\tiny\(\pm\) 0.6} & \underline{4.9} {\tiny\(\pm\) 0.1} & \underline{76.8} {\tiny\(\pm\) 0.5} & \underline{2.9} {\tiny\(\pm\) 0.1} & \underline{71.1} {\tiny\(\pm\) 0.2} & \underline{6.6} {\tiny\(\pm\) 0.1} & \underline{66.6} {\tiny\(\pm\) 0.2} & \underline{3.9} {\tiny\(\pm\) 0.0} & 17.5 {\tiny\(\pm\) 0.2} & \textbf{17.7} {\tiny\(\pm\) 0.1} \\

        UniMedSeg & 43.7 {\tiny\(\pm\) 0.5} & 7.3 {\tiny\(\pm\) 0.2} & 64.1 {\tiny\(\pm\) 0.6} & 4.9 {\tiny\(\pm\) 0.1} & 54.9 {\tiny\(\pm\) 0.2} & 11.0 {\tiny\(\pm\) 0.1} & 56.8 {\tiny\(\pm\) 0.2} & 5.6 {\tiny\(\pm\) 0.1} & 18.9 {\tiny\(\pm\) 0.2} & 20.0 {\tiny\(\pm\) 0.1} \\

        \rowcolor{gray!20} \textbf{Ours} & \textbf{63.1} {\tiny\(\pm\) 0.6} & \textbf{4.3} {\tiny\(\pm\) 0.1} & \textbf{83.1} {\tiny\(\pm\) 0.4} & \textbf{1.9} {\tiny\(\pm\) 0.1} & \textbf{83.0} {\tiny\(\pm\) 0.1} & \textbf{3.1} {\tiny\(\pm\) 0.0} & \textbf{79.3} {\tiny\(\pm\) 0.2} & \textbf{2.4} {\tiny\(\pm\) 0.0} & \textbf{28.9} {\tiny\(\pm\) 0.3} & \underline{17.8} {\tiny\(\pm\) 0.1} \\
        
        \cmidrule[\heavyrulewidth]{1-11} %

        \toprule %
        
        \multirow{2}{*}{\textbf{Model}} & \multicolumn{2}{c}{\textbf{BUID (US)}} & \multicolumn{2}{c}{\textbf{HipXRay (XR)}} & \multicolumn{2}{c}{\textbf{PanDental (XR)}} & \multicolumn{2}{c}{\textbf{SCR (XR)}} & \multicolumn{2}{c}{\textbf{WBC (Micro.)}} & \multicolumn{2}{c}{\cellcolor{gray!20} \textbf{All Tasks Avg.}} \\
        \cmidrule(lr){2-3} \cmidrule(lr){4-5} \cmidrule(lr){6-7} \cmidrule(lr){8-9} \cmidrule(lr){10-11} \cmidrule(lr){12-13} 
        & Dice \(\uparrow\) & HD95 \(\downarrow\) & Dice \(\uparrow\) & HD95 \(\downarrow\) & Dice \(\uparrow\) & HD95 \(\downarrow\) & Dice \(\uparrow\) & HD95 \(\downarrow\) & Dice \(\uparrow\) & HD95 \(\downarrow\) & Dice \(\uparrow\) & HD95 \(\downarrow\) \\

        \midrule
        
        SegGPT & 34.5 {\tiny\(\pm\) 3.8} & 53.5 {\tiny\(\pm\) 4.5} & 94.3 {\tiny\(\pm\) 0.6} & 1.5 {\tiny\(\pm\) 0.4} & 93.4 {\tiny\(\pm\) 0.5} & 0.7 {\tiny\(\pm\) 0.1} & 81.6 {\tiny\(\pm\) 0.8} & 5.4 {\tiny\(\pm\) 0.6} & 84.3 {\tiny\(\pm\) 1.9} & 6.5 {\tiny\(\pm\) 1.4} & 37.1 {\tiny\(\pm\) 0.3} & 40.0 {\tiny\(\pm\) 0.4} \\
        
        INSID3 & 13.9 {\tiny\(\pm\) 1.5} & 60.9 {\tiny\(\pm\) 2.3} & 38.9 {\tiny\(\pm\) 1.2} & 33.6 {\tiny\(\pm\) 0.7} & 46.6 {\tiny\(\pm\) 1.5} & 17.9 {\tiny\(\pm\) 0.5} & 17.1 {\tiny\(\pm\) 0.3} & 55.3 {\tiny\(\pm\) 0.6} & 25.1 {\tiny\(\pm\) 0.9} & 26.1 {\tiny\(\pm\) 0.8} & 3.9 {\tiny\(\pm\) 0.0} & 87.8 {\tiny\(\pm\) 0.1} \\
        
        \midrule 

        UniverSeg & 58.7 {\tiny\(\pm\) 2.5} & 16.8 {\tiny\(\pm\) 1.1} & 91.6 {\tiny\(\pm\) 0.8} & 1.6 {\tiny\(\pm\) 0.3} & 93.2 {\tiny\(\pm\) 0.4} & 0.8 {\tiny\(\pm\) 0.1} & 84.4 {\tiny\(\pm\) 0.6} & 1.7 {\tiny\(\pm\) 0.1} & 87.0 {\tiny\(\pm\) 0.9} & 2.9 {\tiny\(\pm\) 0.3} & 59.7 {\tiny\(\pm\) 0.1} & 7.6 {\tiny\(\pm\) 0.1} \\
        
        Tyche-TS & 60.7 {\tiny\(\pm\) 2.9} & 13.0 {\tiny\(\pm\) 1.3} & 93.1 {\tiny\(\pm\) 0.7} & 1.4 {\tiny\(\pm\) 0.3} & 93.4 {\tiny\(\pm\) 0.4} & 0.6 {\tiny\(\pm\) 0.1} & 84.3 {\tiny\(\pm\) 0.8} & 1.5 {\tiny\(\pm\) 0.1} & 89.0 {\tiny\(\pm\) 1.0} & 2.4 {\tiny\(\pm\) 0.3} & 54.1 {\tiny\(\pm\) 0.2} & 13.6 {\tiny\(\pm\) 0.1} \\
        
        MultiverSeg & \underline{64.8} {\tiny\(\pm\) 2.6} & \underline{11.2} {\tiny\(\pm\) 1.0} & \underline{96.4} {\tiny\(\pm\) 0.3} & \underline{0.4} {\tiny\(\pm\) 0.2} & \underline{94.4} {\tiny\(\pm\) 0.3} & \underline{0.5} {\tiny\(\pm\) 0.1} & \underline{89.3} {\tiny\(\pm\) 0.4} & \underline{0.9} {\tiny\(\pm\) 0.1} & \textbf{90.5} {\tiny\(\pm\) 1.0} & \underline{2.2} {\tiny\(\pm\) 0.4} & \underline{68.1} {\tiny\(\pm\) 0.1} & \underline{5.3} {\tiny\(\pm\) 0.0} \\

        UniMedSeg & 44.7 {\tiny\(\pm\) 2.4} & 16.3 {\tiny\(\pm\) 1.0} & 82.5 {\tiny\(\pm\) 1.0} & 3.3 {\tiny\(\pm\) 0.3} & 82.2 {\tiny\(\pm\) 1.0} & 1.8 {\tiny\(\pm\) 0.1} & 73.3 {\tiny\(\pm\) 0.8} & 2.6 {\tiny\(\pm\) 0.1} & 85.8 {\tiny\(\pm\) 1.2} & 2.6 {\tiny\(\pm\) 0.3} & 54.5 {\tiny\(\pm\) 0.1} & 8.3 {\tiny\(\pm\) 0.0} \\

        \rowcolor{gray!20} \textbf{Ours} & \textbf{67.4} {\tiny\(\pm\) 2.7} & \textbf{10.9} {\tiny\(\pm\) 1.0} & \textbf{97.0} {\tiny\(\pm\) 0.2} & \textbf{0.4} {\tiny\(\pm\) 0.2} & \textbf{94.9} {\tiny\(\pm\) 0.4} & \textbf{0.5} {\tiny\(\pm\) 0.1} & \textbf{91.8} {\tiny\(\pm\) 0.3} & \textbf{0.7} {\tiny\(\pm\) 0.1} & \underline{90.3} {\tiny\(\pm\) 0.8} & \textbf{1.9} {\tiny\(\pm\) 0.3} & \textbf{77.9} {\tiny\(\pm\) 0.1} & \textbf{3.3} {\tiny\(\pm\) 0.0} \\
        \bottomrule
    \end{tabular}}
    \label{tab:task_generalization_results}
    \vspace{-0.6cm}
\end{table}

\paragraph{Task generalization}
Results presented in \cref{tab:task_generalization_results} demonstrate that OmniSeg outperforms all baselines by a large margin.
Specifically, it achieves a 9.8 Dice-point and 2.0 HD95-point average improvement over MultiverSeg, the second-best method on these held-out subsets.
This gap widens to more than 18 Dice points when compared to UniverSeg, Tyche-TS and UniMedSeg.
SegGPT and INSID3 are generic ICS models whose pre-training datasets do not focus on medical images. They therefore fail to effectively generalize to medical ICS tasks outside their seen modalities, despite the inclusion of limited medical data during training.

OmniSeg yields a performance gain of over 11 Dice points on the CT subsets, AMOS and TS Muscles, CT being the modality most frequently seen during training. 
Notably, this improvement is achieved despite AMOS being included in the training set of MultiverSeg.
Furthermore, autoPET and BUID are tumor segmentation benchmarks that inherently exhibit significant spatial variance across samples due to heterogeneous tumor locations.
OmniSeg performs well on these challenging subsets,
achieving substantial performance gains despite the PET modality being entirely unseen during training.
As detailed in \cref{tab:per_task_results} of \cref{sec:extended_per_task_results}, the advantage of OmniSeg over MultiverSeg is consistent across tasks.
This experimentally validates that our contributions allow better out-of-distribution generalization.
Finally, OmniSeg performs on par with the baselines on the natively 2D HipXRay, PanDental, and WBC subsets,
where the ICS task is less complex due to stronger spatial consistency and high visual contrast between the target and the background.
We show qualitative segmentation results in \cref{sec:qualitative_res_appendix}. 

An evaluation of the computational cost of our approach compared to the baselines can be found in \cref{sec:flops}.
OmniSeg induces a moderate overhead compared to convolutional ICS methods such as MultiverSeg. 

\subsection{Ablations and model analysis}
\label{sec:ablation-analysis}
In this section, we assess the relevance of our design choices through ablation experiments on our architecture and supervision scheme as well as hyperparameters.
We present the most salient results of this study in the following paragraphs and report further analysis and per-dataset results in \cref{sec:extended_expe}.

\begin{wrapfigure}{r}{0.3\textwidth}
  \centering
  \vspace{-10pt}
  \includegraphics[width=1\linewidth]{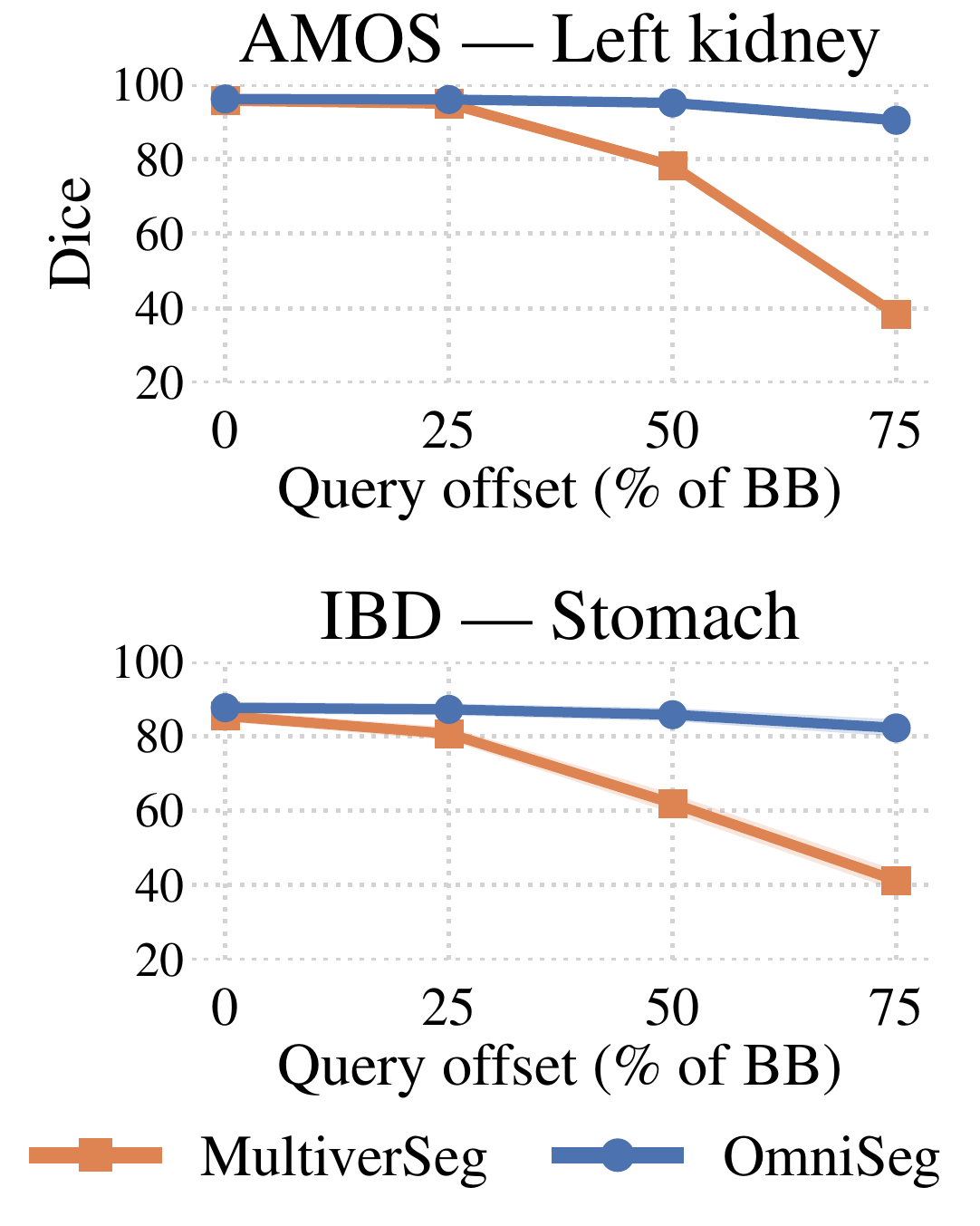}
  \vspace{-15pt}
  {
    
    \small
     \caption{\textbf{Controlled misalignment.} Dice score w.r.t. a controlled displacement of the query (\(S=16\)).}
     \label{fig:displacement_controlled}
  }

  \vspace{-10pt}
\end{wrapfigure}

\paragraph{Robustness to misalignment}
We assess the segmentation performance of our model for different levels of context-query misalignment by collecting the Dice score and Alignment Dice score for each query of our test datasets with one randomly selected context set. 
We visualize the binned results in \cref{fig:teaser}\captionb. OmniSeg's performance is more stable than MultiverSeg with respect to the context-query alignment, showing our model's robustness to misalignment with real query/context alignment pairs. To further isolate the effect of spatial misalignment on performance, we designed a controlled displacement experiment in which the context consists of crops centered on the target bounding box, while the query is cropped with an offset relative to the bounding box size. We observe that for the two tasks reported in \cref{fig:displacement_controlled}, MultiverSeg performance drops substantially by more than 40 Dice points when the query is offset, whereas OmniSeg remains stable, with its Dice score decreasing by less than 6 points. The experimental setup and results are further discussed in \cref{sec:offset_robustness}, where we also show that deep registration supervision improves segmentation accuracy by approximately 2 Dice points at the maximum offset.

\begin{figure}
  \centering
  \small
  \begin{minipage}[c]{0.6\textwidth}
    \centering
    \captionof{table}{\textbf{Ablation studies.} All models are trained on our dataset for 5 epochs. 
    ($ ^\ast$) The Alignment Dice score for the baselines (HSNet, Tyche, UniverSeg, MultiverSeg) corresponds to the average original alignment between query and context masks for reference.}
    \label{tab:ablation_results}
    \resizebox{\textwidth}{!}{%
      \begin{tabular}{l c c}
        \toprule
        \textbf{Model configuration} & Dice \(\uparrow\) & Align. Dice \(\uparrow\) \\
        \midrule
        HSNet (retrained) & \(30.9 \pm 0.1\) & \(21.8 \pm 0.1\)$ ^\ast$ \\
        Tyche (retrained) & \(58.1 \pm 0.2\) & \(21.8 \pm 0.1\)$ ^\ast$ \\
        UniverSeg (retrained) & \(67.3 \pm 0.1\) & \(21.8 \pm 0.1\)$ ^\ast$ \\
        MultiverSeg (retrained) & \(72.0 \pm 0.1\) & \(21.8 \pm 0.1\)$ ^\ast$ \\
        \midrule
        SRM & \(73.3 \pm 0.1\) & \(41.2 \pm 0.1\) \\
        SRM+DCP & \(77.1 \pm 0.1\) & \(43.2 \pm 0.1\) \\
        SRM+\textit{Deep Reg. Loss} &  \(\mathbf{77.9} \pm 0.1\) & \(50.7 \pm 0.1\) \\
        \rowcolor{gray!20} SRM+DCP+\textit{Deep Reg. Loss} & \(\mathbf{77.9} \pm 0.1\) & \(\mathbf{50.7} \pm 0.1\) \\
        \bottomrule
      \end{tabular}%
    }
  \end{minipage}%
  \hfill %
  \begin{minipage}[c]{0.35\textwidth}
    \small
    \centering
    \includegraphics[width=\textwidth]{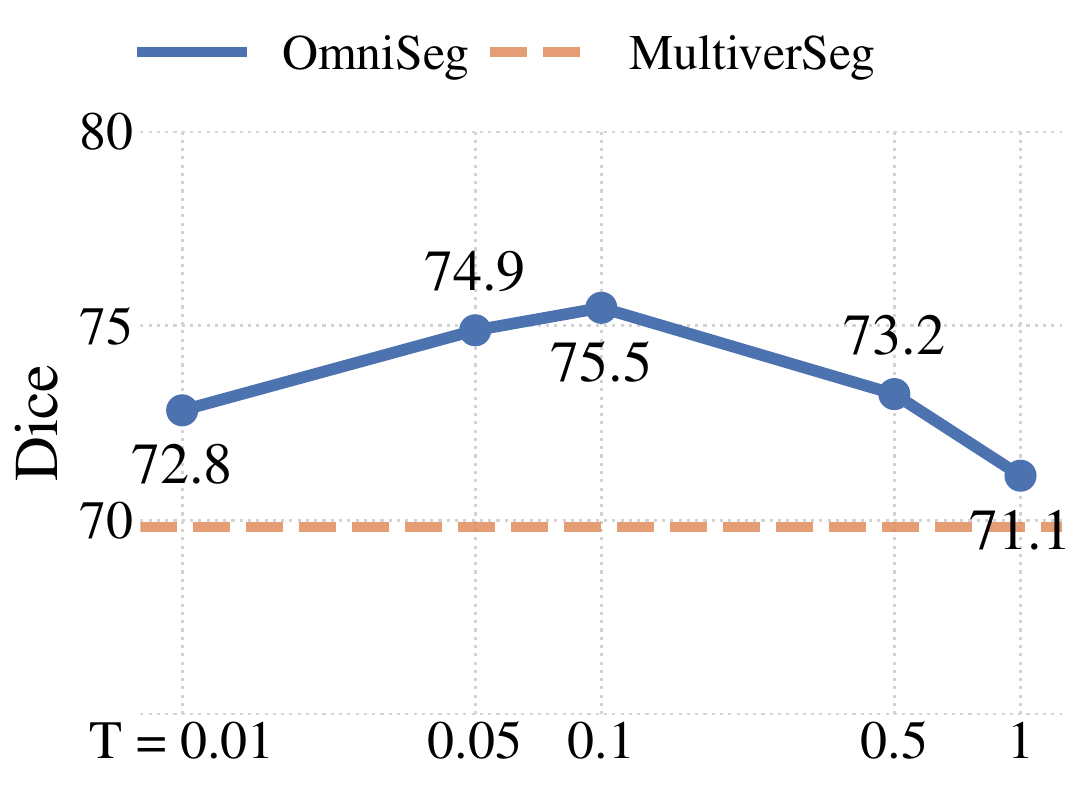}
    \vspace{-0.5cm}
    \caption{\textbf{Impact of temperature.} Task average segmentation performance w.r.t. the temperature at 2 epochs.}
    \label{fig:temp_main}
  \end{minipage}
  \vspace{-0.3cm}
\end{figure}

\paragraph{Architecture and supervision design}
We study the effect of our core architecture and supervision design choices, in particular SpotBlock's DCP and our Deep Registration Loss (Deep Reg. Loss), against a retrained MultiverSeg baseline with our training setup.
The results are presented in \cref{tab:ablation_results}. Other relevant variants are studied in \cref{sec:extended_ablations_results}
and confirm the relevance of our final model.
Compared to MultiverSeg, using our two-branch convolutional encoder with SpotBlock's SRM in the decoder alone yields higher segmentation accuracy. Even without registration supervision, the DVFs output by SRM align context masks to query masks,
improving the Alignment Dice score by 19.4 points over the initial alignment. 
Adding DCP increases the Dice score by a further 3.8 points, highlighting the complementarity of SRM and DCP within SpotBlocks. 
Finally, deep registration supervision provides additional segmentation gains of 4.6 or 0.8 points on top of SRM or SRM+DCP respectively, while improving the Alignment Dice score by 7.5 points.
Under the same data and protocol, the few-shot segmentation model HSNet~\citep{min2021hypercorrelation} reaches only 30.9 Dice points, showing that data scale alone does not explain our results (see \cref{sec:extended_ablations_results}).

\paragraph{Impact of temperature} The temperature is an important parameter of SpotBlocks, as it directly affects their dense contrastive behavior through the 
\(\Softmax\) activations.
We evaluate five values (0.01, 0.05, 0.1, 0.15, and 1) with models trained for 2 epochs and report the segmentation results on the test datasets in \cref{fig:temp_main}.
Results on our held-out validation splits motivated our choice of \(T=0.1\).
Test performance stays stable in a large range around this value. Nevertheless, detailed results in \cref{sec:impact_of_temperature}
show that it is suboptimal for some of the test subsets.

\begin{figure}
    \centering
    \small 
    \begin{overpic}[width=\textwidth]{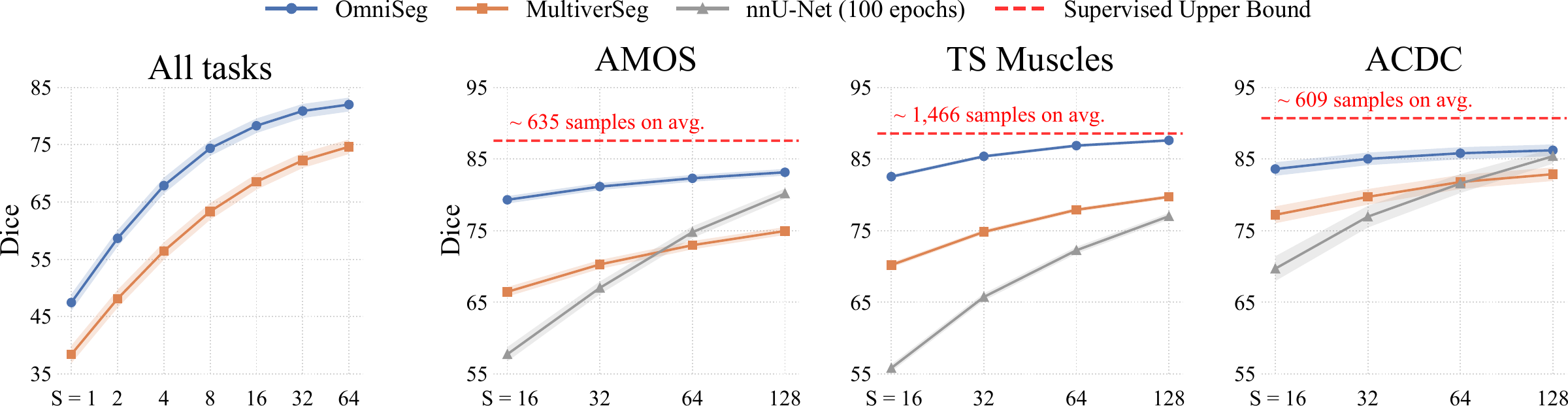} 
        \put(0,-0.5){\captiona}
        \put(25,-0.5){\captionb}
    \end{overpic}
    \caption{\textbf{Context size analysis.} \captiona\ Average Dice w.r.t.\ the context set size. \captionb\ Segmentation performance of nnU-Net vs.\ OmniSeg in a few-shot regime. The average training set size of the supervised upper bound across tasks is indicated on the figure.
    Out of the box, OmniSeg outperforms in-distribution supervised methods in the low-annotation regime.
    }
    \label{fig:few_shot_analysis}
    \vspace{-0.2cm}

\end{figure}

\paragraph{Impact of the context size} We report in \cref{fig:few_shot_analysis}\captiona\ the Dice score with 99\% CI on test datasets with a varying context size from 1 to 64 for MultiverSeg and OmniSeg, both trained with our training setup for 5 epochs.
To limit the compute budget, the evaluation is capped at 1000 query samples per dataset.
OmniSeg performs better for all context sizes, including small ones.
With only 8 context samples, OmniSeg matches the segmentation accuracy of MultiverSeg with 64 context samples.

\paragraph{Robustness to outlier context examples}

To evaluate the effect of DCP on context selection, we test OmniSeg with and without DCP on held-out tasks using simulated corrupted context sets. Each corrupted set is created by replacing half of the query-task context examples with outliers, i.e. image-mask pairs sampled from other tasks. As reported in \Cref{tab:robustness_outliers_wbc} for the cytoplasm task of the WBC dataset, SRM+DCP achieves the highest Dice score under both clean and corrupted conditions. It also exhibits greater robustness to context corruption than the retrained MultiverSeg baseline or SRM alone. At \(S=16\), Dice decreases from 87.7 to 83.7 for SRM+DCP compared to 86.6 to 80.9 for SRM, confirming that DCP effectively selects relevant context pixels. Conversely, MultiverSeg, which relies on averaging context features, degrades sharply from 84.9 to 69.2. These results are consistent when the context set is small at \(S=2\).

\begin{table}
    \centering
    \small
    \caption{\textbf{Robustness to outlier context examples on the cytoplasm task of WBC.} Dice score with a clean context set \(\mathcal{C}\), containing only examples of the query task, and with a corrupted one, where half of the examples are replaced by examples of other tasks, along with the performance drop (\(\Delta\)). MultiverSeg is retrained with our setup.}
    \label{tab:robustness_outliers_wbc}
    \vspace{-0.2cm}
    \begin{tabular}{l ccc ccc}
        \toprule
        & \multicolumn{3}{c}{\textbf{\(S=2\)}} & \multicolumn{3}{c}{\textbf{\(S=16\)}} \\
        \cmidrule(lr){2-4} \cmidrule(lr){5-7}
        \textbf{Model} & Clean \(\mathcal{C}\) & Corrupted \(\mathcal{C}\) & \(\Delta\) & Clean \(\mathcal{C}\) & Corrupted \(\mathcal{C}\) & \(\Delta\) \\
        \midrule
        MultiverSeg & 64.8 {\tiny\(\pm\) 1.9} & 42.8 {\tiny\(\pm\) 2.0} & -22.0 & 84.9 {\tiny\(\pm\) 1.5} & 69.2 {\tiny\(\pm\) 2.5} & -15.7 \\
        SRM & 72.0 {\tiny\(\pm\) 1.6} & 58.8 {\tiny\(\pm\) 1.8} & -13.2 & 86.6 {\tiny\(\pm\) 1.3} & 80.9 {\tiny\(\pm\) 1.7} & -5.7 \\
        SRM+DCP & \textbf{74.6} {\tiny\(\pm\) 1.8} & \textbf{63.4} {\tiny\(\pm\) 1.7} & \textbf{-11.2} & \textbf{87.7} {\tiny\(\pm\) 1.3} & \textbf{83.7} {\tiny\(\pm\) 1.7} & \textbf{-4.0} \\
        \bottomrule
    \end{tabular}
    \vspace{-0.5cm}
\end{table}

\paragraph{ICS vs.\ supervised methods} We simulate the realistic scenario in which only a handful of annotated medical images are available. 
To assess few-shot performance, we split each task subset of the test datasets into 80\%/20\% train/test splits, train nnU-Net on nested subsets of sizes \(S\in\{16,32,64,128\}\), and use the same subsets as context sets for MultiverSeg and OmniSeg. 
\Cref{fig:few_shot_analysis}\captionb\ reports mean Dice with 99\% CI over three test datasets, alongside a supervised upper-bound nnU-Net trained on the 80\% train split. 
Without any task-specific retraining, OmniSeg outperforms nnU-Net in the few-shot regime on these subsets. 
On AMOS, OmniSeg at \(S=16\) already matches nnU-Net at \(S=128\) (\(79.1\pm 0.5 \) vs.\ \(80.1 \pm 0.6\) Dice).
This highlights OmniSeg's practical value in data-scarce clinical and research settings.
For details on the experimental settings and further discussion, see \cref{sec:extended_results_few_shot}.

\begin{figure}
\vspace{-0.1cm}
    \centering
    \includegraphics[width=1\linewidth]{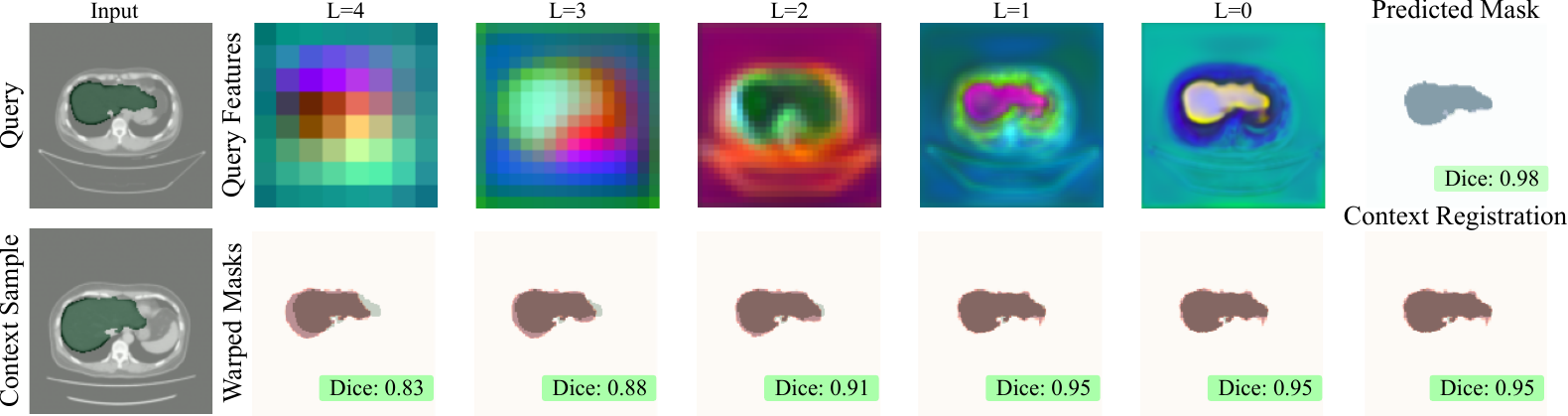}
    \vspace{-0.5cm}
    \small
    \caption{ \textbf{Intermediate outputs of SpotBlocks across the decoder} (\(S=16\)).
    The first row shows an RGB rendering of the query feature maps projected onto their first three principal components.
    The second row shows the context mask gradually registered onto the query mask by the DVFs computed by the SpotBlocks.}
    \label{fig:qualitative_analysis_deep_registration}
    \vspace{-0.5cm}
\end{figure}

\paragraph{OmniSeg's internal representations}
\cref{fig:qualitative_analysis_deep_registration} shows the intermediate outputs of the SpotBlocks across the decoder.
We can see in the PCA plots of the query and context representations that the foreground, 
the background, and their boundaries are well separated in the feature space, even in the deeper blocks of the decoder.
This illustrates the dense contrastive behavior of the SpotBlocks across the decoder.
The bottom row shows the context mask gradually registered onto the query mask by the DVFs computed by the SpotBlocks from the local attention,
illustrating the complementarity of the segmentation and registration objectives.
Dense attention maps are visualized in \cref{sec:analysis_dcp}.

\section{Conclusion}

In this work, we introduced OmniSeg, a new ICS model that substantially outperforms current methods in task generalization.
This improved performance is driven by two main contributions:
first, the SpotBlock module, which performs a \textit{soft} registration of the context onto the query via dense local attention followed by dense context pooling,
second, a deep registration supervision scheme that supports segmentation by inducing a dense contrastive effect on the feature maps.
Additionally, OmniSeg scales effectively with context size and shows robustness to query/context spatial misalignment.
We believe that OmniSeg can serve as a foundation for medical image segmentation, enabling high-quality results with minimal annotation effort.
While OmniSeg is highly versatile,
its registration-aware design may perform suboptimally on anatomical structures with significant inter-subject topological variation, such as blood vessels. Similarly, when the context set is very small and semantically unrelated to the query, e.g., a single slice lacking the target anatomy, no meaningful correspondence exists. Detecting and handling such cases is a promising direction for future ICS work.
Finally, recent works \citep{wuOnePromptSegmentAll2024, wong2025multiverseg, guo2025kprismknowledgeguidedpromptintegrated} designed frameworks combining multiple universal segmentation paradigms:
in-context, interactive or prototype-guided. Similarly, extending OmniSeg beyond ICS to broader segmentation paradigms and applications is a promising direction for future work. 
\subsection*{AI use statement}

In this work, we used generative AI tools to assist in writing the mathematical analysis, partially implement methods,
provide feedback on research methodology via mock reviews, and generate synthetic data (see \cref{sec:training_details}).
Additionally, we used these tools to format quantitative results into figures and tables,
review the paper for grammatical or orthographical errors, improve overall readability, and identify existing literature.
We also used LLMs to generate figure-rendering scripts and LaTeX boilerplate. In both cases, manual review and adjustment steps were performed.
Generative AI tools were not used for formulating mathematical claims, proposing hypotheses, thematic data analysis, dataset cleaning,
translation, or interpreting results. We have reviewed all AI-assisted work and ensured that 
it did not alter any quantitative result or change any finding or interpretation.
Any code related to the core of our method was thoroughly reviewed manually and furthermore verified via unit testing and qualitative toy examples.
We take full responsibility for the final content of this work, including all text, claims, and artifacts produced with AI assistance.

\subsection*{Ethics Statement}
All medical images and annotations in this study were obtained from publicly available, anonymized datasets.
We made no attempt to re-identify patients or recover any personal data, and no sensitive health information was accessed or used.

\subsection*{Reproducibility statement}
Thorough architectural descriptions of OmniSeg and SpotBlocks are provided in \cref{sec:oms_detail,sec:sb_details}, respectively.
Source code is publicly available at \href{https://github.com/maxellende/omniseg}{\texttt{github.com/maxellende/omniseg}}, and the weights of our model will be released soon.
The composition of our dataset and its preparation, including preprocessing and splitting strategies, are
presented in detail in \cref{sec:dataset_details}. 
Furthermore, our training pipeline and its hyperparameters are described in \cref{sec:training_details}.

\subsection*{Acknowledgments}
Experiments presented in this paper were carried out using the HPC resources of IDRIS under the allocations 2026-[A0181015978] and 2026-[A0201016980] made by GENCI. 
This work received support from the French government, managed by the Agence Nationale de la Recherche under the France 2030 programme, reference ANR-23-IACL-0007 (\url{https://doi.org/10.67599/ANR-23-IACL-0007}).

\bibliographystyle{iclr2027_conference}

\appendix

\clearpage{}%
\section{Model}\label{sec:archi_details}

To ensure complete reproducibility, this section details the extended architectural design of OmniSeg (\cref{sec:oms_detail}) and SpotBlock (\cref{sec:sb_details}).

\subsection{Detailed architecture}\label{sec:oms_detail}

\begin{figure}
    \centering    \includegraphics[width=\linewidth]{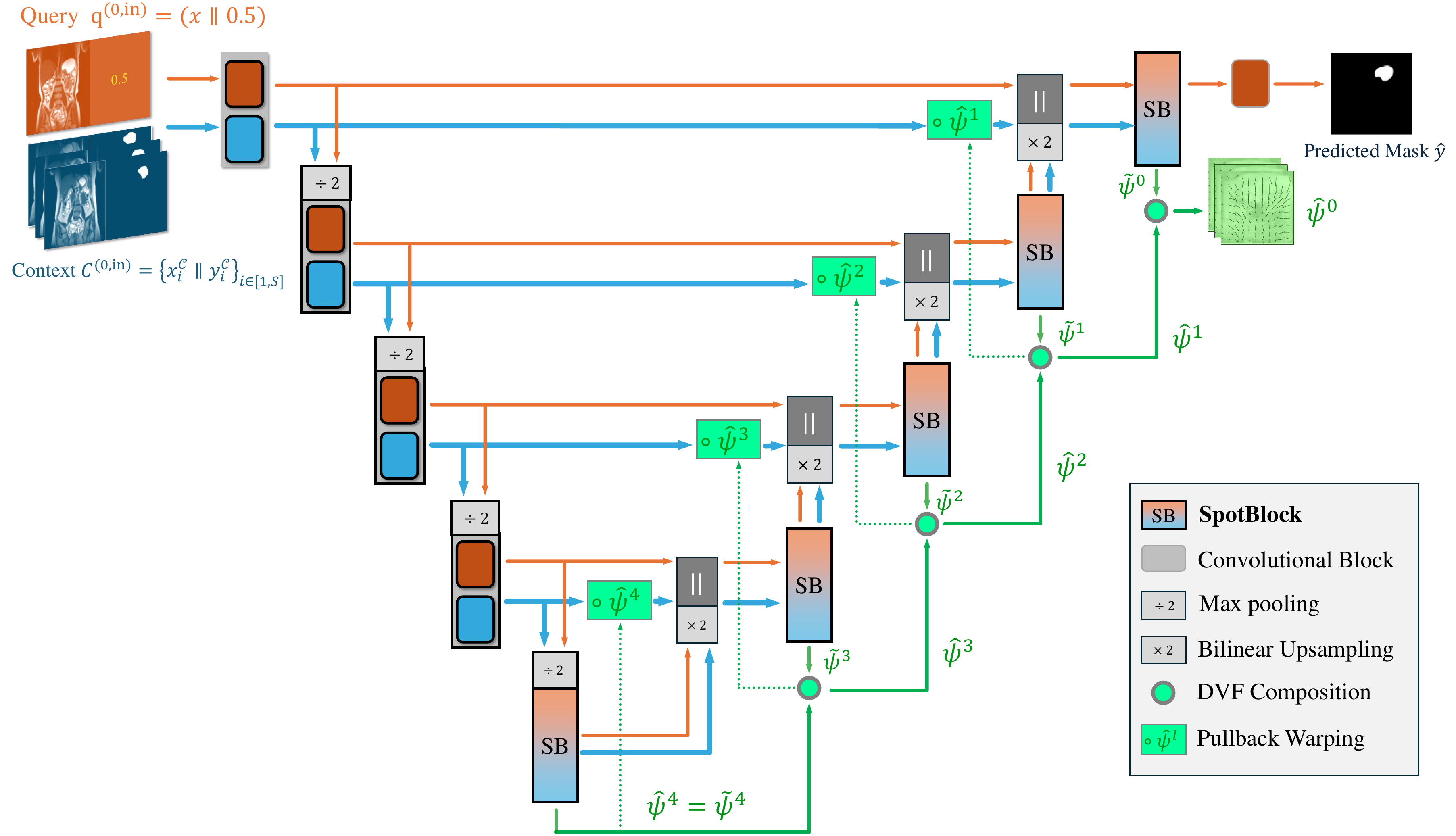}
    \caption{\textbf{OmniSeg architecture}. The two-branch convolutional encoder separately processes the query and context images.
    At the bottleneck and at each decoder level, a SpotBlock module fuses the query and context feature maps via SRM followed by DCP.
    The induced DVF is used to warp the context skip features before they are concatenated with the decoder output.}
    \label{fig:omniseg_fullarchi}
\end{figure}

The overall architecture of OmniSeg is shown in \cref{fig:omniseg_fullarchi}.
OmniSeg takes as input the query image concatenated with a dummy channel
and the concatenated context image and mask pairs \( C^{(0,\mathrm{in})} = \{x^{\mathcal{C}}_i \parallel y_i^{\mathcal{C}}\}_{i \in [1, S]}\) along the channel dimension. 
Let \(L\) be the number of levels of our U-shaped model, \(L=4\) for our final model.
The dummy channel appended to the query input, \(q^{(0,\mathrm{in})}=(x \parallel 0.5)\), matches the number of input channels of the context branch, whose second channel carries the context mask.
Each encoder block consists of one convolution block per branch, separately computing the query and context feature maps. For \(l \in \{0,\dots, L-1\}\):

\begin{align}
    q^{(l,\mathrm{enc})} &= \mathrm{ConvBlock}(q^{(l,\mathrm{in})}) \\
    c^{(l,\mathrm{enc})}_i &= \mathrm{ConvBlock}(c^{(l,\mathrm{in})}_i) \quad \text{ for } i = 1,2,\dots,S \\
    (q^{(l+1,\mathrm{in})}, C^{(l+1,\mathrm{in})}) &= (\mathrm{Down}(q^{(l,\mathrm{enc})}), \ \mathrm{Down}(C^{(l,\mathrm{enc})}))
\end{align}

At the bottleneck \(l=L\), a SpotBlock module applies a first soft registration step with a large field of view:
\begin{equation}
    (q^{(L,\mathrm{dec})}, C^{(L,\mathrm{dec})}, \tilde{\psi}^{L}_{q \rightarrow c_i}) = \mathrm{SpotBlock}(q^{(L,\mathrm{in})}, C^{(L,\mathrm{in})})
\end{equation}
The decoder SpotBlocks then fuse the context and query features. For \(l\in \{L-1, \dots, 0\}\):
\begin{align}
    q^{(l,\mathrm{skip})} &= q^{(l,\mathrm{enc})} \parallel \mathrm{Up}(q^{(l+1,\mathrm{dec})}) \\
    c^{(l,\mathrm{skip})}_i &= c^{(l,\mathrm{enc})}_i \circ \hat{\psi}^{l+1}_{y \rightarrow y^{\mathcal{C}}_i}  \parallel \mathrm{Up}(c^{(l+1,\mathrm{dec})}_i) \label{eq:register_skip}  \\
    (q^{(l,\mathrm{dec})}, C^{(l,\mathrm{dec})}, \tilde{\psi}^{l}_{q \rightarrow c_i}) &= \mathrm{SpotBlock}(q^{(l,\mathrm{skip})}, C^{(l,\mathrm{skip})}) 
\end{align}
where \(f \circ \psi\) denotes applying the DVF \(\psi\) to a 2D field \(f\) by pullback transformation.
\(\mathrm{Down}\) and \(\mathrm{Up}\) are max-pooling and bilinear upsampling, respectively.  
Skip connections are performed via concatenation.
Furthermore, the skip context features are registered using the DVF computed by the previous SpotBlock, as specified in \cref{eq:register_skip}.
This ensures that skip features and the output of the previous decoder block have been spatially deformed in a consistent way. 
The segmentation logits are finally obtained by applying a single \(1\times 1\) convolution layer:
\begin{equation}
    \hat{y} = \mathrm{Conv}(q^{(0,\mathrm{dec})}, \theta_{\hat{y}})
\end{equation}

As each SpotBlock of the decoder only outputs the incremental registration DVFs \(\tilde{\psi}^{l}_{q \rightarrow c_i}\),
we iteratively compose these DVFs to obtain the total displacement \(\hat{\psi}^{l}_{y \rightarrow y^{\mathcal{C}}_i}\) registering the context \(i\) on the query.
At the bottleneck, \(\hat{\psi}^{L}_{y \rightarrow y^{\mathcal{C}}_i}=\tilde{\psi}^{L}_{q \rightarrow c_i}\), and for every depth level \(l\in \{L-1, \dots, 0\}\),
we compose the residual field \(\tilde{\psi}^l_{q \rightarrow c_i}\) with the upsampled total field from the level below,
denoting this composition operator by \(\oplus\):
\begin{equation}\label{eq:dvf_composition}
\hat{\psi}_{y \rightarrow y^{\mathcal{C}}_i}^l  = \tilde{\psi}_{q \rightarrow c_i}^l \oplus \hat{\psi}_{y \rightarrow y^{\mathcal{C}}_i}^{l+1} =
\overbrace{
   \tilde{\psi}_{q \rightarrow c_i}^l+ 
    \underbrace{
        \overbrace{
        \hat{\psi}_{y \rightarrow y^{\mathcal{C}}_i}^{(l+1,\mathrm{up})} }^{\text{Scale alignment}}
        \circ \,
        \tilde{\psi}_{q \rightarrow c_i}^l
    }_{\text{Space alignment}}
}^{\text{Vector fusion}}.
\end{equation}
At the final decoder stage, we obtain the predicted global, full-resolution registration DVF \(\hat{\psi}_{y \rightarrow y^{\mathcal{C}}_i}^0\)
as the aggregation of all residual DVFs.
Note that all predicted DVFs represent pullback registration flows:
although the vectors originate at query coordinates and terminate at corresponding context locations,
they dictate the inverse grid sampling required to register context feature maps to the query space (see \cref{fig:deep_reg}).

\begin{figure}
    \centering    \includegraphics[width=\linewidth]{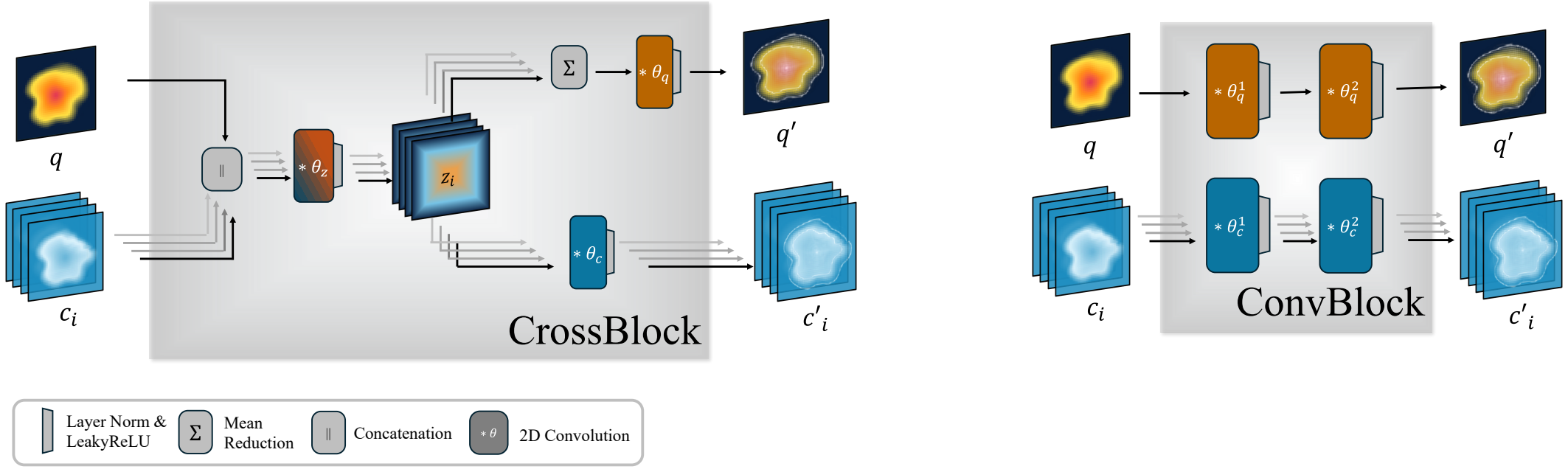}
    \caption{\textbf{Convolutional block and CrossBlock architectures.} The CrossBlock module was introduced by \citet{butoi2023universeg}.
     We employ an encoder that applies separate convolutions to the query and the context.} 
    \label{fig:crossblock_convblock}
\end{figure}

\begin{table}
\centering
\caption{Architectural details of ConvBlock, CrossBlock, and SpotBlock across the different levels \(l\) of the U-shaped architecture.
All convolutions have a stride of 1 and are padded to preserve the dimensions of the inputs.
\(\theta^Q\), \(\theta^K\), and \(\theta^V\) have no bias.}
\label{tab:module_parameters}
\renewcommand{\arraystretch}{1.5} %
\footnotesize %
\resizebox{\linewidth}{!}{%
\begin{tabular}{@{} l l l l @{}}
\toprule
& \multicolumn{3}{c}{\textbf{Module}} \\
\cmidrule(l){2-4}
\textbf{Level} & \textbf{ConvBlock} & \textbf{CrossBlock} & \textbf{SpotBlock} \\
\midrule

\(l=0\) & 
\(\begin{array}{@{}l@{}}
\theta^{(q,1)}, \theta^{(c,1)} : \text{Conv}(\text{out}=256, \text{ker}=3{\times}3) \\
\theta^{(q,2)}, \theta^{(c,2)} : \text{Conv}(\text{out}=256, \text{ker}=3{\times}3) 
\end{array}\) & 
\(\begin{array}{@{}l@{}}
\theta^z : \text{Conv}(\text{out}=256, \text{ker}=3{\times}3) \\
\theta^{q}, \theta^{c} : \text{Conv}(\text{out}=256, \text{ker}=3{\times}3) 
\end{array}\) & 
\(\begin{array}{@{}l@{}}
\theta^{Q}, \theta^{K} : \text{Conv}(\text{out}=16, \text{ker}=3{\times}3) \\
\theta^{V} : \text{Conv}(\text{out}=64, \text{ker}=3{\times}3) \\
\theta^{Z} : \text{Conv}(\text{out}=64, \text{ker}=3{\times}3) \\
\theta^{q}, \theta^{c} : \text{Conv}(\text{out}=64, \text{ker}=3{\times}3) 
\end{array}\) \\

\cmidrule(l){2-4}
\(N_{\text{params}}\) & 1.2\text{M} &  1.2\text{M} & 0.6\text{M} \\
\midrule

\(l=1\) & 
\(\begin{array}{@{}l@{}}
\theta^{(q,1)}, \theta^{(c,1)} : \text{Conv}(\text{out}=256, \text{ker}=3{\times}3) \\
\theta^{(q,2)}, \theta^{(c,2)} : \text{Conv}(\text{out}=256, \text{ker}=3{\times}3)
\end{array}\) & 
\(\begin{array}{@{}l@{}}
\theta^z : \text{Conv}(\text{out}=256, \text{ker}=3{\times}3) \\
\theta^{q}, \theta^{c} : \text{Conv}(\text{out}=256, \text{ker}=3{\times}3)
\end{array}\) & 
\(\begin{array}{@{}l@{}}
\theta^{Q}, \theta^{K} : \text{Conv}(\text{out}=32, \text{ker}=3{\times}3) \\
\theta^{V} : \text{Conv}(\text{out}=128, \text{ker}=3{\times}3) \\
\theta^{Z} : \text{Conv}(\text{out}=128, \text{ker}=3{\times}3) \\
\theta^{q}, \theta^{c} : \text{Conv}(\text{out}=128, \text{ker}=3{\times}3) 
\end{array}\) \\

\cmidrule(l){2-4}
\(N_{\text{params}}\)  & 2.4\text{M} &  2.4\text{M} & 1.9\text{M} \\
\midrule

\(l=2, 3\) & 
\(\begin{array}{@{}l@{}}
\theta^{(q,1)}, \theta^{(c,1)} : \text{Conv}(\text{out}=256, \text{ker}=3{\times}3) \\
\theta^{(q,2)}, \theta^{(c,2)} : \text{Conv}(\text{out}=256, \text{ker}=3{\times}3) 
\end{array}\) & 
\(\begin{array}{@{}l@{}}
\theta^z : \text{Conv}(\text{out}=256, \text{ker}=3{\times}3) \\
\theta^{q}, \theta^{c} : \text{Conv}(\text{out}=256, \text{ker}=3{\times}3) 
\end{array}\) & 
\(\begin{array}{@{}l@{}}
\theta^{Q}, \theta^{K} : \text{Conv}(\text{out}=64, \text{ker}=3{\times}3) \\
\theta^{V} : \text{Conv}(\text{out}=256, \text{ker}=3{\times}3) \\
\theta^{Z} : \text{Conv}(\text{out}=256, \text{ker}=3{\times}3) \\
\theta^{q}, \theta^{c} : \text{Conv}(\text{out}=256, \text{ker}=3{\times}3) 
\end{array}\) \\

\cmidrule(l){2-4}
\(N_{\text{params}}\) & 2.4\text{M} &  2.4\text{M} & 4.7\text{M} \\

\midrule

\( \underset{\text{Bottleneck}}{l= 4} \) & 
 & 
\(\begin{array}{@{}l@{}}
\theta^z : \text{Conv}(\text{out}=256, \text{ker}=3{\times}3) \\
\theta^{q}, \theta^{c} : \text{Conv}(\text{out}=256, \text{ker}=3{\times}3) 
\end{array}\) & 
\(\begin{array}{@{}l@{}}
\theta^{Q}, \theta^{K} : \text{Conv}(\text{out}=16,\text{ker}=3{\times}3) \\
\theta^{V} : \text{Conv}(\text{out}=64, \text{ker}=3{\times}3) \\
\theta^{Z} : \text{Conv}(\text{out}=64, \text{ker}=3{\times}3) \\
\theta^{q}, \theta^{c} : \text{Conv}(\text{out}=64, \text{ker}=3{\times}3) 
\end{array}\) \\

\cmidrule(l){2-4}
\(N_{\text{params}}\) & - &  2.4\text{M} & 3.2\text{M} \\
\bottomrule
\end{tabular}%
} %
\end{table} 
\subsection{SpotBlock in depth}\label{sec:sb_details}

\paragraph{Soft Registration Mechanism (SRM)}\label{sec:srm_details}

As explained in \cref{sec:spotblock}, the dense local attention between the query and the context pixels
is computed based on three tensors \(Q \in \mathbb{R}^{H \times W \times F}\),
\(\mathbf{K}\in \mathbb{R}^{S \times N \times H \times W \times F}\) and \(\mathbf{V}\in \mathbb{R}^{S \times N \times H \times W \times F_\nu}\).
We detail how these tensors are obtained below.   
First, convolution layers are applied separately to the input query features \(q\) and the context features \(C\): 
\begin{subequations}
\label{eq:spotblock_qkv}
\begin{align}
    Q &= \mathrm{LN}(\sigma(\mathrm{Conv}(q,\theta^{Q}))) \\
    K_i &= \mathrm{LN}(\sigma(\mathrm{Conv}(c_i,\theta^{K}))) \text{ for } i = 1,2,\dots,S \\
    V_i &= \mathrm{LN}(\sigma(\mathrm{Conv}(c_i,\theta^{V}))) \text{ for } i = 1,2,\dots,S
\end{align}
\end{subequations}
where \(\mathrm{LN}\) denotes layer normalization and \(\sigma\) is the LeakyReLU activation function.
Note that the same convolution kernels \(\theta^{K}\) and \(\theta^{V}\) are applied to all context samples.
Next, \(K_i\) and \(V_i\) are repeated and offset according to the neighborhood structure \(\Delta_{\mathcal{N}}\) so as to align the query features with the features derived from neighboring pixels in the context at 
position \(p\):
\begin{align*}
    \mathbf{K}_{i, j}[p] &= K_i[p + \Delta_j] \text{ for } j = 1,2,\dots,N \\
    \mathbf{V}_{i, j}[p] &= V_i[p + \Delta_j]  \text{ for } j = 1,2,\dots,N
\end{align*}
The dense local attention \(A^{\mathcal{N}}\) is then computed following \cref{eq:match_func}.
The tensor contraction operator \(\times_F\) used in this equation collapses 
the shared feature dimension of \(Q\) and \(\mathbf{K}_i\) by performing an inner product along this axis.
We break down the effect of this operator below:
\begin{align*}
    (Q \times_F \mathbf{K}_i)[j, h, w] &= \sum_{m \in [1, F]} Q[h, w, m]\mathbf{K}_i[j, h, w, m] \\
                              &= \sum_{m \in [1, F]} Q[h, w, m]K_i[h+\Delta^0_j, w+\Delta^1_j, m]
\end{align*}
for all \((j, h, w) \in [1, N] \times [1, H] \times [1, W]\).
The dense local attention \(A^{\mathcal{N}}\) enables the computation of the softly registered context maps 
\(\nu_i\) according to \cref{eq:soft_registration}.

\begin{figure}
    \centering\includegraphics[width=0.8\linewidth]{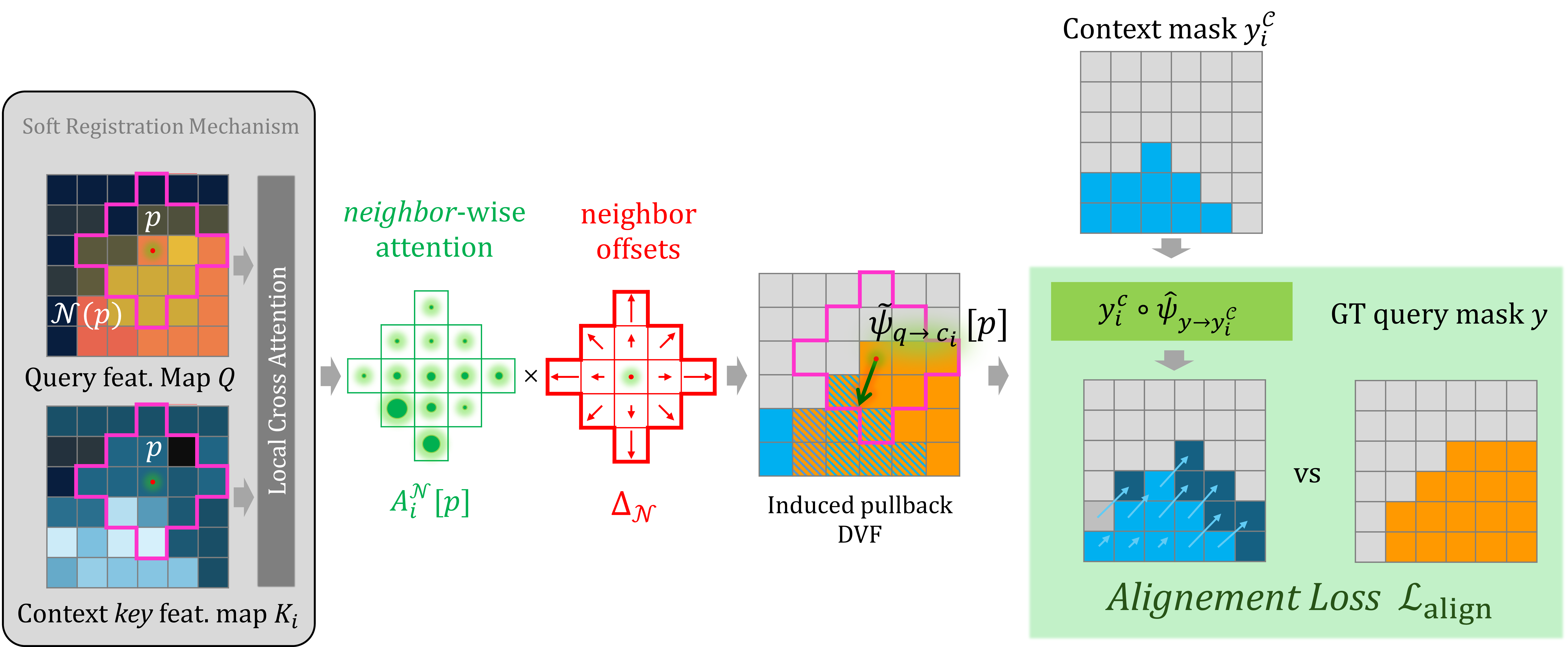}
    \caption{\textbf{Alignment loss}. For a pixel \(p\) and a context example \(i\), the displacement vector \(\tilde{\psi}_{q\rightarrow c_i}[p]\)
    is obtained by weighting the neighborhood offsets \(\Delta_{\mathcal{N}}\) by the query--context neighbor-wise similarities.
    When \(p\) belongs to the query mask, the registration loss encourages \(\tilde{\psi}_{q\rightarrow c_i}[p]\) 
    to point toward the context mask \(y_i^{\mathcal{C}}\). This encourages the query features within the query mask to be closer
    to the context features of pixels inside the context masks than to those outside.}
    \label{fig:deep_reg}
\end{figure}

\paragraph{Dense Context Pooling (DCP)}

The DCP step selects relevant information across the context.
We exploit the previously computed neighbor-wise query-to-context similarity \(Q \times_F \mathbf{K}\) in \cref{eq:context_match_score}
to compute a pixel-wise context attention \(A^{\mathcal{C}}\).
\(Q \times_F \mathbf{K}\) is reweighted by the attention \(A^{\mathcal{N}}\) and collapsed across the \textit{neighbor} dimension.
The motivation for this reweighting, instead of simple averaging, 
is that the dense context attention \(A^\mathcal{C}_i[p]\) between the query and context \(i\) at pixel \(p\)
should be high if there is at least one pixel within the neighborhood of \(p\) in \(K_i\) that matches \(Q[p]\).
As illustrated in \cref{fig:deep_reg}, if we were to only average the similarities across \(\mathcal{N}[p]\), the overall score
would be low, discarding information from a relevant context example.

As in \citet{butoi2023universeg}, we merge the query and context features via concatenation,
forming \(Z\in \mathbb{R}^{S\times H\times W\times F_z}\). In our case, 
the spatial coherence of this concatenation is strengthened by the soft registration step:
context maps and query maps are fused after being aligned.
Precisely, \(Z\) is defined as:
\begin{align}
    Z_i = \mathrm{LN}(\sigma(\mathrm{Conv}(q \parallel \nu_i, \theta^Z))) \text{ for } i = 1,2,\dots,S
\end{align}
The dense context attention \(A^\mathcal{C}\) is used to aggregate these merged 
query-context maps (\cref{eq:dcp}) to compute the updated query feature map.

The final outputs of the SpotBlock \((q^\prime, C^\prime)\) are obtained after a last convolution step:
\begin{align}
    q^\prime &= \mathrm{LN}(\sigma(\mathrm{Conv}(\zeta, \theta^q))) \label{eq:spotblock_qprime} \\ 
    c^\prime_i &= \mathrm{LN}(\sigma(\mathrm{Conv}(Z_i, \theta^c)))  \text{ for } i = 1,2,\dots,S   \label{eq:spotblock_cprime}
\end{align}

The dimensions of all the convolution kernels used in OmniSeg are detailed in \cref{tab:module_parameters}.

\section{Contrastive effect of the registration loss} \label{sec:contrastive_effect}

As explained in the main body of the article, at every level \(l\), 
SpotBlock modules, and more specifically the Soft Registration Mechanism, 
induce DVFs \(\tilde{\psi}_{q \rightarrow c_i}[p]\) that register context features onto the query grid (see \cref{eq:pullback_dvf}).
We explicitly supervise these DVFs by evaluating how well they register the context masks \(y^{\mathcal{C}}_i\) onto the query mask \(y\), thereby defining a loss \(\mathcal{L}_{\mathrm{align}}\). 

Our experiments show that this loss boosts in-context segmentation performance. 
We argue that the synergy between this deep registration loss and the segmentation objective arises because the gradient of
\(\mathcal{L}_{\mathrm{align}}\) has a pixel-wise contrastive effect on the query feature maps, as we detail below.
More specifically, it moves the pixel features in the query foreground toward the features in context foregrounds and away from the features in context backgrounds.
The converse holds for query background features \textit{mutatis mutandis}.
Indeed, because the DVFs are computed in closed form from the attention weights, they depend on the learned query and context features (\cref{eq:spotblock_qkv}).
Optimizing \(\mathcal{L}_{\mathrm{align}}\) thus has a direct effect on these representations.

For simplicity, let us assume that \(\tilde{\psi}= \hat{\psi}\), which holds at the bottleneck of OmniSeg (see \cref{eq:dvf_composition}).
The same reasoning extends to downstream decoder blocks. 
Adapting the definition of \(\mathcal{L}_{\mathrm{align}}\) for a given context \(i\), we get:
\begin{align}
    \mathcal{L}_{\mathrm{align}}(\hat{\psi}_{y \rightarrow y^{\mathcal{C}}_i} \ ; \ y, y^{\mathcal{C}}_i) = \mathcal{L}_{\Dice}( y^{\mathcal{C}}_i \circ \tilde{\psi}_{q \rightarrow c_i} \ ; \ y) = 1 -  \Dice(\tilde{y}_i, y)
\end{align}

Minimizing this loss is equivalent to maximizing the Dice score between the registered context mask \(y^{\mathcal{C}}_i \circ \tilde{\psi}_{q \rightarrow c_i}\) 
and the query mask \(y\). To lighten notation, we write \(\tilde{y}_i = y^{\mathcal{C}}_i \circ \tilde{\psi}_{q \rightarrow c_i}\).
As \(y\) and \(y^{\mathcal{C}}_i\) are binary masks, the soft Dice score can be expressed as:
\begin{equation}
        \Dice(\tilde{y}_i, y) = 2\frac{
        \sum\limits_{p\in \text{pixels}} y[p]\,\tilde{y}_i[p]
    }{
      \sum\limits_{p\in \text{pixels}} y[p]^2 + \tilde{y}_i[p]^2
    } = \frac{2\,\mathcal{I}}{\mathcal{U}}\label{eq:dice_score}
\end{equation}

The numerator \(\mathcal{I}\) quantifies the overlap of the two masks, while the denominator \(\mathcal{U}\) has a normalization and regularization role, encouraging them to have similar sizes.
Let us derive the gradient of \cref{eq:dice_score} with respect to the model parameters \(\theta\). First, we express the gradients of \(\mathcal{I}\) and  \(\mathcal{U}\) separately:
\begin{align}
    \nabla_\theta \mathcal{I} = \sum\limits_{p\in \text{pixels}} y[p]\, \nabla_\theta \tilde{y}_i[p]
    \qquad \text{and} \qquad
    \nabla_\theta \mathcal{U} = 2\sum\limits_{p\in \text{pixels}} \tilde{y}_i[p]\, \nabla_\theta \tilde{y}_i[p].
\end{align}
The quotient rule then gives:
\begin{align}
    \nabla_\theta \Dice(\tilde{y}_i, y)
        & = \frac{2}{\mathcal{U}^2}\left( \mathcal{U} \, \nabla_\theta \mathcal{I} - \mathcal{I} \, \nabla_\theta \mathcal{U} \right) \notag \\ 
        & = \frac{2}{\mathcal{U}}\left( \nabla_\theta \mathcal{I} - \frac{\mathcal{I}}{\mathcal{U}}\, \nabla_\theta \mathcal{U} \right) \notag \\
        & = \frac{2}{\mathcal{U}} \sum\limits_{p\in \text{pixels}} \Big[ y[p]\, \nabla_\theta \tilde{y}_i[p] - \Dice(\tilde{y}_i, y)\,  \tilde{y}_i[p]\,  \nabla_\theta \tilde{y}_i[p] \Big] \notag \\
        & = \frac{2}{\mathcal{U}} \sum\limits_{p\in \text{pixels}} (y[p] - \tilde{y}_i[p]\Dice(\tilde{y}_i, y)) \, \nabla_\theta \tilde{y}_i[p] \label{eq:exact_dice_gradient}
\end{align}

Denoting \(\lambda[p] = y[p] - \tilde{y}_i[p]\Dice(\tilde{y}_i, y) \), we can write:
\begin{equation}
    \nabla_\theta \Dice(\tilde{y}_i, y) =  \frac{2}{\mathcal{U}} \sum\limits_{p\in \text{pixels}} \lambda[p] \, \nabla_\theta \tilde{y}_i[p] \label{eq:local_gradient}
\end{equation}
The gradient of the loss can therefore be analyzed at a pixel level. Since \(\Dice(\tilde{y}_i, y) \in[0,1]\), if \(p\) belongs to the query foreground (i.e.,\ \(y[p]=1\)) then \(\lambda[p] \geq 0\).
Otherwise, if \(p\) belongs to the query background then \(\lambda[p] \leq 0\). It remains to compute the per-pixel factor \(\nabla_\theta \tilde{y}_i[p]\) with respect to the pixel-wise local similarities (see \cref{eq:match_func}).
The chain rule gives:
\begin{align}
    \nabla_\theta \tilde{y}_i[p] = \nabla_\theta \left( y^{\mathcal{C}}_i[p+\tilde{\psi}_{q \rightarrow c_i}[p]] \right) & = \nabla_p y^{\mathcal{C}}_i[p+\tilde{\psi}_{q \rightarrow c_i}[p]] \cdot  \nabla_\theta  \tilde{\psi}_{q \rightarrow c_i}[p]
\end{align}

The first factor of this scalar product can be seen as the value at pixel \(p\) of the pullback of
the spatial gradient of \(y_i^{\mathcal{C}}\), i.e., \(\nabla_p y_i^{\mathcal{C}} \circ \tilde{\psi}_{q \rightarrow c_i}\). 
This gradient map \(\nabla_p y_i^{\mathcal{C}} \circ \tilde{\psi}_{q \rightarrow c_i}\) is non-zero only for pixels close to the border of the target.
It is close rather than \textit{exactly on} the border because we define \(y_i^{\mathcal{C}}\) outside its discrete grid through bilinear interpolation. 
In that case, it corresponds to the inward normal of the target boundary \(n^\ast[p]= \nabla_p y_i^{\mathcal{C}}[p+\tilde{\psi}_{q \rightarrow c_i}[p]]\).
Based on \cref{eq:pullback_dvf}, we get:
\begin{align}
        \nabla_\theta \tilde{y}_i[p] = \nabla_\theta \left(y_i^{\mathcal{C}}[p+\tilde{\psi}_{q \rightarrow c_i}[p]]\right) & = \sum_{j=1}^{N} (\Delta_j \cdot n^\ast[p] )  \nabla_\theta A^{\mathcal{N}}_{i, j}[p]. \label{eq:grad_scalar_prod}
\end{align}

Substituting this expression into \cref{eq:local_gradient}, we obtain \cref{eq:local_gradient_developped}:
\begin{equation*}
    \nabla_\theta \mathcal{L}_{\mathrm{align}}(\hat{\psi}_{y \rightarrow y^{\mathcal{C}}_i} \ ; \ y, y^{\mathcal{C}}_i) = - \frac{2}{\mathcal{U}} \sum\limits_{p\in \text{pixels}} \lambda[p] \,  \sum_{j=1}^{N} (\Delta_j \cdot n^\ast[p] )  \nabla_\theta A^{\mathcal{N}}_{i, j}[p] 
\end{equation*}

\begin{wrapfigure}{r}{0.3\textwidth} 
  \centering
  \vspace{-10pt} 
  \includegraphics[width=\linewidth]{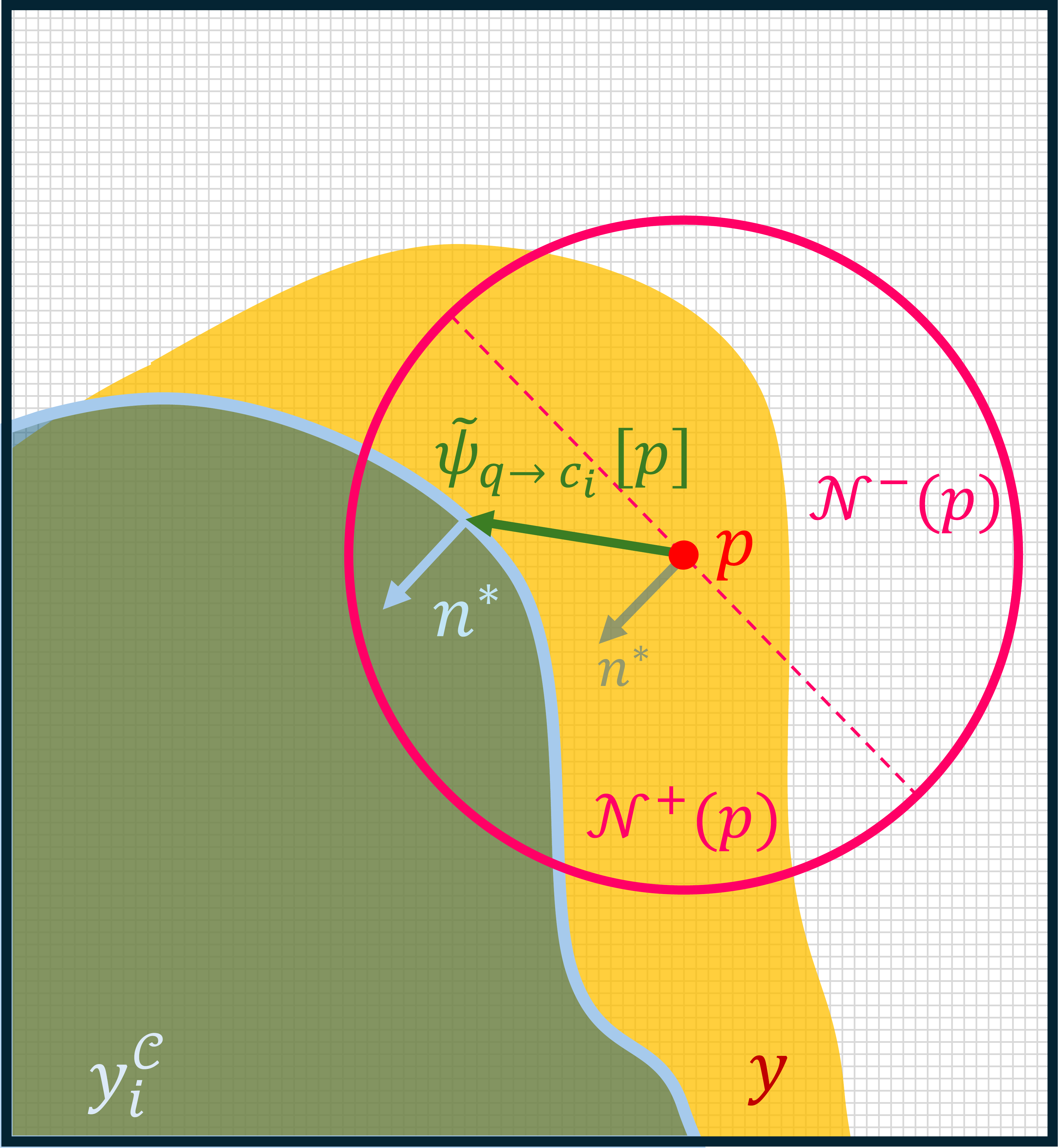}
  \vspace{-10pt} 
  \caption{\textbf{Local gradient effect}. Illustration of the terms of \cref{eq:grad_scalar_prod}.}\label{fig:gradient_analysis_fig}
  \vspace{-20pt}
\end{wrapfigure}

The neighborhood of \(p\), \(\mathcal{N}[p]\), can be split into two halves depending on whether \(\Delta_j \cdot n^\ast[p]\) is positive or negative.
The positive half \(\mathcal{N}[p]^+\) is oriented toward the interior of the mask \(y_i^{\mathcal{C}}\), and the negative half \(\mathcal{N}[p]^-\) in the opposite direction.
As a reminder, only the pixels \(p\) such that \(p+\tilde{\psi}_{q \rightarrow c_i}[p]\) lies near an edge of \(y_i^{\mathcal{C}}\) contribute to the gradient.
The fact that \(\tilde{\psi}_{q \rightarrow c_i}[p]\) is a convex combination of the neighborhood offsets implies that \(\mathcal{N}[p]\) intersects \(y^{\mathcal{C}}_i\).
Under the weak assumption that \(y^{\mathcal{C}}_i\) has locally low curvature, \(\mathcal{N}[p]^+\) will have a larger intersection with \(y^{\mathcal{C}}_i\) than \(\mathcal{N}[p]^-\) (see \cref{fig:gradient_analysis_fig}).
As such, favoring similarity with neighbors in \(\mathcal{N}[p]^+\) over \(\mathcal{N}[p]^-\) translates to encouraging query features at \(p\) to be closer to context features inside the context masks than outside; the symmetric argument holds when \(p\) is in the query background, pushing query features away from the context foreground and toward the context background.
Since \(A^{\mathcal{N}}_{i,j}[p] = \Softmax(Q[p]\!\cdot\!K_i[p+\Delta_j]/T)\), the sign of \(\lambda[p]\) dictates which half is favored when minimizing \(\mathcal{L}_{\mathrm{align}}\).

Bringing it all together:
\begin{itemize}
    \item If \(p\) belongs to the query foreground, i.e., \(y[p]=1\), then \(\lambda[p] \geq 0\). Based on \cref{eq:local_gradient_developped},
    minimizing \(\mathcal{L}_{\mathrm{align}}\) favors higher similarity between the query features \(Q[p]\) and the context key features \(K_i[p+\Delta_j]\) for neighbors \(j \in \mathcal{N}[p]^+\) and lower similarity for neighbors in \(\mathcal{N}[p]^-\).
    Therefore, the gradient reinforces the similarity between query and context pixel features belonging to the foreground and, conversely, pushes the query foreground features away from the context background features.
    \item Otherwise, if \(p\) belongs to the query background, i.e., \(y[p]=0\), then \(\lambda[p] \leq 0\). In that case, the effect is inverted. With the same reasoning,
    the gradient brings query and context pixel features belonging to the background closer together and separates the query background features from the context foreground features.
\end{itemize}
\cref{tab:local_gradient_signs} lays out these four sign combinations of \(\lambda[p]\) and \(\Delta_j \cdot n^\ast[p]\) reflecting the local configuration as a two-way table, 
together with their effect on the attention weight \(A^{\mathcal{N}}_{i,j}[p]\) and on the underlying features.
This analysis reveals a dense contrastive effect of the registration loss. Intuitively, this should help the segmentation objective by making the pixel features inside the query mask more distinguishable from those outside.
Note that this contrastive property is most effective near the overlap between the boundaries of the registered context masks and the query masks.
This further motivates our deep registration scheme, since these overlaps cover broader regions of the image at deeper levels of OmniSeg.

\begin{table}[t]
    \small
    \centering
    \caption{\textbf{Local configurations of the registration loss gradient.} This table summarizes how the registration loss
    \(\mathcal{L}_{\mathrm{align}}\) gradient affects the local query and context features depending on the local configuration.}
    \label{tab:local_gradient_signs}

    \newcolumntype{L}{>{\raggedright\arraybackslash}X}
    
    \begin{tabularx}{\linewidth}{L L L}
        \cmidrule[\heavyrulewidth](lr){2-3}
       
         & 
        \textbf{\(p\) is in the query foreground}  \newline {\small (\(y[p]=1 \Rightarrow \lambda[p]\geq 0\)) } & 
        \textbf{\(p\) is in the query background} \newline {\small (\(y[p]=0 \Rightarrow \lambda[p]\leq 0\)) } \\
        
        \midrule 
        
        \textbf{\(p+\Delta_j\) likely in the foreground of context \(i\)} \newline {\small (\(j\in\mathcal{N}[p]^+ \Leftrightarrow  \Delta_j\!\cdot\! n^\ast[p]>0\))} &
        \(\downarrow\mathcal{L}_{\mathrm{align}} \sim \ \uparrow A^{\mathcal{N}}_{i,j}[p]\) \newline \textbullet\ Query features \(Q[p]\) \textbf{pulled toward} context features \(K_i[p+\Delta_j]\). &
        \(\downarrow\mathcal{L}_{\mathrm{align}} \sim \ \downarrow A^{\mathcal{N}}_{i,j}[p]\) \newline \textbullet\ Query features \(Q[p]\) \textbf{pushed away} from context features \(K_i[p+\Delta_j]\).  \\
        \midrule
        
        \textbf{\(p+\Delta_j\) likely in the background of context \(i\)} \newline {\small (\(j\in\mathcal{N}[p]^- \Leftrightarrow  \Delta_j\!\cdot\! n^\ast[p]<0\))}& 
        \(\downarrow \mathcal{L}_{\mathrm{align}} \sim \ \downarrow A^{\mathcal{N}}_{i,j}[p]\)  \newline \textbullet\ Query features \(Q[p]\) \textbf{pushed away} from context  features \(K_i[p+\Delta_j]\). &
        \(\downarrow \mathcal{L}_{\mathrm{align}} \sim \ \uparrow A^{\mathcal{N}}_{i,j}[p]\) \newline  \textbullet\ Query features \(Q[p]\) \textbf{pulled toward} context features \(K_i[p+\Delta_j]\). \\
        \bottomrule
    \end{tabularx}
\end{table}

\section{Dataset}\label{sec:dataset_details}

We build our dataset by assembling multiple public datasets.
We relied in part on pre-existing multi-dataset collections, BiomedSegFM \citep{BiomedSegFM} and MedSegBench \citep{MedSegBench}.
Both provide pre-processed medical images and segmentation masks from multiple sources.
In our dataset, all multi-class segmentation masks are split into one binary mask per class.
We further convert instance segmentation masks into semantic segmentation masks. Following previous works~\citep{wong2025multiverseg, butoi2023universeg}, every image/mask pair is resized to \(128 \times 128\).

Our collection is organized into 80 subsets, each associated with a modality and a set of anatomical or pathological classes.
These subsets either correspond to a single source dataset or a subdivision defined in BiomedSegFM which may combine several sources. 

Furthermore, we group these 2D image/mask sample pairs per segmentation task.
We define a segmentation task as the triplet \((\mathrm{modality}, \mathrm{axis}, \mathrm{target})\).
Tasks for which fewer than 32 samples are available are filtered out. 

We randomly select 10\% of the training split to serve as an in-distribution validation split. 
Additionally, we built held-out validation and evaluation sets containing segmentation tasks and modalities left unseen during training in order to evaluate our model for task generalization.
Both splits cover at least two imaging modalities. 

\cref{tab:train_datasets,tab:test_heldout,tab:val_heldout} detail the composition of our dataset, its splits and subsets.
The column ``Exc/Tot'' denotes the number of anatomical targets that only appear in the associated dataset.

\begin{figure}
    \centering
    \includegraphics[width=0.8\linewidth]{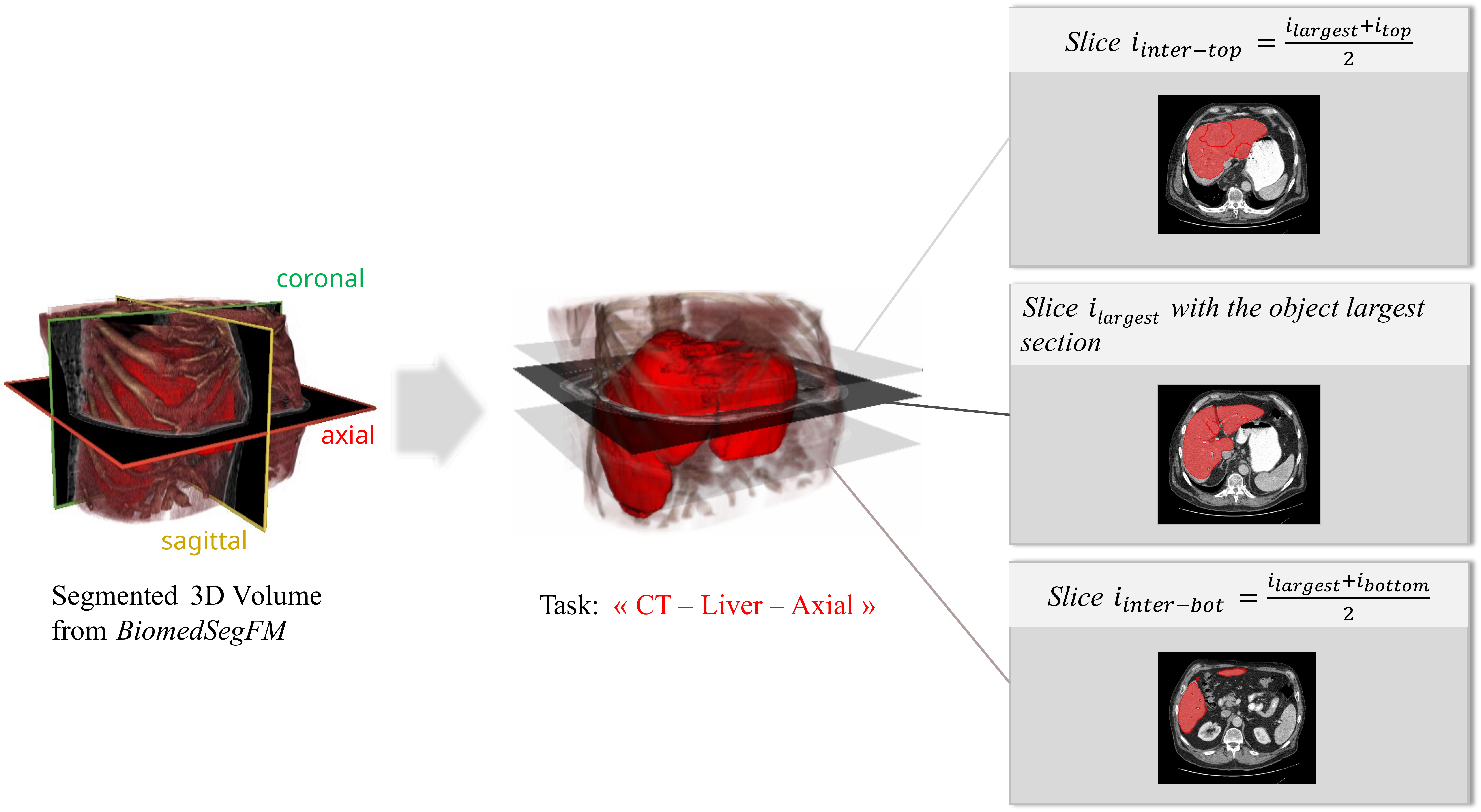}
    \caption{The 2D slice extraction process from 3D segmented volumes of \textbf{BiomedSegFM}.}
    \label{fig:slice_extraction}
\end{figure}

\paragraph{2D slice extraction} We defined a 2D slice extraction scheme to make use of 3D datasets and favor geometrical diversity across the slices.
As shown in \cref{fig:slice_extraction}, for each volume and 3D multilabel segmentation mask pair \((X, Y)\)
and each anatomical target \(j\) segmented in \(Y\), 
we extract 3 image slices and 2D binary masks per canonical axis (i.e., a total of 9 extracted 2D pairs per volume and per anatomical structure). 

For each axis, we extract the slice \(i_{\mathrm{largest}}\) displaying the largest section of the anatomical target \(j\).

\begin{equation}
    i_{\mathrm{largest}} = \underset{i\in \mathrm{axis}}{\argmax} \sum_{p\in \mathrm{slice}_i} \mathbf{1} (Y_i[p] = j)
\end{equation}

Two additional slices are selected at intermediate positions between this slice and the extremities \((i_{\mathrm{top}}, i_{\mathrm{bot.}})\) of the segmented target along the considered axis.

\begin{align*}
    i_{\mathrm{inter-top}} &= \frac{i_{\mathrm{largest}} + i_{\mathrm{top}}}{2} \\
    i_{\mathrm{inter-bot.}} &= \frac{i_{\mathrm{largest}} + i_{\mathrm{bot.}}}{2}
\end{align*}

The pairs of 2D images and binary segmentation masks are defined for each axis as \((X_i, \mathbf{1} (Y_i = j))\) for \(i \in \{ i_{\mathrm{inter-bot.}}, i_{\mathrm{largest}}, i_{\mathrm{inter-top}}\}\).

All images and masks are padded to a square shape. We discard pairs whose segmented target covers fewer than 9 pixels,
as well as pairs whose initial shape is too thin (e.g., when one axis of the original volume is small compared to the other), i.e.,
   \(\min(H,W) / \max(H,W)< 0.15\). 

\textbf{Remarks:}
\begin{itemize}
    \item RGB images of the fundus datasets are converted to grayscale.
    \item The training split of the dataset includes noisy samples due in particular to orientation mislabeling and image artifacts.
\end{itemize}

\begin{table}
    \caption{Training datasets. Datasets are split into training and in-distribution validation splits.}\label{tab:train_datasets}
    \centering
    \small
    \resizebox{\textwidth}{!}{
    \begin{tabular}{l l l c r r}
        \toprule
        \textbf{Modality} & \textbf{Subset} & \textbf{Target Description} & \textbf{Targets} & \textbf{Acquisitions} & \textbf{Samples} \\
        & & & \textbf{(Exc/Tot)} & & \\
        \midrule
        \shortstack[l]{CT \\ (1,292,815)} &  Abdomen1K \citep{Ma-2021-AbdomenCT-1K, FLARE21-MIA} &  \textit{Abdomen organs} &  0/5 &  1,000 &  44,733 \\
         & \cellcolor{gray!15}AbdomenAtlas~\citep{li2024abdomenatlas} & \cellcolor{gray!15}\textit{Abdomen organs} & \cellcolor{gray!15}1/13 & \cellcolor{gray!15}8,128 & \cellcolor{gray!15}833,537 \\
         &  AdrenalTumor  \citep{Adrenal-ACC-Ki67} &  \textit{Adrenal gland lesions} &  1/1 &  48 &  348 \\
         & \cellcolor{gray!15}Aeropath~\citep{stoverud2024aeropath} & \cellcolor{gray!15}\textit{Airways} & \cellcolor{gray!15}1/1 & \cellcolor{gray!15}27 & \cellcolor{gray!15}243 \\
         &  AirwayTree~\citep{zhang2023multi} & \textit{ Airway tree} &  1/1 &  280 &  2,520 \\
         & \cellcolor{gray!15}Aorta~\citep{myronenko2023aorta} & \cellcolor{gray!15}\textit{Aortic Vessel Trees} & \cellcolor{gray!15}1/1 & \cellcolor{gray!15}51 & \cellcolor{gray!15}456 \\
         &  COVID19-Infection~\citep{roth2022rapid} &  \textit{Covid-19 Infection in CTs} &  1/1 &  198 &  8,808 \\
         & \cellcolor{gray!15}ColonTumor~\citep{antonelli2022medical} & \cellcolor{gray!15}\textit{Colon cancer primaries} & \cellcolor{gray!15}1/1 & \cellcolor{gray!15}114 & \cellcolor{gray!15}487 \\
         &  KidneyTumor~\citep{heller2021state} &  \textit{Kidney lesions}  &  1/1 &  441 &  4,934 \\
         & \cellcolor{gray!15}LiverTumor~\citep{antonelli2022medical, HCC-TACE}\ & \cellcolor{gray!15}\textit{Liver lesions} & \cellcolor{gray!15}1/1 & \cellcolor{gray!15}656 & \cellcolor{gray!15}6,534 \\
         &  LungLesion~\citep{antonelli2022medical, bakr2018radiogenomic} &  \textit{Lung lesions} &  1/1 &  6,969 &  17,400 \\
         & \cellcolor{gray!15}Lymph Node~\citep{CTLymphNodes, engelson2024lnq} & \cellcolor{gray!15}\textit{Lymph node} & \cellcolor{gray!15}1/1 & \cellcolor{gray!15}981 & \cellcolor{gray!15}7,715 \\
         &  PancreasTumor~\citep{antonelli2022medical} &  \textit{Pancreas tumors} &  1/1 &  593 &  2,778 \\
         & \cellcolor{gray!15}SegRap HeadNeckTumor~\citep{SegRap2023}& \cellcolor{gray!15}\textit{Head-Neck Lesions} & \cellcolor{gray!15}1/1 & \cellcolor{gray!15}216 & \cellcolor{gray!15}1,854 \\
         &  ThoracicOrgans~\citep{LCTSC} &  \textit{Chest organs} &  0/5 &  54 &  2,398 \\
         & \cellcolor{gray!15}TopCoW24~\citep{topcowchallenge} & \cellcolor{gray!15}\textit{Circle of Willis} & \cellcolor{gray!15}0/1 & \cellcolor{gray!15}125 & \cellcolor{gray!15}1,023 \\
         &  TotalSeg cardiac~\citep{wasserthal2023totalsegmentator} &  \textit{Cardiovascular structures} &  9/18 &  1,057 &  108,532 \\
         & \cellcolor{gray!15}TotalSeg organs~\citep{wasserthal2023totalsegmentator} & \cellcolor{gray!15} \textit{Abdomen organs} & \cellcolor{gray!15}9/24 & \cellcolor{gray!15}1,059 & \cellcolor{gray!15}141,166 \\
         &  TotalSeg-vertebrae~\citep{wasserthal2023totalsegmentator} &   \textit{Vertebrae} &  25/26 &  557 &  82,767 \\
         & \cellcolor{gray!15}WholeBodyTumor~\citep{autoPET-data} & \cellcolor{gray!15}\textit{Tumorous lesions} & \cellcolor{gray!15}0/1 & \cellcolor{gray!15}408 & \cellcolor{gray!15}24,582 \\
        \midrule
        \shortstack[l]{MRI \\ (205,635)} &  AMOS~\citep{ji2022amos} & \textit{Abdomen organs} &  1/15 &  54 &  6,263 \\
         & \cellcolor{gray!15}BraTS-T1c~\citep{brats14} & \cellcolor{gray!15}\textit{Brain lesions} & \cellcolor{gray!15}0/4 & \cellcolor{gray!15}1,215 & \cellcolor{gray!15}30,273 \\
         &  BraTS-T1n~\citep{brats14} &  \textit{Brain lesions}  &  0/4 &  1,215 &  30,486 \\
         & \cellcolor{gray!15}BraTS-T2f~\citep{brats14} & \cellcolor{gray!15}\textit{Brain lesions}  & \cellcolor{gray!15}0/4 & \cellcolor{gray!15}1,215 & \cellcolor{gray!15}30,319 \\
         &  BraTS-T2w~\citep{brats14}&  \textit{Brain lesions}  &  0/4 &  1,215 &  30,549 \\
         & \cellcolor{gray!15}CHAOS-T1~\citep{kavur2021chaos} & \cellcolor{gray!15}\textit{Abdomen organs}  & \cellcolor{gray!15}0/4 & \cellcolor{gray!15}18 & \cellcolor{gray!15}646 \\
         &  CHAOS-T2~\citep{kavur2021chaos} &  \textit{Abdomen organs} &  0/4 &  18 &  648 \\
         & \cellcolor{gray!15}CervicalCancer~\citep{bowen2018tumor} & \cellcolor{gray!15}\textit{Cervical Cancer Tumor} & \cellcolor{gray!15}1/1 & \cellcolor{gray!15}7 & \cellcolor{gray!15}32 \\
         &  HNTS-MRG~\citep{HNTSMRG} & \textit{Head and Neck Tumors} &  1/1 &  261 &  4,514 \\
         & \cellcolor{gray!15}ISLES ADC \citep{hernandez2022isles} & \cellcolor{gray!15}\textit{Stroke Lesions} & \cellcolor{gray!15}0/1 & \cellcolor{gray!15}212 & \cellcolor{gray!15}2,607 \\
         &  ISLES DWI~\citep{hernandez2022isles}  & \textit{Stroke Lesions} &  0/1 &  212 &  2,660 \\
         & \cellcolor{gray!15}ProstateADC~\citep{antonelli2022medical} & \cellcolor{gray!15}\textit{Transition Zone} & \cellcolor{gray!15}1/1 & \cellcolor{gray!15}257 & \cellcolor{gray!15}1,975 \\
         &  ProstateT2~\citep{antonelli2022medical, bloch2015nci, litjens2014evaluation} &  \textit{Prostate} &  0/1 &  386 &  3,325 \\
         & \cellcolor{gray!15}QIN-PROSTATE-Lesion \citep{QIN-PROSTATE} & \cellcolor{gray!15}\textit{Prostate lesions} & \cellcolor{gray!15}1/1 & \cellcolor{gray!15}59 & \cellcolor{gray!15}123 \\
         &  RESECT~\citep{pace2024hvsmr} &  \textit{Brain Tumor} &  0/1 &  23 &  129 \\
         & \cellcolor{gray!15}SegThy~\citep{kronke2022tracked} & \cellcolor{gray!15}\textit{Thyroid and blood vessels}& \cellcolor{gray!15}2/5 & \cellcolor{gray!15}14 & \cellcolor{gray!15}617 \\
         &  Spider IVD~\citep{spider} &  \textit{Intervertebral Discs} &  0/1 &  289 &  3,779 \\
         & \cellcolor{gray!15}Spider Spine \citep{spider}  & \cellcolor{gray!15}\textit{Spinal Canal} & \cellcolor{gray!15}1/1 & \cellcolor{gray!15}293 & \cellcolor{gray!15}879 \\
         &  Spider Vertebrae~\citep{spider}  &  \textit{Vertebrae} &  0/1 &  253 &  3,586 \\
         & \cellcolor{gray!15}CrossMoDA~\citep{CrossMoDA} & \cellcolor{gray!15}\textit{Tumor and Cochlea} & \cellcolor{gray!15}2/4 & \cellcolor{gray!15}205 & \cellcolor{gray!15}2,234 \\
         &  TopCoW24~\citep{topcowchallenge} &  \textit{Brain blood vessels} &  0/1 &  125 &  1,111 \\
         & \cellcolor{gray!15}TotalSeg~\citep{TotalSegmentatorMR} & \cellcolor{gray!15}\textit{Abdomen organs} & \cellcolor{gray!15}0/46 & \cellcolor{gray!15}227 & \cellcolor{gray!15}37,570 \\
         &  WMH FLAIR~\citep{kuijf2019standardized} &  \textit{White matter hyperintensities} &  0/1 &  153 &  5,590\\
         & \cellcolor{gray!15}WMH T1~\citep{kuijf2019standardized} & \cellcolor{gray!15}\textit{White matter hyperintensities} & \cellcolor{gray!15}0/1 & \cellcolor{gray!15}153 & \cellcolor{gray!15}5,720 \\
        \midrule
        \shortstack[l]{US \\ (26,617)} &  Cardiac~\citep{leclerc2019deep} &  \textit{Heart chamber in US sequence} &  0/3 &  900 &  7,510 \\
         & \cellcolor{gray!15}Low-limb-Leg~\citep{duque2024ultrasound} & \cellcolor{gray!15}\textit{Leg muscles} & \cellcolor{gray!15}2/3 & \cellcolor{gray!15}32 & \cellcolor{gray!15}864 \\
         &  RESECT~\citep{behboodi2024open} &  \textit{Brain Tumors} &  0/1 &  158 &  8,370 \\
         & \cellcolor{gray!15}SegThy~\citep{kronke2022tracked} & \cellcolor{gray!15}\textit{Thyroid and blood vessels}& \cellcolor{gray!15}2/3 & \cellcolor{gray!15}22 & \cellcolor{gray!15}585 \\
         & AbdomenUS~\citep{vitale2020improving} & \textit{Abdomen Organs}& 4/8 & 566 & 1,711 \\
         & \cellcolor{gray!15}MuscleUS~\citep{marzola2021deep} & \cellcolor{gray!15}\textit{Limb Muscles}& \cellcolor{gray!15}2/3 & \cellcolor{gray!15}1,688 & \cellcolor{gray!15}8,169 \\
        \midrule
        \shortstack[l]{Microscopy \\ (36,314)} &  AxonEM~\citep{wei2021axonem} & \textit{Axon} &  1/1 &  17 &  767 \\
         & \cellcolor{gray!15}MUCIC-HL60~\citep{svoboda2009generation} & \cellcolor{gray!15}\textit{Cell Nuclei} & \cellcolor{gray!15}1/1 & \cellcolor{gray!15}120 & \cellcolor{gray!15}7,186 \\
         &  NIS3D~\citep{zheng2023nis3d} &  \textit{Nuclei} &  0/1 &  6 &  2,564 \\
         & \cellcolor{gray!15}SELMA3D AD plaques~\citep{SELMA3D-1} & \cellcolor{gray!15}\textit{Alzheimer's Disease Plaque} & \cellcolor{gray!15}1/1 & \cellcolor{gray!15}30 & \cellcolor{gray!15}3,331 \\
         &  SELMA3D neural activity~\citep{SELMA3D-1} &  \textit{Neural Activity} &  1/1 &  18 &  3,237 \\
         & \cellcolor{gray!15}SELMA3D nucleus~\citep{SELMA3D-1} & \cellcolor{gray!15}\textit{Nucleus} & \cellcolor{gray!15}0/1 & \cellcolor{gray!15}11 & \cellcolor{gray!15}5,129 \\
         &  SELMA3D vessel~\citep{SELMA3D-1} &  \textit{Vessels} &  1/1 &  21 &  1,009\\
         & \cellcolor{gray!15}CREMI~\citep{CREMI2016} & \cellcolor{gray!15}\textit{Synaptic Clefts} & \cellcolor{gray!15}1/1 & \cellcolor{gray!15}3 & \cellcolor{gray!15}2,594 \\
         &  NUCMM~\citep{lin2021nucmm} &  \textit{Nuclei} &  0/1 &  49 &  8,416 \\
         & \cellcolor{gray!15}UroCell Endolysosomes~\citep{ZerovnikMekuc2020} & \cellcolor{gray!15}\textit{Endolysosomes} & \cellcolor{gray!15}1/1 & \cellcolor{gray!15}5 & \cellcolor{gray!15}403 \\
         &  UroCell Mitochondria~\citep{ZerovnikMekuc2020} &  \textit{Mitochondria} &  1/1 &  5 &  1,678 \\
        \midrule
        \shortstack[l]{X-Rays \\ (15,380)} &  Covid19-Radio~\citep{chowdhury2020can, rahman2021exploring} & \textit{Lungs} &  0/1 &  14,814 &  14,814 \\
        & \cellcolor{gray!15}LungXR~\citep{jaeger2013automatic, candemir2013lung} & \cellcolor{gray!15}\textit{Lungs} & \cellcolor{gray!15}0/1 & \cellcolor{gray!15}566 & \cellcolor{gray!15}566 \\
        \midrule
        \shortstack[l]{OCT \\ (703)} &  Cysto Fluid~\citep{cysto_fluid_2022} & \textit{Cystoid Macular Edema} &  1/1 &  703 &  703 \\
        \midrule
        \shortstack[l]{Fundus \\ (37)}  &  ChaseDB1~\citep{carballal2018automatic} & \textit{Vessels} &  0/1 &  19 &  19 \\
        & \cellcolor{gray!15}Drive~\citep{staal2004ridge} & \cellcolor{gray!15}\textit{Vessels} & \cellcolor{gray!15}0/1 & \cellcolor{gray!15}18 & \cellcolor{gray!15}18 \\
        \midrule
        \textbf{Total} & \textbf{66 Subsets} & & \textbf{155} & \textbf{50,812} & \textbf{1,577,501} \\
        \bottomrule
    \end{tabular}
    }
\end{table}

\nocite{simpson2019large, SELMA3D-1, SELMA3D-2, SELMA3D-3, SELMA3D-4, autoPET-summary, brats18, TCIA, zheng2021alleviating, yu2022break, qin2019airwaynet, 
kiser2021novel, segTransfer, bassi2024touchstone, brahmi2024exploring, brahmi2024automatic,
LiTS}

\begin{figure}
    \centering
    \includegraphics[width=\linewidth]{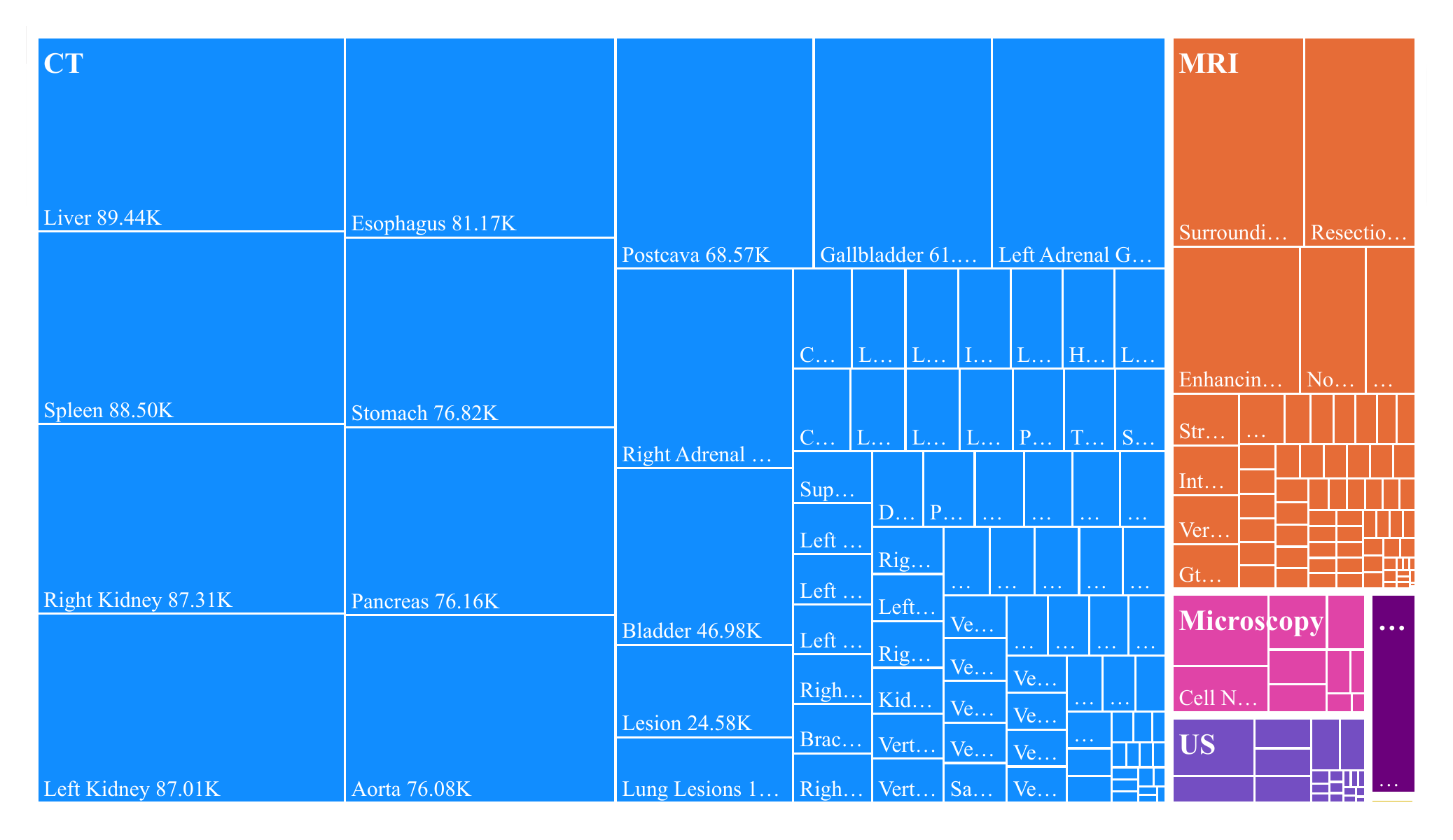}
    \caption{Distribution of images per modality and target class in the training split. To compensate for the imbalance between modalities, we employ a uniform task sampling strategy during the training of the final model.}
    \label{fig:train_data_rep}
\end{figure}

\begin{table}
     \caption{\textbf{Out-of-domain validation datasets}. These subsets contain held-out target classes. We used this split to validate the generalization capabilities of the model during training.}\label{tab:val_heldout}
    \centering
    \small 
    \resizebox{\textwidth}{!}{
    \begin{tabular}{l l l c r r}
        \toprule
        \textbf{Modality} & \textbf{Subset} & \textbf{Target Description} & \textbf{Targets} & \textbf{Acquisitions} & \textbf{Samples} \\
        & & & \textbf{(Exc/Tot)} & & \\
        \midrule
        \shortstack[l]{CT \\ (16,789)} &  HaN-Seg~\citep{podobnik2023han} &  \textit{Head neck organs}&  23/29 &  38 &  9,260 \\
         & \cellcolor{gray!15}Lung~\citep{MP-COVID-19-SegBenchmark, kiser2021novel, antonelli2022medical} & \cellcolor{gray!15}\textit{Lungs in chest CT} & \cellcolor{gray!15}0/2 & \cellcolor{gray!15}419 & \cellcolor{gray!15}7,529 \\
        \midrule
        \shortstack[l]{MRI \\ (8,486)} &  HVSMR~\citep{pace2024hvsmr} &  \textit{Heart anatomy} &  3/8 &  120 &  8,324 \\
         & \cellcolor{gray!15}Left Atrium~\citep{antonelli2022medical} & \cellcolor{gray!15}\textit{Heart anatomy} & \cellcolor{gray!15}0/1 & \cellcolor{gray!15}18 & \cellcolor{gray!15}162 \\
        \midrule
        \textbf{Total} & \textbf{4 Subsets} & & 39 & \textbf{595} & \textbf{25,275} \\
        \bottomrule
    \end{tabular}
    }
\end{table}

\begin{table}
     \caption{\textbf{Out-of-domain test subsets}. These subsets are used to evaluate OmniSeg's few-shot capabilities. They cover 
    tasks seen during training on other data sources as well as completely held-out ones.}\label{tab:test_heldout}
    \centering
    \small 
    \resizebox{\textwidth}{!}{
    \begin{tabular}{l l l c r r}
        \toprule
        \textbf{Modality} & \textbf{Subset} & \textbf{Description} & \textbf{Targets} & \textbf{Acquisitions} & \textbf{Samples} \\
        & & & \textbf{(Exc/Tot)} & & \\
        \midrule
        CT &  AMOS (CT)~\citep{ji2022amos} &  \textit{Abdominal organs} &  0/15 &  270 &  35,755 \\
         & \cellcolor{gray!15}TotalSeg muscles~\citep{wasserthal2023totalsegmentator} & \cellcolor{gray!15}\textit{Bones and muscles} & \cellcolor{gray!15}5/23 & \cellcolor{gray!15}1,097 & \cellcolor{gray!15}126,432 \\
        \midrule
        MRI &  Heart ACDC~\citep{ACDC} &  \textit{Heart structures} &  2/3 &  270 &  6,858 \\
         & \cellcolor{gray!15}IBD~\citep{zhong2025comprehensive} & \cellcolor{gray!15}\textit{Digestive system} & \cellcolor{gray!15}8/10 & \cellcolor{gray!15}114 & \cellcolor{gray!15}9,416 \\
        \midrule
        US &  BUID~\citep{al2020dataset} &  \textit{Breast lesions} &  2/2 &  647 &  647 \\
        \midrule
        Microscopy &  WBC~\citep{Zheng2018} &  \textit{White blood cells} &  1/2 &  400 &  800 \\
        \midrule
        XR &  PanDental~\citep{brahmi2025panoramic} &  \textit{Jaw in dental XR} &  1/1 &  116 &  116 \\
        & \cellcolor{gray!15}HipXRay~\citep{gut2021x} & \cellcolor{gray!15}\textit{Hip joint in XR} & \cellcolor{gray!15}2/2 & \cellcolor{gray!15}140 & \cellcolor{gray!15}280 \\
        &  SCR~\citep{van2006segmentation} &  \textit{Lungs, Clavicles and Heart } &  4/5 &  1,235 &  1,235 \\
        \midrule
        PET &  autoPET~\citep{autoPET-data} &  \textit{Tumor lesions in FDG PET} &  0/1 &  623 &  55,966 \\
        \midrule
        \textbf{Total} & \textbf{10 Subsets} & & \textbf{62} & \textbf{4,912} & \textbf{237,535} \\
        \bottomrule
    \end{tabular}
    }
\end{table}

\begin{figure}
    \centering
    \includegraphics[width=\linewidth]{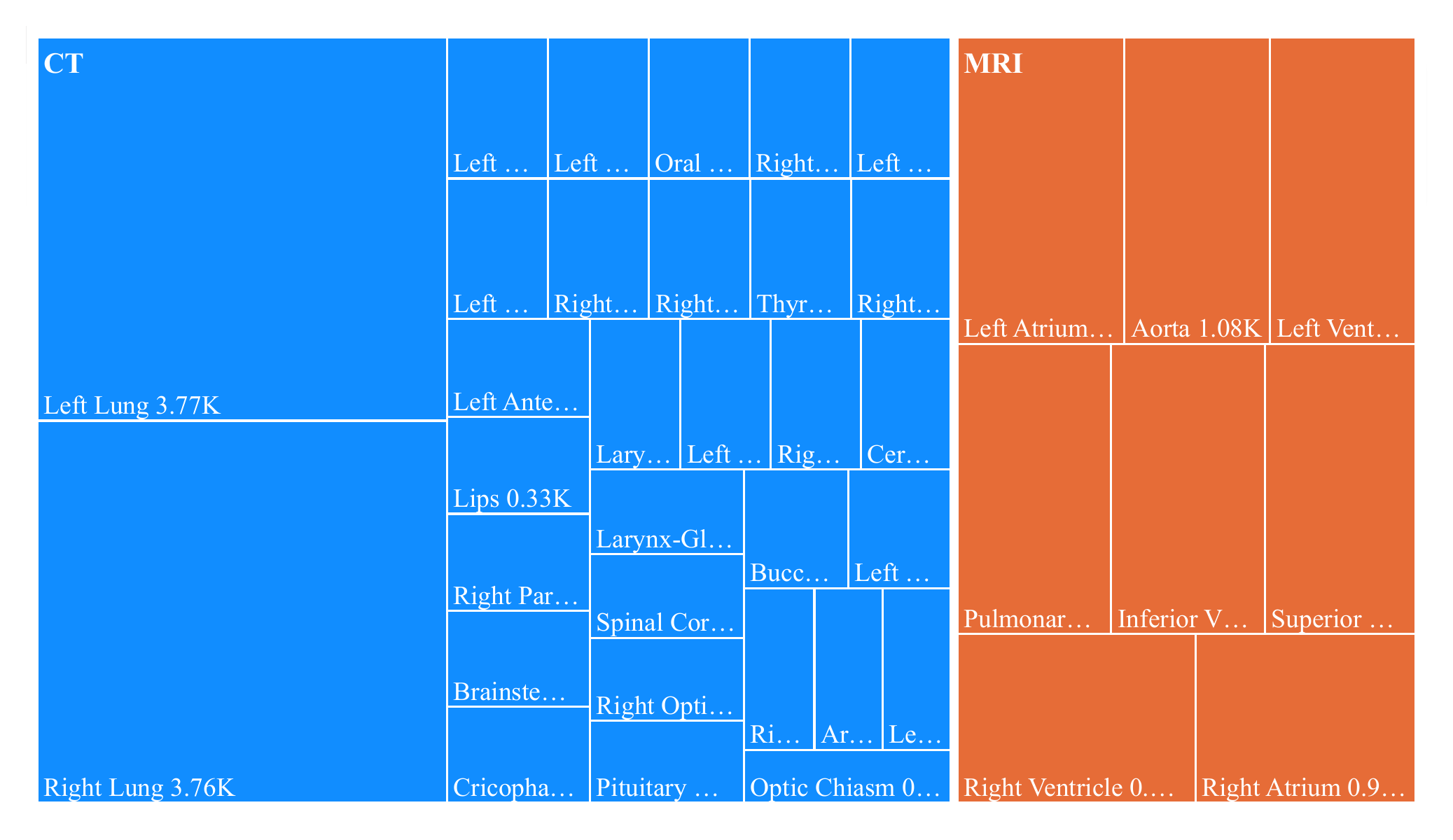}
    \caption{Distribution of images per modality and target class in the held-out validation split. The validation split includes both seen and unseen structures during training.}
    \label{fig:val_data_rep}
\end{figure}

\begin{figure}
    \centering
    \includegraphics[width=\linewidth]{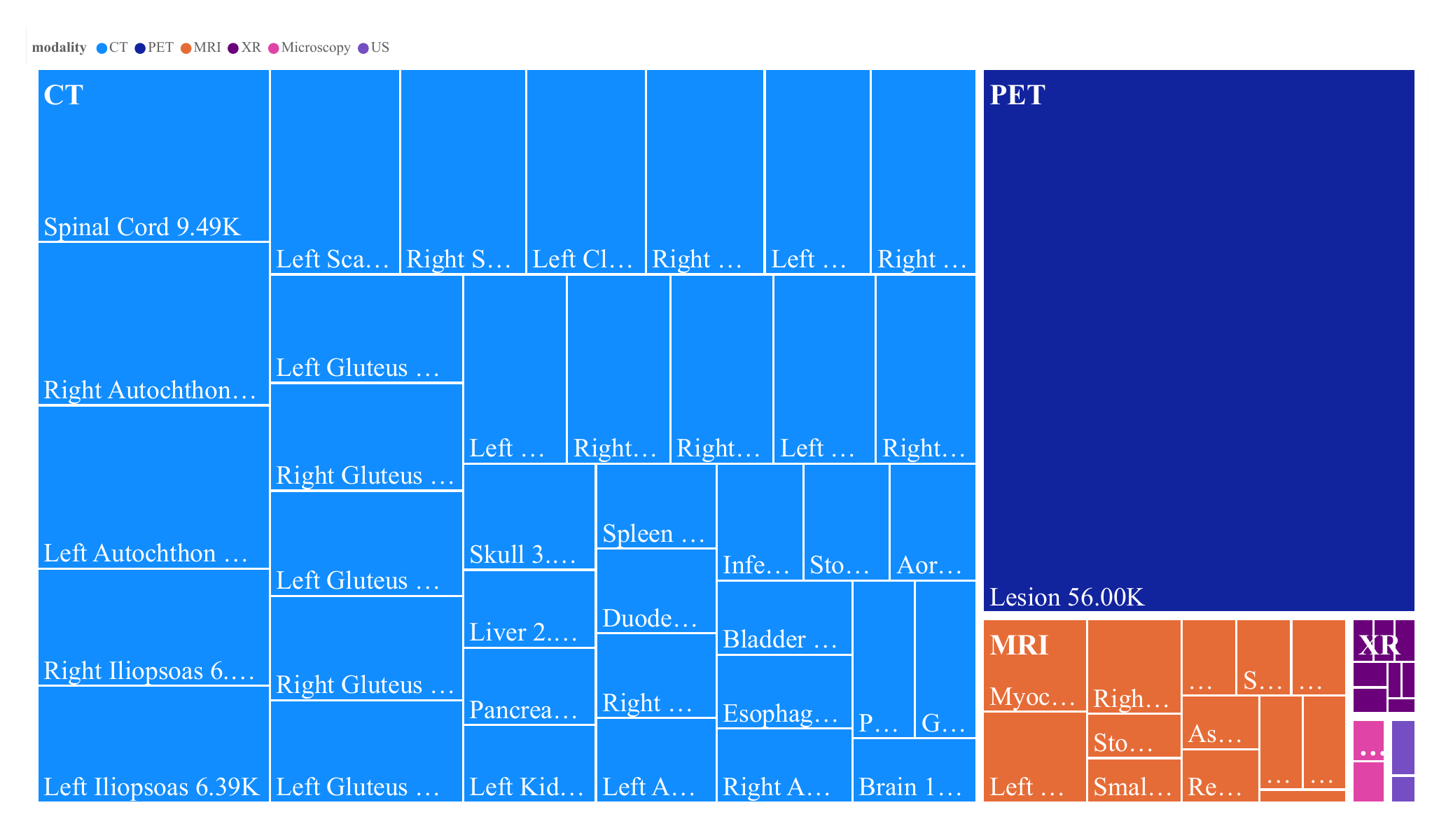}
    \caption{Distribution of images per modality and target class in the held-out test split. It contains both an unseen modality (PET) and unseen target classes.
    We evaluate the pretrained baselines and the variants of OmniSeg on a large quantity of images to assess the significance of our results.}
    \label{fig:test_data_rep}
\end{figure}

\paragraph{Generalization degree of the held-out test subsets.}
The 10 held-out test subsets used in \cref{tab:task_generalization_results} exhibit varying degrees of domain shift with respect to the training data.
To provide a transparent analysis of OmniSeg's generalization, we categorize each subset according to its relationship with the training set in \cref{tab:generalization_taxonomy}.
Four categories emerge:
\begin{enumerate}
    \item \textbf{Shared source, new targets.} TotalSeg Muscles shares the same acquisitions as the TotalSeg cardiac, organs, and vertebrae subsets used during training but for other targets (bones, organs). Therefore, the only domain shift lies in the targets. 
    This subset evaluates the model's capacity to generalize to new targets for the same set of patients. 
    \item \textbf{Partially shared source, cross-modality.} autoPET PET originates from a dataset that also contributes to the training split under a different imaging modality.
    The CT component of the dataset appears in training as WholeBodyTumor~\citep{autoPET-data} (408 acquisitions), while the PET component (623 acquisitions) is held out for evaluation.
    The patient cohorts are not disjoint between the two splits (303 acquisitions in common, i.e., about half of autoPET). However, the PET imaging modality is entirely absent from the training set.
    This dataset is particularly challenging since it covers a lesion segmentation task, which implies a higher chance of spatial misalignment between query and context masks.
    \item \textbf{No source overlap, same targets.} All AMOS segmentation tasks (abdominal organs in CT) are covered by the training split. 
    The domain shift separating this held-out dataset from the training is therefore restricted to the data source. 
    As such, it allows us to evaluate the capacity of the model to generalize to different data sources at test time. 
    Note that both \citet{butoi2023universeg} and \citet{wong2025multiverseg} use this dataset as training data
    and that patients of the AMOS (MRI) subset are distinct from the CT subset.
    \item \textbf{No source overlap, new targets.} The remaining seven subsets---IBD, ACDC, BUID, HipXRay, PanDental, SCR, and WBC---come from fully independent cohorts with no patient-level or dataset-level overlap with the training data. These subsets introduce partially or entirely unseen target classes.
\end{enumerate}

\begin{table}[h]
    \centering
    \caption{\textbf{Generalization taxonomy of the held-out test subsets.} Each subset is categorized by its degree of overlap with the training data.
    ``Exc/Tot'' denotes the number of target classes exclusive to the test subset over the total, across all modalities.
    \textbf{Modality}, \textbf{Patients}, and \textbf{Target class} indicate whether each factor was seen in training (\textbf{Seen}), entirely absent (\textbf{Unseen}), or only partly overlapping (\textbf{Partially unseen}).}
    \label{tab:generalization_taxonomy}
    \small
    \resizebox{\textwidth}{!}{
    \begin{tabular}{l l c c c c}
        \toprule
        \textbf{Category} & \textbf{Subset} & \textbf{Exc/Tot}
        & \textbf{Modality} & \textbf{Patients} & \textbf{Target class} \\
        \midrule
        Shared source, new targets & TS Muscles (CT) & 5/23
        & Seen & Seen & Partially unseen \\
        \midrule
        Partially shared source, cross-modality & autoPET (PET) & 0/1
        & Unseen & Partially unseen & Seen \\
        \midrule
        No source overlap, same targets & AMOS (CT) & 0/15
        & Seen & Unseen & Seen \\
        \midrule
        \multirow{7}{*}{No source overlap, new targets}
        & IBD (MRI) & 8/10 & Seen & Unseen & Partially unseen \\
        & ACDC (MRI) & 2/3 & Seen & Unseen & Partially unseen \\
        & BUID (US) & 2/2 & Seen & Unseen & Unseen \\
        & HipXRay (XR) & 2/2 & Seen & Unseen & Unseen \\
        & PanDental (XR) & 1/1 & Seen & Unseen & Unseen \\
        & SCR (XR) & 4/5 & Seen & Unseen & Partially unseen \\
        & WBC (Micro.) & 1/2 & Seen & Unseen & Partially unseen \\
        \bottomrule
    \end{tabular}
    }
\end{table} 

\section{Training setup}\label{sec:training_details}

\begin{figure}
    \centering
    \includegraphics[width=\textwidth]{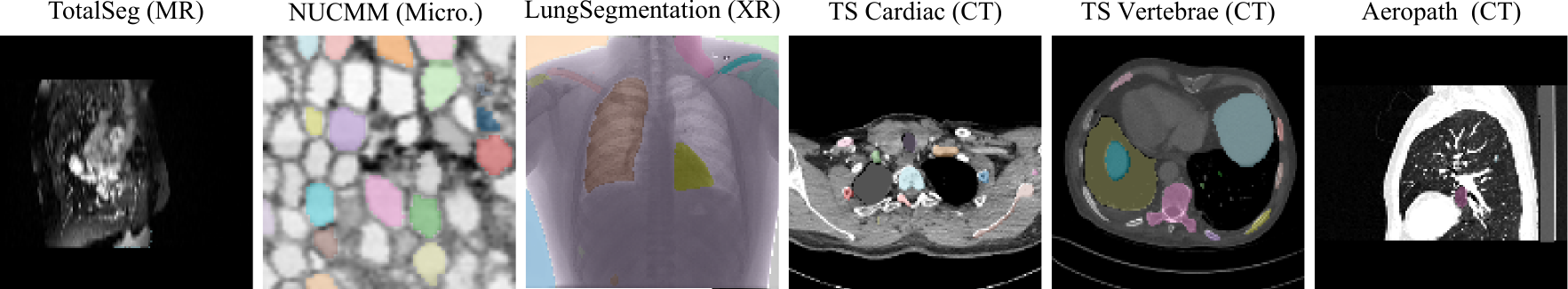}
    \caption{\textbf{Pseudo-masks generated with SAM for some training datasets.} }
    \label{fig:pseudo_mask}
\end{figure}

\begin{figure}
    \centering
    \includegraphics[width=\textwidth]{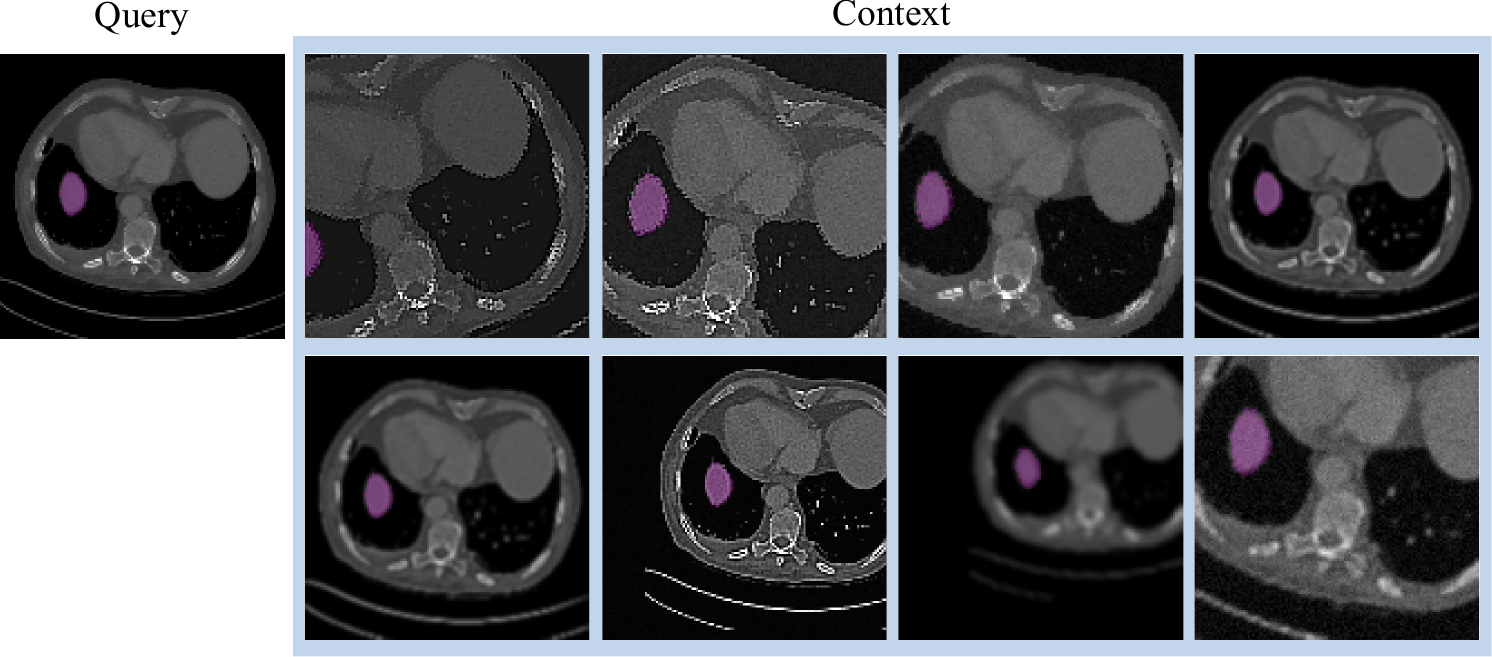}
    \caption{\textbf{Synthetic context set examples.} The top-left corner shows the query image with its label map sampled from the pseudo-mask. The other 8 image-mask pairs are the context set obtained from the synthetically augmented query image-mask pair.}
    \label{fig:synthetic_context_example}
\end{figure}

\paragraph{Data augmentation} \label{sec:data_augmentation} Following \citet{butoi2023universeg} and \citet{wong2025multiverseg},
we adopt in-task and task-level augmentation strategies (see \cref{tab:task_augmentations}).
We also complement the training with synthetic query/context sets. For all the images of the training split,
pseudo-masks are obtained with the panoptic segmentation mode of SAM~\citep{kirillov2023segment}, creating new image/mask pairs.
We use the ViT-B version of SAM with a uniform click prompt grid of \(16\times16\) points.
See examples of pseudo-masks in \cref{fig:pseudo_mask}.
These pairs are sampled as queries with a probability of \(0.25\) during training.
In that case, a synthetic context set is created by applying various transformations to this query image (\cref{tab:task_augmentations}) as visualized in \cref{fig:synthetic_context_example}.  

\paragraph{Uniform task sampling} For the final model, we randomly sample a task \((\mathrm{modality}, \mathrm{axis}, \mathrm{target})\)
among all tasks at each training step (see \cref{algo:training_algorithm}). This ensures more balanced frequencies of tasks seen during training. 

\paragraph{Training settings} We train all the variants of our model with a context size of \(S=16\) and temperature \(T=0.1\).
We use the Adam optimizer with a constant learning rate \(\eta = 10^{-4}\). 
The final model is trained with a batch size of 32 split on four NVIDIA H100 GPUs for a total of 5 epochs over 2 days.

\begin{algorithm}
\caption{OmniSeg training loop using Adam with learning rate \(\eta=10^{-4}\) over tasks \(\mathcal{T}\), main architecture \(f_\theta\), in-task augmentations \(\mathrm{Aug}_{\mathrm{img}}\) and task augmentations \(\mathrm{Aug}_{\mathrm{task}}\)}
\label{algo:training_algorithm}
\begin{algorithmic}[1]
\For{\(k = 1, \dots, \text{NumTrainSteps}\)}
    \State \(t =  (\mathrm{modality}, \mathrm{axis}, \mathrm{target}) \sim \mathcal{T}\) \Comment{Sample Task}
    \If{\(p\sim \mathcal{U} > \text{threshold}\)}
        \State \((x^t, y^t) \sim \Omega^t\) \Comment{Sample Query}
        \State \(\mathcal{C}^t = \{(x_i^t, y_i^t)\}_{i \in [1, S]} \sim \Omega^t \setminus \{(x^t,y^t)\}\) \Comment{Sample Context Set}
    \Else
        \State Generate synthetic context set
        \State \((x^t, y^t) \sim \Omega^t\) \Comment{Sample Query}
        \State \(y^t_{\mathrm{pseudo}} \leftarrow \mathrm{SAM}(x^t)\) \Comment{Replace mask with pseudo-mask}
        \State \(y^t_{\mathrm{label}} \sim \mathcal{U}(y^t_{\mathrm{pseudo}})\) \Comment{Sample label map from pseudo-mask}
        \State \(\mathcal{C}^t \leftarrow \{\mathrm{Aug}_{\mathrm{synth}}(x^t, y^t_{\mathrm{label}})\}_{i \in [1, S]}\) \Comment{Synthetically generate context set}
    \EndIf
    \State \(x^t, y^t \leftarrow \mathrm{Aug}_{\mathrm{img}}(x^t, y^t)\) \Comment{Augment Query}
    \State \(\mathcal{C}^t \leftarrow \{\mathrm{Aug}_{\mathrm{img}}(x_i^t, y_i^t)\}_{i \in [1, S]}\) \Comment{Augment Context Set}
    \State \(x^t, y^t, \mathcal{C}^t \leftarrow \mathrm{Aug}_{\mathrm{task}}(x^t, y^t, \mathcal{C}^t)\) \Comment{Task Aug}
    \State \(\hat{y}, \hat{\psi} \leftarrow f_\theta(x^t, \mathcal{C}^t)\)\Comment{Predict label map}
    \State \(\ell \leftarrow \mathcal{L}_{\mathrm{seg}}(\hat{y}; y^t) + \mathcal{L}_{\mathrm{reg}}(\hat{\psi} ; y^t, \mathcal{C}^t)\) \Comment{Compute loss}
    \State \(\theta \leftarrow \mathrm{Adam}(\theta, \nabla_\theta \ell, \eta)\) \Comment{Gradient step}
\EndFor
\end{algorithmic}
\end{algorithm}

\begin{table}
    \centering
    \caption{\textbf{Augmentations used to train OmniSeg.} \textbf{(a)} Within-task data augmentations are randomly sampled for each example to increase diversity within a task.
    \textbf{(b)} Task augmentations are sampled per task and applied to all examples in that task to increase task-level diversity.
    \textbf{(c)} Synthetic task augmentations are used when generating synthetic context sets. Each augmentation is sampled with probability \(p\).}
    \label{tab:task_augmentations}
    
    \resizebox{\textwidth}{!}{%
    
    \begin{tabular}[t]{lcc}
        \toprule
        \textbf{Augmentation} & \(p\) & \textbf{Parameters} \\
        \midrule
        Random Affine & 0.25 & \begin{tabular}{@{}c@{}} degrees \(\in [-25, 25]\) \\ translation \(\in [0, 0.1]\) \\ scale \(\in [0.9, 1.1]\) \end{tabular} \\
        \addlinespace
        Brightness Contrast & 0.25 & \begin{tabular}{@{}c@{}} brightness \(\in [-0.1, 0.1]\) \\ contrast \(\in [0.5, 1.5]\) \end{tabular} \\
        \addlinespace
        Elastic Transform & 0.8 & \begin{tabular}{@{}c@{}} \(\alpha \in [1, 2.5]\) \\ \(\sigma \in [7, 9]\) \end{tabular} \\
        \addlinespace
        Sharpness & 0.25 & sharpness \(= 5\) \\
        \addlinespace
        Gaussian Blur & 0.25 & \begin{tabular}{@{}c@{}} \(\sigma \in [0.1, 1.0]\) \\ \(k = 5\) \end{tabular} \\
        \addlinespace
        Gaussian Noise & 0.25 & \begin{tabular}{@{}c@{}} \(\mu \in [0, 0.05]\) \\ \(\sigma \in [0, 0.05]\) \end{tabular} \\
        \bottomrule
        \multicolumn{3}{c}{\small (a) Within-Task Augmentations} \\
    \end{tabular} \label{tab:in_task_aug}
    
    \hfill
    
    \begin{tabular}[t]{lcc}
        \toprule
        \textbf{Augmentation} & \(p\) & \textbf{Parameters} \\
        \midrule
        Random Affine & 0.5 & \begin{tabular}{@{}c@{}} degrees \(\in [0, 360]\) \\ translation \(\in [0, 0.2]\) \\ scale \(\in [0.8, 1.1]\) \end{tabular} \\
        \addlinespace
        Brightness Contrast & 0.5 & \begin{tabular}{@{}c@{}} brightness \(\in [-0.1, 0.1]\) \\ contrast \(\in [0.8, 1.2]\) \end{tabular} \\
        \addlinespace
        Gaussian Blur & 0.5 & \begin{tabular}{@{}c@{}} \(\sigma \in [0.1, 1.1]\) \\ \(k = 5\) \end{tabular} \\
        \addlinespace
        Gaussian Noise & 0.5 & \begin{tabular}{@{}c@{}} \(\mu \in [0, 0.05]\) \\ \(\sigma \in [0, 0.05]\) \end{tabular} \\
        \addlinespace
        Elastic Transform & 0.5 & \begin{tabular}{@{}c@{}} \(\alpha \in [1, 2]\) \\ \(\sigma \in [6, 8]\) \end{tabular} \\
        \addlinespace
        Sharpness & 0.5 & sharpness \(= 5\) \\
        \addlinespace
        Horizontal Flip & 0.5 & None \\
        \addlinespace
        Vertical Flip & 0.5 & None \\
        \addlinespace
        Sobel Edges Label & 0.5 & None \\
        \addlinespace
        Flip Intensities & 0.5 & None \\
        \bottomrule
        \multicolumn{3}{c}{\small (b) Task Augmentations} \\
    \end{tabular} \label{tab:task_aug}
    
    \hfill
    
    \begin{tabular}[t]{lcc}
        \toprule
        \textbf{Augmentation} & \(p\) & \textbf{Parameters} \\
        \midrule
        Random Affine & 0.8 & \begin{tabular}{@{}c@{}} degrees \(\in [-25, 25]\) \\ translation \(\in [0, 0.2]\) \\ scale \(\in [0.9, 1.5]\) \end{tabular} \\
        \addlinespace
        Brightness Contrast & 0.5 & \begin{tabular}{@{}c@{}} brightness \(\in [-0.1, 0.1]\) \\ contrast \(\in [0.5, 1.5]\) \end{tabular} \\
        \addlinespace
        Elastic Transform & 0.8 & \begin{tabular}{@{}c@{}} \(\alpha \in [1, 10]\) \\ \(\sigma \in [8, 15]\) \end{tabular} \\
        \addlinespace
        Sharpness & 0.5 & sharpness \(= 5\) \\
        \addlinespace
        Gaussian Blur & 0.5 & \begin{tabular}{@{}c@{}} \(\sigma \in [0.1, 1.5]\) \\ \(k = 5\) \end{tabular} \\
        \addlinespace
        Gaussian Noise & 0.5 & \begin{tabular}{@{}c@{}} \(\mu \in [0, 0.05]\) \\ \(\sigma \in [0, 0.05]\) \end{tabular} \\
        \bottomrule
        \multicolumn{3}{c}{\small (c) Synthetic Task Augmentations} \\
    \end{tabular} \label{tab:synth_aug}
    
    } %
\end{table}

\pagebreak

\section{Extended experiments}\label{sec:extended_expe}

In this section, we provide detailed results per dataset, supplementary experiments and discussion.

\subsection{Confidence Interval} \label{sec:CI}
For each task $k$ (a modality $\times$ target $\times$ axis combination)
we compute a mean $m_k$ and standard error $\mathrm{SEM}_k = s_k/\sqrt{n_k}$ over its $n_k$
per-case scores, with its degree of freedom $\mathrm{df}_k = n_k - 1$. The macro-average over $K$ tasks weights
each task equally:
\[
  m = \frac{1}{K}\sum_{k=1}^{K} m_k, \qquad
  \mathrm{SE} = \frac{1}{K}\sqrt{\sum_{k=1}^{K} \mathrm{SEM}_k^2}.
\]
The confidence interval uses a Student-$t$ quantile with a Welch--Satterthwaite effective
degrees of freedom
\[
  \mathrm{df} = \frac{\left(\sum_k \mathrm{SEM}_k^2\right)^2}{\sum_k \mathrm{SEM}_k^4/\mathrm{df}_k},
  \qquad
  \mathrm{CI} = m \pm t_{\mathrm{df},\,1-\alpha/2}\cdot \mathrm{SE},
\]
with $\alpha=0.01$ (corresponding to 99\% confidence interval).

\subsection{Architecture and supervision ablations}\label{sec:extended_ablations_results}

We detail in \cref{tab:detailed_ablations} the per-dataset performance of the variants
of our ablation analysis (\cref{sec:ablation-analysis}, highlighted rows) and of other relevant variants.
For this ablation study, all models are trained for 5 epochs on our training set, with temperature set to \(0.1\), and model selection is done on our validation split.
We use a fixed context set size of 16.
We discuss below the per-dataset trends observed in \cref{tab:detailed_ablations} for each variant.

\paragraph{Architecture ablations (without registration loss).} We assess the impact of different architectural choices for the encoder and decoder, and the benefit of Dense Context Pooling in SpotBlock.
\begin{itemize}
    \item \textbf{MultiverSeg (retrained)}: We compare our model against MultiverSeg trained with our training setup.
    Our training setup improves MultiverSeg performance by 3.9 Dice points.

    \item \textbf{HSNet (retrained)}: To disentangle the contributions of data scale and architecture, we retrain the few-shot segmentation model HSNet \citep{min2021hypercorrelation} on our training set for 5 epochs,
    following its official protocol (frozen ImageNet ResNet-101 backbone, one-shot training, K-shot voting at inference) with the same inputs and data pipeline as OmniSeg.
    HSNet reaches only 30.9 Dice points on average, 27.2 points below the weakest retrained ICS baseline (Tyche) and 47.0 points below OmniSeg.
    This is consistent with UniverSeg's \citep{butoi2023universeg} results, where few-shot methods trained on a large multi-task collection remained more than 20 Dice points below UniverSeg:
    data scale alone does not make a few-shot architecture universal.
    Universality largely stems from the context--query fusion design, which OmniSeg improves by removing the CrossBlock's assumption of pixel-wise query--context alignment.

    \item \textbf{CrossBlock Enc. + SpotBlock Dec.}: We keep the OmniSeg configuration with \(L=4\), but replace the separate convolutional blocks of the encoder with CrossBlocks.
    This variant tests whether fusing query and context features in the encoder is beneficial.
    Separate streams for query and context allow computing context features once when running inference on several images with a fixed context set.
    Our results confirm that keeping query and context features separate in the encoder improves segmentation performance.

    \item \textbf{Conv Enc. + CrossBlock Dec.}: In this variant, SpotBlocks are replaced by CrossBlocks in the decoder to verify that our performance gains are not solely due to using a separate encoder.
    The results support this hypothesis: this variant underperforms not only OmniSeg but also MultiverSeg on most datasets.

    \item \textbf{\textit{w/o} Skip Co. Registration}: We assess the importance of warping encoder context features in the skip connections with the computed DVFs (cf.\ \cref{eq:register_skip}).
    This highlights the importance of spatial coherence in the feature flow for the registration ability that emerges in SpotBlocks even without explicit supervision.
    Skip-connection features are concatenated with the previous decoder output, which has already been aligned to the query via the SRM. 
    Without warping the context features, the skip and decoder activations live on mismatched spatial grids.

    \item \textbf{\textit{w/o} DCP}: Starting from our two-branch convolutional encoder and SpotBlock decoder, we remove the DCP step from the SpotBlocks. Specifically, \cref{eq:dcp} is replaced by \(\zeta = \mathrm{Avg}(Z_i)\).
    Removing DCP greatly degrades performance, confirming the benefit of dense context pooling especially where 
    there is a large visual heterogeneity of the samples, like AMOS, IBD or BUID.

    \item \textbf{Full Architecture}: This variant combines all of our architectural contributions in a model trained with segmentation loss only.
    It outperforms the MultiverSeg baseline, including on subsets where the spatial alignment across samples is high, like HipXRay or 
    PanDental.
\end{itemize}
These ablations show that SpotBlock performs better when query and context features are encoded separately and the skip context features are registered, which validates the spatial coherence of the feature flow. 
DCP is also crucial for the overall performance of SpotBlock, especially for data subsets with high visual heterogeneity. 

\paragraph{Registration supervision ablations.} We assess the importance of our registration supervision strategy, which consists of supervising the DVF computed for each 
decoder stage with decreasing weights (from bottleneck to output) and using the minimum alignment loss over the context set, i.e., supervising the best matching context example.
\begin{itemize}
    \item \textbf{\textit{w/o} DCP}: We train a model without DCP under both segmentation and registration supervision. The registration loss provides valuable guidance that lets SRM express its full potential and generalize: supervised SRM reaches 77.9 Dice without DCP, i.e., +5.9 over the retrained MultiverSeg and +4.6 over SRM only OmniSeg.
    This variant is on par with the final OmniSeg model on most test subsets, but underperforms on lesion datasets such as autoPET and BUID where context examples have much heterogeneity and the misalignment may exceed SRM's registration range.
    While our ablations confirm that both DCP and deep registration supervision improve performance individually, combining them only yields better results on tougher datasets.
    This suggests an avenue for future work on how to create a better synergy between the two.

    \item \textbf{\textit{Shallow} Reg. Loss}: In this variant, \(\mathcal{L}_{\mathrm{reg}}\) is computed from the last predicted DVF only.
    The results highlight the benefit of deep supervision at all decoder levels compared with standard shallow supervision, with a limited but consistent advantage for the deep scheme.

    \item \textbf{\textit{Full-context} Reg. Loss}: We train this variant to assess our choice of back-propagating only the lowest alignment loss across the context set.
    In other words, the minimum in \cref{eq:loss_reg} is replaced by an average.
    This variant scores 0.1 Dice points above our model, within the confidence interval, although it performed worse on the validation set.

    \item \textbf{\textit{Balanced} Reg. Loss}: In our default model, we assign decreasing weights to the alignment loss from the bottleneck to the output block.
    In this variant, every decoder level receives the same weight.
    Equal weighting slightly hurts overall performance. In particular, it seems to entail lower performance on the two tumor segmentation subsets 
    BUID and autoPET for which the coarse alignment at the bottleneck level is more important for the final result as the tumor may be located in different parts 
    of the query and context images.
\end{itemize}
These ablations show the benefit of our registration supervision strategy, and especially the use of deep supervision.

\begin{table}
    \small
    \centering
    \caption{\textbf{Detailed segmentation performance for ablation studies.} \(\ast\) indicates that evaluation is done on 10,000 samples.}
    \label{tab:detailed_ablations}
    \resizebox{\textwidth}{!}{%
    \begin{tabular}{l c c c c c c} 
        \cmidrule[\heavyrulewidth]{1-6}

        \textbf{Model} & \textbf{IBD (MRI)} & \textbf{ACDC (MRI)} & \textbf{TS Muscles (CT)} & \textbf{AMOS (CT)} & \textbf{autoPET (PET)} & \\
        
        \cmidrule{1-6}

        HSNet (retrained) & 25.4 {\tiny\(\pm\) 0.4} & 55.6 {\tiny\(\pm\) 0.6} & 25.5 {\tiny\(\pm\) 0.1} & 30.4 {\tiny\(\pm\) 0.2} & 2.6 {\tiny\(\pm\) 0.1} & \\

        Tyche (retrained) & 46.4 {\tiny\(\pm\) 0.6} & 69.8 {\tiny\(\pm\) 0.7} & 60.8 {\tiny\(\pm\) 0.2} & 57.5 {\tiny\(\pm\) 0.3} & 10.4 {\tiny\(\pm\) 0.2} & \\

        UniverSeg (retrained) & 56.4 {\tiny\(\pm\) 0.6} & 76.9 {\tiny\(\pm\) 0.5} & 69.0 {\tiny\(\pm\) 0.2} & 69.0 {\tiny\(\pm\) 0.2} & 20.7 {\tiny\(\pm\) 0.2} & \\

        MultiverSeg (retrained) & 58.8 {\tiny\(\pm\) 0.6} & 78.5 {\tiny\(\pm\) 0.5} & 74.8 {\tiny\(\pm\) 0.2} & 74.7 {\tiny\(\pm\) 0.2} & 24.3 {\tiny\(\pm\) 0.3} & \\

        \cmidrule{1-6}
        \textbf{Architecture (w/o Reg. Loss)} &  &  &  &  &  & \\

        CrossBlock Enc. + SpotBlock Dec. & 58.7 {\tiny\(\pm\) 0.6} & 78.7 {\tiny\(\pm\) 0.5} & 75.8 {\tiny\(\pm\) 0.2} & 70.8 {\tiny\(\pm\) 0.2} & 23.8 {\tiny\(\pm\) 0.2}  \\

        Conv Enc. + CrossBlock Dec. & 56.8 {\tiny\(\pm\) 0.6} & 76.1 {\tiny\(\pm\) 0.6} & 69.4 {\tiny\(\pm\) 0.2} & 75.7 {\tiny\(\pm\) 0.3} & 25.9 {\tiny\(\pm\) 0.3}  \\

        \textit{w/o}  Skip Co. Registration & 58.7 {\tiny\(\pm\) 0.6} & 78.6 {\tiny\(\pm\) 0.5} & 74.9 {\tiny\(\pm\) 0.2} & 73.9 {\tiny\(\pm\) 0.2} & 26.8 {\tiny\(\pm\) 0.3}  \\

        \rowcolor{gray!20} \textit{w/o} DCP & 59.1 {\tiny\(\pm\) 0.6} & 80.1 {\tiny\(\pm\) 0.4} & 78.1 {\tiny\(\pm\) 0.2} & 73.7 {\tiny\(\pm\) 0.2} & 23.5 {\tiny\(\pm\) 0.3}  \\

        \rowcolor{gray!20} Full Architecture & 63.2 {\tiny\(\pm\) 0.6} & 82.9 {\tiny\(\pm\) 0.4} & 81.9 {\tiny\(\pm\) 0.1} & 78.4 {\tiny\(\pm\) 0.2} & 24.1 {\tiny\(\pm\) 0.3}  \\

        \cmidrule{1-6}

        \textbf{Registration Supervision} &  &  &  &  &  & \\
        
        \rowcolor{gray!20} \textit{w/o} DCP (+ Reg. Loss) & \underline{63.7} {\tiny$\pm$ 0.6} & \underline{83.2} {\tiny$\pm$ 0.4} & \textbf{83.0} {\tiny$\pm$ 0.1} & \underline{79.2} {\tiny$\pm$ 0.2} & 24.6 {\tiny$\pm$ 0.3} & \\

        \textit{Shallow} Reg. Loss & 61.7 {\tiny\(\pm\) 0.6} & 82.5 {\tiny\(\pm\) 0.4} & 81.5 {\tiny\(\pm\) 0.1} & 77.5 {\tiny\(\pm\) 0.2} & 24.2 {\tiny\(\pm\) 0.2} \\

        \textit{Full-context} Reg. Loss & \textbf{63.8} {\tiny\(\pm\) 0.6} & 82.2 {\tiny\(\pm\) 0.5} & \textbf{83.0} {\tiny\(\pm\) 0.1} & \textbf{79.3} {\tiny\(\pm\) 0.2} & \underline{27.0} {\tiny\(\pm\) 0.3} \\

        \textit{Balanced} Reg. Loss & 63.2 {\tiny\(\pm\) 0.6} & \textbf{83.3} {\tiny\(\pm\) 0.4} & \underline{82.7} {\tiny\(\pm\) 0.1} & 79.1 {\tiny\(\pm\) 0.2} & 25.8 {\tiny\(\pm\) 0.3} \\

        \rowcolor{gray!20} \textbf{Ours} & 63.1 {\tiny\(\pm\) 0.6} & 83.1 {\tiny\(\pm\) 0.4} & \textbf{83.0} {\tiny\(\pm\) 0.1} & \textbf{79.3} {\tiny\(\pm\) 0.2} & \textbf{28.9} {\tiny\(\pm\) 0.3} \\

        \midrule

        \textbf{Model} & \textbf{BUID (US)} & \textbf{HipXRay (XR)} & \textbf{PanDental (XR)} & \textbf{SCR (XR)} & \textbf{WBC (Micro.)} & \cellcolor{gray!20} \textbf{Avg.} \\
        
        \midrule

        HSNet (retrained) & 53.8 {\tiny\(\pm\) 2.8} & 74.0 {\tiny\(\pm\) 1.2} & 80.5 {\tiny\(\pm\) 0.9} & 62.0 {\tiny\(\pm\) 0.6} & 69.8 {\tiny\(\pm\) 1.5} & 30.9 {\tiny\(\pm\) 0.1} \\

        Tyche (retrained) & 35.9 {\tiny\(\pm\) 2.6} & 92.8 {\tiny\(\pm\) 0.7} & 93.6 {\tiny\(\pm\) 0.5} & 81.6 {\tiny\(\pm\) 0.9} & 87.0 {\tiny\(\pm\) 1.0} & 58.1 {\tiny\(\pm\) 0.2} \\

        UniverSeg (retrained) & 50.0 {\tiny\(\pm\) 2.6} & 94.3 {\tiny\(\pm\) 0.5} & 94.0 {\tiny\(\pm\) 0.4} & 86.7 {\tiny\(\pm\) 0.6} & 86.7 {\tiny\(\pm\) 1.1} & 67.3 {\tiny\(\pm\) 0.1} \\
        
        MultiverSeg (retrained) & 59.6 {\tiny\(\pm\) 2.6} & 95.8 {\tiny\(\pm\) 0.3} & 94.3 {\tiny\(\pm\) 0.4} & 89.0 {\tiny\(\pm\) 0.5} & 88.7 {\tiny\(\pm\) 0.9} & 72.0 {\tiny\(\pm\) 0.1} \\

        \midrule
        \textbf{Architecture (w/o Reg. Loss)} &  &  &  &  &  & \\

        CrossBlock Enc. + SpotBlock Dec. & 58.2 {\tiny\(\pm\) 2.5} & 95.6 {\tiny\(\pm\) 0.4} & 93.0 {\tiny\(\pm\) 0.5} & 88.2 {\tiny\(\pm\) 0.8} & 84.6 {\tiny\(\pm\) 1.2} & 71.2 {\tiny\(\pm\) 0.1} \\

        Conv Enc. + CrossBlock Dec. & 60.1 {\tiny\(\pm\) 2.7} & 95.2 {\tiny\(\pm\) 0.5} & 93.9 {\tiny\(\pm\) 0.4} & 87.1 {\tiny\(\pm\) 0.7} & 86.5 {\tiny\(\pm\) 0.9} & 69.5 {\tiny\(\pm\) 0.2} \\

        \textit{w/o} Skip Co. Registration & 56.6 {\tiny\(\pm\) 2.8} & 94.6 {\tiny\(\pm\) 0.5} & 93.9 {\tiny\(\pm\) 0.5} & 83.0 {\tiny\(\pm\) 0.7} & 87.3 {\tiny\(\pm\) 1.0} & 71.6 {\tiny\(\pm\) 0.1} \\

        \rowcolor{gray!20} \textit{w/o}  DCP & 59.0 {\tiny\(\pm\) 2.7} & 96.5 {\tiny\(\pm\) 0.3} & 94.4 {\tiny\(\pm\) 0.3} & 90.5 {\tiny\(\pm\) 0.4} & 89.9 {\tiny\(\pm\) 0.8} & 73.3 {\tiny\(\pm\) 0.1} \\

        \rowcolor{gray!20} Full Architecture & 64.3 {\tiny\(\pm\) 2.7} & \textbf{97.1} {\tiny\(\pm\) 0.3} & \textbf{95.3} {\tiny\(\pm\) 0.3} & 91.5 {\tiny\(\pm\) 0.4} & 90.0 {\tiny\(\pm\) 0.8} & 77.1 {\tiny\(\pm\) 0.1} \\

        \midrule
        \textbf{Registration Supervision} &  &  &  &  &  & \\
        
        \rowcolor{gray!20} \textit{w/o} DCP (+ Reg. Loss) & 66.5 {\tiny\(\pm\) 2.7} & \underline{97.0} {\tiny\(\pm\) 0.3} & \underline{95.1} {\tiny\(\pm\) 0.3} & \textbf{92.1} {\tiny\(\pm\) 0.3} & 90.2 {\tiny\(\pm\) 0.8} & \underline{77.9} {\tiny\(\pm\) 0.1} \\

        \textit{Shallow} Reg. Loss & 63.2 {\tiny\(\pm\) 2.6} & \textbf{97.1} {\tiny\(\pm\) 0.3} & 94.7 {\tiny\(\pm\) 0.4} & 91.3 {\tiny\(\pm\) 0.4} & 89.4 {\tiny\(\pm\) 0.8} & 76.3 {\tiny\(\pm\) 0.1} \\

        \textit{Full-context} Reg. Loss & \textbf{68.2} {\tiny\(\pm\) 2.6} & 96.8 {\tiny\(\pm\) 0.3} & 94.9 {\tiny\(\pm\) 0.4} & 91.2 {\tiny\(\pm\) 0.4} & \textbf{90.4} {\tiny\(\pm\) 0.8} & \textbf{78.0} {\tiny\(\pm\) 0.1} \\

        \textit{Balanced} Reg. Loss & 66.7 {\tiny\(\pm\) 2.7} & \underline{97.0} {\tiny\(\pm\) 0.3} & 94.8 {\tiny\(\pm\) 0.4} & 91.7 {\tiny\(\pm\) 0.4} & 89.9 {\tiny\(\pm\) 0.8} & 77.7 {\tiny\(\pm\) 0.1} \\

        \rowcolor{gray!20} \textbf{Ours} & \underline{67.4} {\tiny\(\pm\) 2.7} & \underline{97.0} {\tiny\(\pm\) 0.2} & 94.9 {\tiny\(\pm\) 0.4} & \underline{91.8} {\tiny\(\pm\) 0.3} & \underline{90.3} {\tiny\(\pm\) 0.8} & \underline{77.9} {\tiny\(\pm\) 0.1} \\
        \bottomrule
    \end{tabular}
    }
\end{table}

\subsection{Per-task performance}\label{sec:extended_per_task_results}

To analyze OmniSeg's performance across anatomical structures, 
\cref{tab:per_task_results} reports the Dice score on AMOS (CT) and IBD (MRI) per task (target and axis) for the pretrained MultiverSeg (MVS)
 and our final version of OmniSeg.
OmniSeg outperforms its closest baseline across nearly all these segmentation tasks. 
The gain is notably high for smaller anatomical structures like the adrenal glands or the esophagus. 
The gap with MultiverSeg remains high for targets left entirely held-out from the training set.

\begin{table}
    \centering
    \caption{\textbf{Per-target, per-axis Dice score on AMOS and IBD.} Dice scores of OmniSeg (OMS) and MultiverSeg (MVS) per task.
     For each sub-column, the best model is highlighted in bold. \(\ast\)
     indicates anatomical targets absent from the training split.}
    \label{tab:per_task_results}
    \small
    \begin{tabular}{llcc cc cc cc}
        \toprule
        & & \multicolumn{2}{c}{\textbf{Axial}} & \multicolumn{2}{c}{\textbf{Coronal}} & \multicolumn{2}{c}{\textbf{Sagittal}} & \multicolumn{2}{c}{\textbf{Avg.}} \\
        \cmidrule(lr){3-4} \cmidrule(lr){5-6} \cmidrule(lr){7-8} \cmidrule(lr){9-10}
        \textbf{Subset} & \textbf{Target} & MVS & OMS & MVS & OMS & MVS & OMS & MVS & OMS \\
        \midrule
        \multirow{16}{*}{AMOS (CT)}
        & Aorta & 76.3 & \textbf{90.9} & 60.6 & \textbf{84.0} & 66.5 & \textbf{82.9} & 67.8 & \textbf{85.9} \\
        & Bladder & 83.4 & \textbf{86.7} & 73.6 & \textbf{80.0} & 72.7 & \textbf{79.0} & 76.6 & \textbf{81.9} \\
        & Duodenum & 45.9 & \textbf{61.0} & 43.0 & \textbf{57.6} & 39.8 & \textbf{61.3} & 42.9 & \textbf{60.0} \\
        & Esophagus & 56.9 & \textbf{73.2} & 43.6 & \textbf{65.6} & 48.6 & \textbf{66.0} & 49.7 & \textbf{68.3} \\
        & Gallbladder & 72.3 & \textbf{81.1} & 57.0 & \textbf{73.7} & 63.0 & \textbf{77.6} & 64.1 & \textbf{77.5} \\
        & Inferior vena cava & 69.4 & \textbf{84.8} & 58.8 & \textbf{75.3} & 60.1 & \textbf{76.1} & 62.8 & \textbf{78.7} \\
        & Left adrenal gland & 54.9 & \textbf{73.7} & 41.0 & \textbf{67.1} & 37.0 & \textbf{66.5} & 44.3 & \textbf{69.1} \\
        & Right adrenal gland & 59.4 & \textbf{75.1} & 53.3 & \textbf{71.8} & 51.5 & \textbf{72.3} & 54.7 & \textbf{73.1} \\
        & Left kidney & 88.0 & \textbf{95.3} & 87.0 & \textbf{93.8} & 82.3 & \textbf{92.9} & 85.8 & \textbf{94.0} \\
        & Right kidney & 87.9 & \textbf{95.1} & 88.6 & \textbf{94.1} & 85.9 & \textbf{93.5} & 87.5 & \textbf{94.2} \\
        & Liver & 90.7 & \textbf{92.9} & 90.2 & \textbf{93.9} & 88.2 & \textbf{93.4} & 89.7 & \textbf{93.4} \\
        & Pancreas & 61.9 & \textbf{75.2} & 51.8 & \textbf{69.4} & 46.7 & \textbf{65.7} & 53.5 & \textbf{70.1} \\
        & Prostate & 79.6 & \textbf{80.4} & 72.3 & \textbf{73.4} & 69.4 & \textbf{71.4} & 73.8 & \textbf{75.1} \\
        & Spleen & 86.5 & \textbf{93.0} & 80.8 & \textbf{90.6} & 79.5 & \textbf{91.0} & 82.3 & \textbf{91.5} \\
        & Stomach & 70.5 & \textbf{78.2} & 59.9 & \textbf{76.3} & 58.7 & \textbf{74.0} & 63.0 & \textbf{76.2} \\
        \cmidrule{2-10}
        & \textbf{Average} & 72.2 & \textbf{82.4} & 64.1 & \textbf{77.8} & 63.3 & \textbf{77.6} & 66.6 & \textbf{79.3} \\
        \midrule
        \multirow{11}{*}{IBD (MRI)}
        & Stomach  & 78.6 & \textbf{81.5} & 78.5 & \textbf{83.7} & 75.4 & \textbf{82.3} & 77.5 & \textbf{82.5} \\
        & Duodenum  & 58.5 & \textbf{64.5} & 53.4 & \textbf{64.1} & 54.1 & \textbf{62.5} & 55.3 & \textbf{63.7} \\
        & Small Intestine*  & 68.2 & \textbf{70.7} & 66.8 & \textbf{73.7} & 68.9 & \textbf{70.6} & 68.0 & \textbf{71.7} \\
        & Cecum*  & 61.1 & \textbf{61.9} & 51.2 & \textbf{55.6} & \textbf{43.6} & 42.7 & 52.0 & \textbf{53.4} \\
        & Appendix*  & 43.3 & \textbf{45.3} & 45.1 & \textbf{52.0} & 36.5 & \textbf{43.0} & 41.6 & \textbf{46.8} \\
        & Ascending colon*  & 68.0 & \textbf{72.3} & 63.8 & \textbf{68.1} & 60.0 & \textbf{64.6} & 63.9 & \textbf{68.3} \\
        & Transverse colon*  & 52.2 & \textbf{55.0} & 50.5 & \textbf{58.4} & 48.9 & \textbf{54.1} & 50.5 & \textbf{55.8} \\
        & Descending colon*  & 58.7 & \textbf{64.9} & 56.2 & \textbf{64.5} & 51.3 & \textbf{55.7} & 55.4 & \textbf{61.7} \\
        & Sigmoid colon*  & 53.1 & \textbf{53.9} & 48.1 & \textbf{51.5} & 50.4 & \textbf{52.1} & 50.5 & \textbf{52.5} \\
        & Rectum*  & 74.6 & \textbf{77.1} & 68.7 & \textbf{74.4} & 70.1 & \textbf{73.1} & 71.1 & \textbf{74.9} \\
        \cmidrule{2-10}
        & \textbf{Average}  & 61.6 & \textbf{64.7} & 58.2 & \textbf{64.6} & 55.9 & \textbf{60.1} & 58.6 & \textbf{63.1} \\
        \bottomrule
    \end{tabular}
\end{table}

\subsection{Impact of the temperature \(T\)}\label{sec:impact_of_temperature}

\begin{figure}
    \centering
    \small 
    \includegraphics[width=\linewidth]{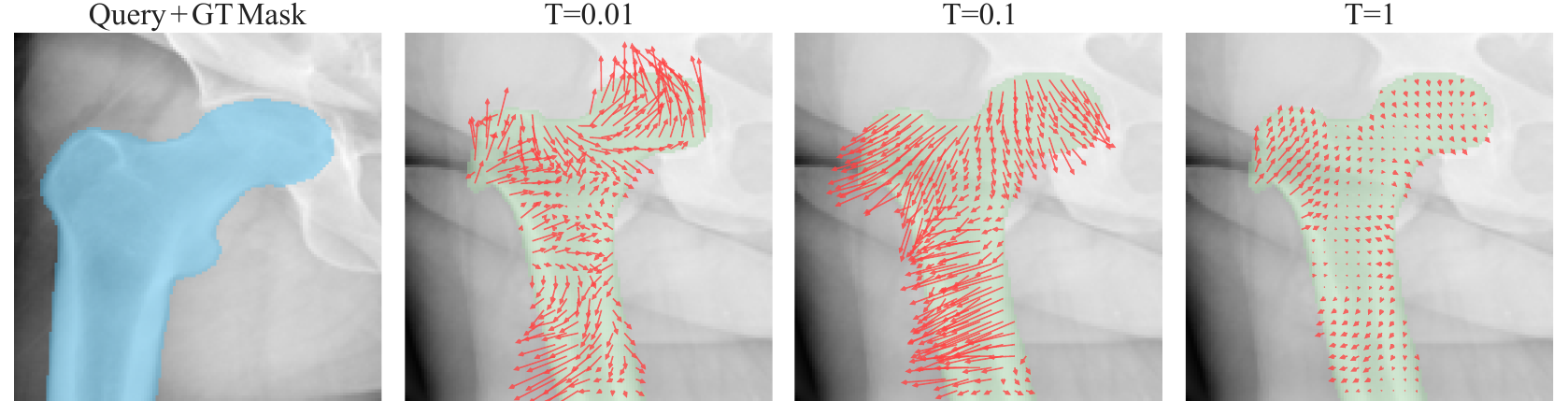}
    \caption{\textbf{Impact of temperature on the DVF.} The query and its mask are shown in the leftmost panel. 
    The three other panels show the full-resolution DVFs computed for the same context example with different temperatures, cropped by the mask.}
    \label{fig:visu_impact_temp}
    \vspace{-0.1cm}

\end{figure}

\begin{figure}[h]
    \centering
    \vspace{1cm}
    \includegraphics[width=\linewidth]{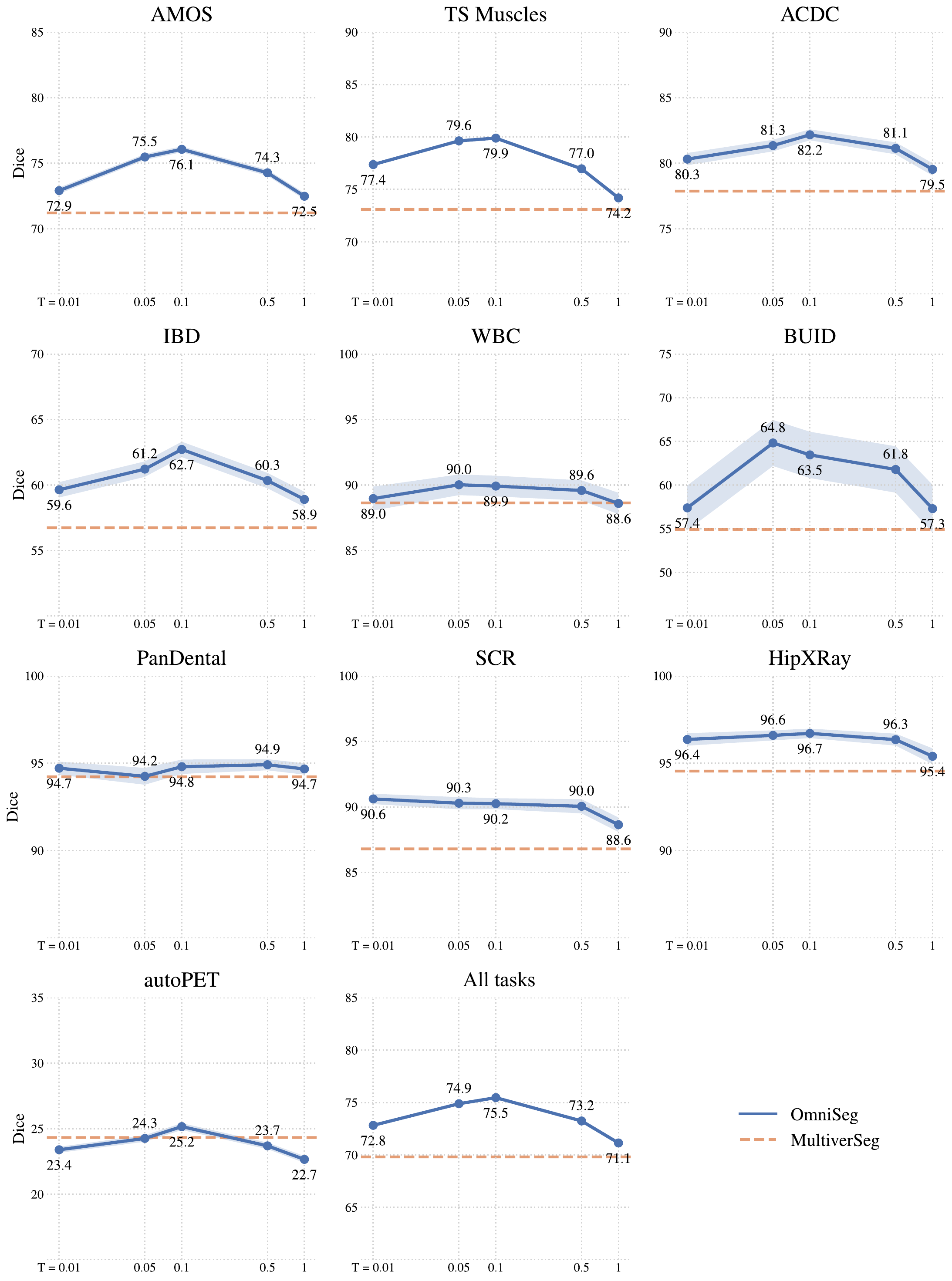}
    \caption{\textbf{Impact of temperature on ICS performance across datasets}. 
    Models are trained for two epochs with varying temperatures,
    selecting \(T=0.1\)  for the final model based on held-out validation.
    }
    \label{fig:extended_temperature_impact}
\end{figure}

\cref{fig:visu_impact_temp} illustrates how the temperature affects the computed DVF and, thus, the dense attention predicted by SpotBlock. At low temperature, \(\Softmax\)
acts as an \(\argmax\) operation leading to a noisy pairing between query and context pixels. This prevents an accurate registration of the context 
on the query and entails an irregular DVF as shown in the figure for \(T=0.01\). At higher temperatures, the neighbor-wise attention computed in \cref{eq:match_func} becomes uniform, 
the computed DVF therefore tends to zero (see \cref{eq:pullback_dvf}).
\cref{fig:extended_temperature_impact} reports the dataset-specific impact of the temperature hyperparameter on OmniSeg.
Overall, performance remains stable for temperatures below 0.15.
Although the setting selected after held-out validation (\(T=0.1\))
is slightly suboptimal on certain datasets (e.g., BUID and SCR), it yields the best average performance across all evaluated values.

\subsection{Impact of the neighborhood \(\mathcal{N}\)}\label{sec:impact_of_diameter}

\begin{wraptable}{r}{0.3\textwidth}
    \vspace{-4em}
    \centering
    \caption{Average Dice for different diameters of \(\mathcal{N}\).}
    \label{tab:diameter_ablation}
    \begin{tabular}{cc}
        \toprule
        \textbf{Diameter} & \textbf{Dice \(\uparrow\)} \\
        \midrule
        3 & 74.2 \\
        \rowcolor{gray!20} 5 & \textbf{75.5} \\
        7 & 74.8 \\
        \bottomrule
    \end{tabular}
    \vspace{-1em}
\end{wraptable}

The local neighborhood \(\mathcal{N}\) defines the spatial extent over which SpotBlock matches query and context pixels,
and therefore the maximum displacement a single DVF can express at a given decoder stage.
We ablate this hyperparameter by varying the disk diameter, training models for 5 epochs with all other settings at their default values (\(T=0.1\), context set size of 16),
and evaluating on test subsets restricted to 1000 query samples (randomly subsampled when the test set is larger).
This choice primarily affects behavior at the bottleneck, where residual DVFs are bounded by the upscaling factor of the decoder 
as they only correct the misalignment appearing at the higher resolution.
\cref{tab:diameter_ablation} reports the average Dice score over our held-out test datasets for diameters 3, 5 and 7 pixels.
A diameter of 3 is too restrictive: the attainable offsets are too small to compensate for the misalignment between query and context samples,
which propagates to the segmentation output.
A diameter of 7 does not help either and even scores slightly below the diameter of 5 retained for OmniSeg.
This drop may be related to a suboptimal pairing with the temperature: \(T\) is kept fixed across neighborhood sizes,
while it normalizes a \(\Softmax\) over \(N=|\mathcal{N}|\) neighbors, whose number grows quadratically with the diameter.
A wider neighborhood therefore spreads the attention over more candidate matches, some of them far from the query pixel,
which makes the resulting DVF noisier, an effect comparable to the one induced by the temperature alone in \cref{fig:visu_impact_temp}.
A joint search over the diameter and the temperature would likely be needed to benefit from wider neighborhoods, which we leave for future work.
Finally, the complexity of the model is quadratic in the diameter of the neighborhood, so increasing it comes at a significant computational cost.

\subsection{Robustness to controlled query offsets}\label{sec:offset_robustness}

As discussed in \cref{sec:ablation-analysis}, we evaluate the robustness of our model to a controlled misalignment between query and context
on two tasks: \((\mathrm{CT}, \mathrm{axial},\text{left kidney})\) of AMOS (805 queries) and \((\mathrm{MRI}, \mathrm{coronal}, \text{stomach})\) of IBD (342 queries).
In \cref{fig:teaser}\captionb, we report the Dice performance w.r.t. the natural misalignment of query and context images. However, this natural misalignment is partially entangled with other sources of difficulty, such as the shape and appearance variability across subjects. We isolate the effect of spatial misalignment on segmentation performance by translating the query of the same query/context pairs.
Query and context images are cropped with a square window centered on the target, \(L\) being the longest side of its bounding box,
and the query window is shifted up, down, left and right by \(0\%\) to \(75\%\) of \(L\) while the context stays centered.
We report the Dice of the query prediction and the Alignment Dice of the context masks warped by the final DVF,
with 99\% CIs (\cref{tab:offset_amos,tab:offset_ibd}). MultiverSeg collapses as the offset grows (\(-57.4\) and \(-44.1\) Dice points at \(75\%\) offset),
while OmniSeg loses less than 6 points. OmniSeg's DVFs compensate for most of the shift: at \(75\%\) offset, the Alignment Dice reaches, for the two tasks, 70.3 and 55.3
from initial alignments of 11.8\% and 5.7\%. Deep registration supervision improves both the Alignment Dice by a large margin and the robustness of the Dice score to misalignment.

\begin{table}    
    \centering
    \small
    \caption{\textbf{Robustness to query offsets on the \((\mathrm{CT}, \mathrm{axial}, \mathrm{left \ kidney})\) task of AMOS.} Dice and Alignment Dice of the query prediction w.r.t.\ the offset of the query crop window (in \% of \(L\)).
    For each offset, the best Dice is highlighted in bold.}
    \label{tab:offset_amos}
    \begin{tabular}{c c c cc cc}
        \toprule
        & \textit{Initial} & MultiverSeg & \multicolumn{2}{c}{SRM+DCP} & \multicolumn{2}{c}{SRM+DCP+\textit{Deep Reg. Loss}} \\
        \cmidrule(lr){2-2} \cmidrule(lr){3-3} \cmidrule(lr){4-5} \cmidrule(lr){6-7}
        \textbf{Offset} & \textbf{Align. Dice} & Dice & Dice & Align. Dice & Dice & Align. Dice \\
        \midrule
        0\%   & 82.9 & 95.7 {\tiny\(\pm\) 0.3} & 95.9 {\tiny\(\pm\) 0.4} & 82.5 {\tiny\(\pm\) 0.6} & \textbf{96.2} {\tiny\(\pm\) 0.3} & 92.1 {\tiny\(\pm\) 0.4} \\
        25\%  & 59.6 & 94.9 {\tiny\(\pm\) 0.4} & 95.6 {\tiny\(\pm\) 0.4} & 80.0 {\tiny\(\pm\) 0.6} & \textbf{96.0} {\tiny\(\pm\) 0.3} & 90.5 {\tiny\(\pm\) 0.5} \\
        50\%  & 34.2 & 78.3 {\tiny\(\pm\) 0.9} & 94.1 {\tiny\(\pm\) 0.5} & 73.0 {\tiny\(\pm\) 0.6} & \textbf{95.1} {\tiny\(\pm\) 0.4} & 83.6 {\tiny\(\pm\) 0.6} \\
        75\%  & 11.8 & 38.3 {\tiny\(\pm\) 1.1} & 88.9 {\tiny\(\pm\) 0.6} & 62.5 {\tiny\(\pm\) 0.6} & \textbf{90.4} {\tiny\(\pm\) 0.7} & 70.3 {\tiny\(\pm\) 0.9} \\
        \bottomrule
    \end{tabular}
\end{table}

\begin{table}
    
    \centering
    \small
    \caption{\textbf{Robustness to query offsets on the \((\mathrm{MR}, \mathrm{coronal}, \mathrm{stomach})\) task of IBD.} Dice and Alignment Dice  of the query prediction w.r.t.\ the offset of the query crop window (in \% of \(L\)).
    For each offset, the best Dice is highlighted in bold.}
    \label{tab:offset_ibd}
    \begin{tabular}{c c c cc cc}
        \toprule
       & \textit{Initial} & MultiverSeg & \multicolumn{2}{c}{SRM+DCP} & \multicolumn{2}{c}{SRM+DCP+\textit{Deep Reg. Loss}} \\
        \cmidrule(lr){2-2} \cmidrule(lr){3-3} \cmidrule(lr){4-5} \cmidrule(lr){6-7}
        \textbf{Offset} & Align. Dice & Dice & Dice & Align. Dice & Dice & Align. Dice \\
        \midrule
        0\%   & 69.6 & 85.4 {\tiny\(\pm\) 1.5} & 87.1 {\tiny\(\pm\) 1.6} & 59.2 {\tiny\(\pm\) 1.4} & \textbf{87.6} {\tiny\(\pm\) 1.5} & 71.9 {\tiny\(\pm\) 1.6} \\
        25\%  & 48.2 & 80.7 {\tiny\(\pm\) 1.7} & 86.3 {\tiny\(\pm\) 1.7} & 57.6 {\tiny\(\pm\) 1.4} & \textbf{87.2} {\tiny\(\pm\) 1.6} & 70.6 {\tiny\(\pm\) 1.5} \\
        50\%  & 20.7 & 62.0 {\tiny\(\pm\) 2.6} & 84.5 {\tiny\(\pm\) 1.9} & 53.1 {\tiny\(\pm\) 1.4} & \textbf{85.8} {\tiny\(\pm\) 1.8} & 66.2 {\tiny\(\pm\) 1.6} \\
        75\%  & 5.7  & 41.3 {\tiny\(\pm\) 2.7} & 80.0 {\tiny\(\pm\) 2.4} & 44.1 {\tiny\(\pm\) 1.4} & \textbf{82.2} {\tiny\(\pm\) 2.3} & 55.3 {\tiny\(\pm\) 1.9} \\
        \bottomrule
    \end{tabular}
\end{table}

\subsection{Qualitative analysis of the dense context pooling}\label{sec:analysis_dcp}
 
\begin{figure}
    \centering
    \includegraphics[width=0.85\linewidth]{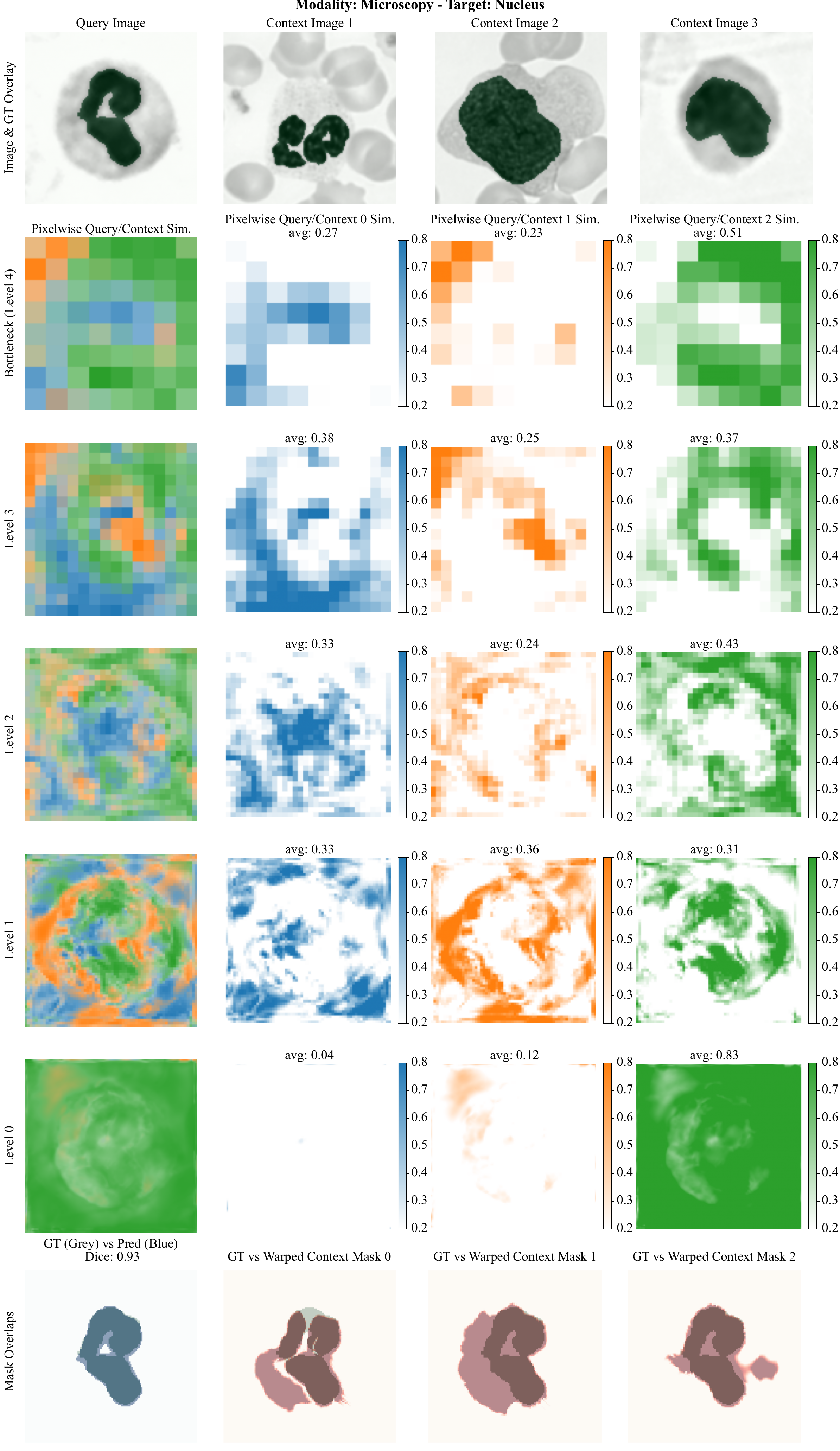}
    \caption{
        \textbf{Dense query/context attention maps.} The figure shows the dense attention maps \(A^{\mathcal{C}}\) between query pixels 
        and corresponding context pixels used by SpotBlocks to perform the Dense Context Pooling. 
        Each context sample is arbitrarily associated with a color. The first column is the superposition of the 
        similarity maps per context sample. 
    }\label{fig:qualitative_dcp_sim}
\end{figure}

\cref{fig:qualitative_dcp_sim} illustrates that the pixel-wise similarity between 
query and context representations evolves across the SpotBlocks of the decoder. 
A region in the context maps may have a high similarity with the query at a given scale but lower 
in others. This figure also reveals the specific behavior of the last SpotBlock. It
seems to play the role of selecting the overall most relevant context examples, the 
similarity being more balanced across the context examples in the deeper blocks.  

\subsection{In-context segmentation vs.\ supervised methods}\label{sec:extended_results_few_shot}

\begin{figure}
    \centering
    \includegraphics[width=\linewidth]{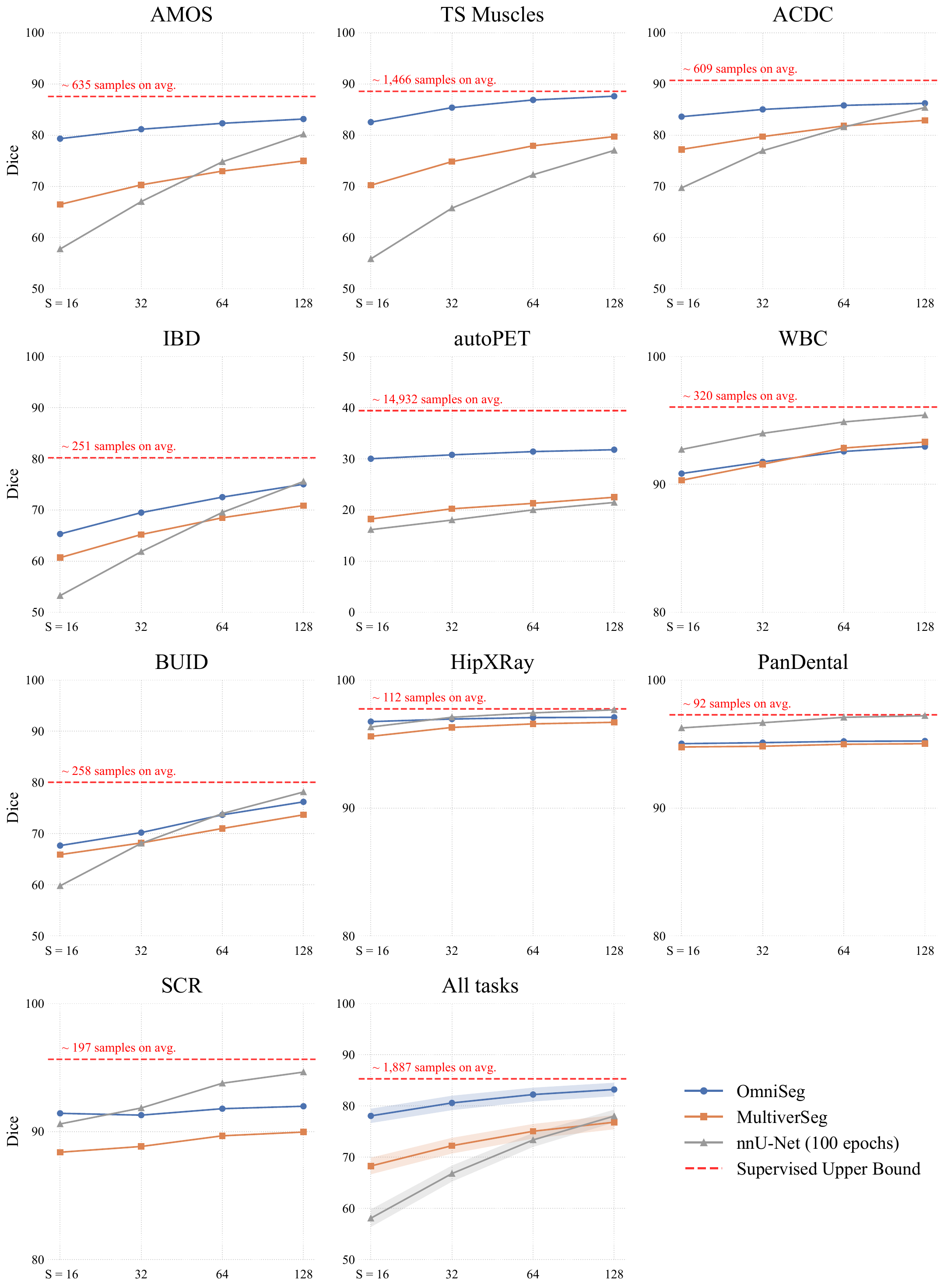}
    \caption{\textbf{Supervised vs.\ in-context segmentation.} Subsets of size \(S=16,32,64,128\) are used as training sets for nnU-Net and as context sets for OmniSeg.}
    \label{fig:extended_few_shot_analysis}
\end{figure}

In this section, we describe the experimental settings used to assess how many training samples a fully supervised model needs to outperform an in-context segmentation model. 
We first split each task subset of our test datasets into 80\% train and 20\% test splits.
To estimate a supervised upper bound for each task, we train nnU-Net on the full 80\% split and evaluate it on the remaining 20\%.
Then, to compare in-context segmentation models and a supervised baseline in a few-shot regime, we construct nested subsets of randomly selected samples from the 80\% split, of sizes \(S=16,32,64,128\).
These subsets are used as training sets for nnU-Net and as context sets for OmniSeg and MultiverSeg, and the same 20\% split is used for testing.
We train nnU-Net for 250 epochs for the supervised upper bound and for 100 epochs in the few-shot regime to avoid overfitting.
As discussed in the main body, OmniSeg offers usable segmentation results in a few-shot regime where supervised methods struggle, which can prove useful in clinical and research contexts.
We report in \cref{fig:extended_few_shot_analysis} the results on our 10 held-out test datasets and the global average.
nnU-Net also presents a larger 99\% CI, indicative of failure cases, while OmniSeg shows more stable performance.
Indeed, nnU-Net even struggles on in-distribution cases because of the long-tail distribution of medical datasets: each patient presents a different anatomy or pathology.
OmniSeg, on the other hand, benefits from the diversity of its large pretraining dataset
and learned to ground its predictions in the context examples thanks to its architecture and supervision.
This experiment shows that in-context segmentation methods are effective out-of-the-box universal models for low-annotation regimes.

\subsection{Computational cost and model size}\label{sec:flops}

We report in \cref{tab:model_complexity} parameter counts and inference costs for baselines and our model at context set size S=16.
Our model yields better performance than state-of-the-art (SOTA) methods at a moderate computational overhead.

\begin{table}
    \centering
    \caption{Model complexity and inference efficiency for batch size 1, context size 16, and input size \(128 \times 128\) on a single H100 GPU.}
    \label{tab:model_complexity}
    \begin{tabular}{
        l
        S[table-format=3.2]
        S[table-format=3.2 \pm 1.2, separate-uncertainty=true]
        S[table-format=5]
    }
        \toprule
        \textbf{Model} & {\textbf{\# Params (M)}} & {\textbf{Inference time (ms)}} & {\textbf{FLOPs (G)}} \\
        \midrule
        UniverSeg   & 1.18   & 3.89 \pm 0.37   & 54    \\
        Tyche-TS    & 1.70   & 5.10 \pm 0.03   & 91    \\
        MultiverSeg & 18.90  & 29.81 \pm 0.26  & 869   \\
        INSID3      & 303.23 & 18.75 \pm 1.03  & 533   \\
        SegGPT      & 370.72 & 416.75 \pm 1.63 & 20980 \\
        \midrule
        \textbf{Ours} & 23.50  & 44.66 \pm 0.13  & 1230  \\
        \bottomrule
    \end{tabular}
\end{table}

\begin{figure}
    \centering
    \includegraphics[width=\linewidth]{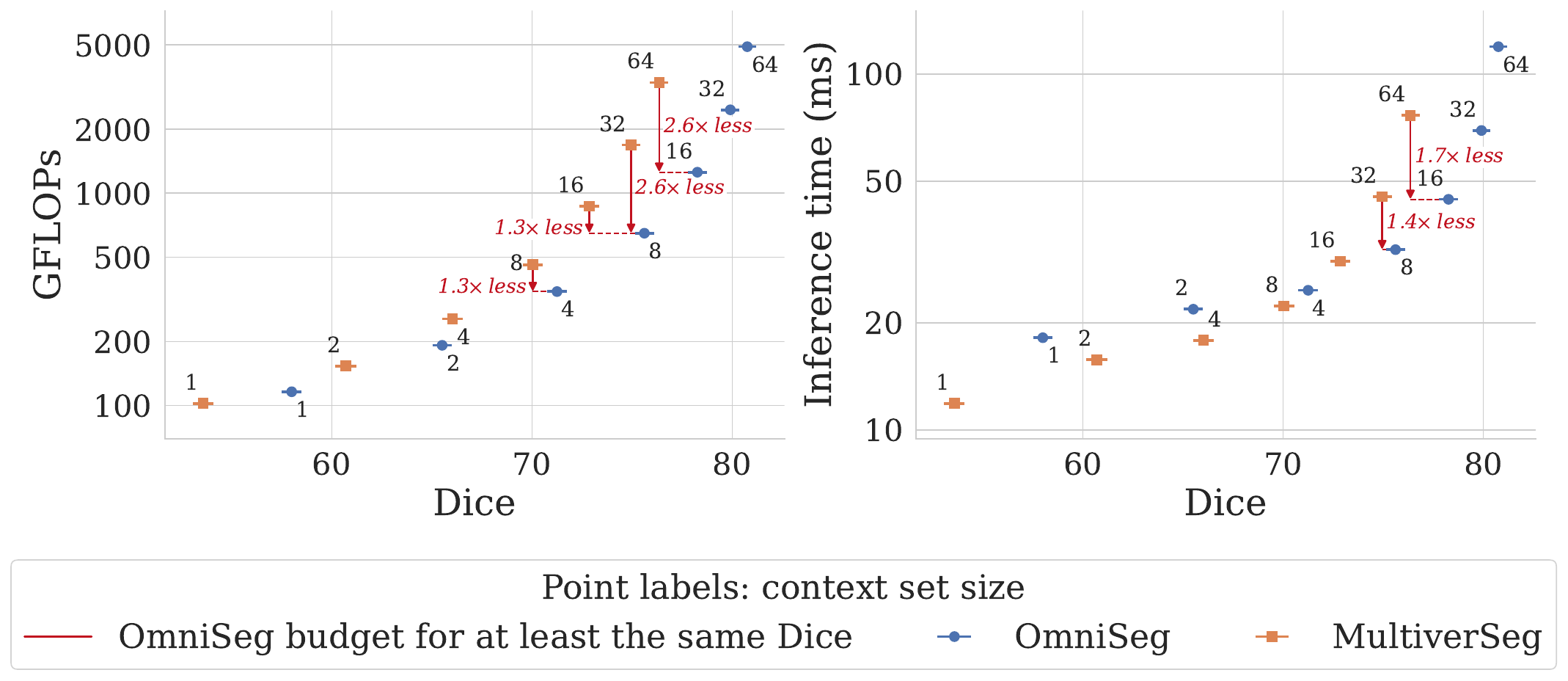}
    \caption{\textbf{Segmentation performance w.r.t inference budget, for different context set sizes.} Dice Score w.r.t inference time and w.r.t GFLOPs.}
    \label{fig:context_size_wrt_inference_budget}
\end{figure}

We plot in \cref{fig:context_size_wrt_inference_budget} the segmentation performance w.r.t the inference budget for different context set sizes. Even though our model induces a small overhead at equal support set sizes, it reaches a comparable segmentation performance to MultiverSeg with fewer context examples and less time. Especially, OmniSeg at S=8 is 2.4× faster than MultiverSeg at S=64 and uses 5.1× fewer GFLOPs, for 0.74 points less Dice which is within the confidence interval.

\subsection{Additional visualizations}\label{sec:qualitative_res_appendix}

\begin{figure}[h]
    \centering
    \includegraphics[width=1\linewidth]{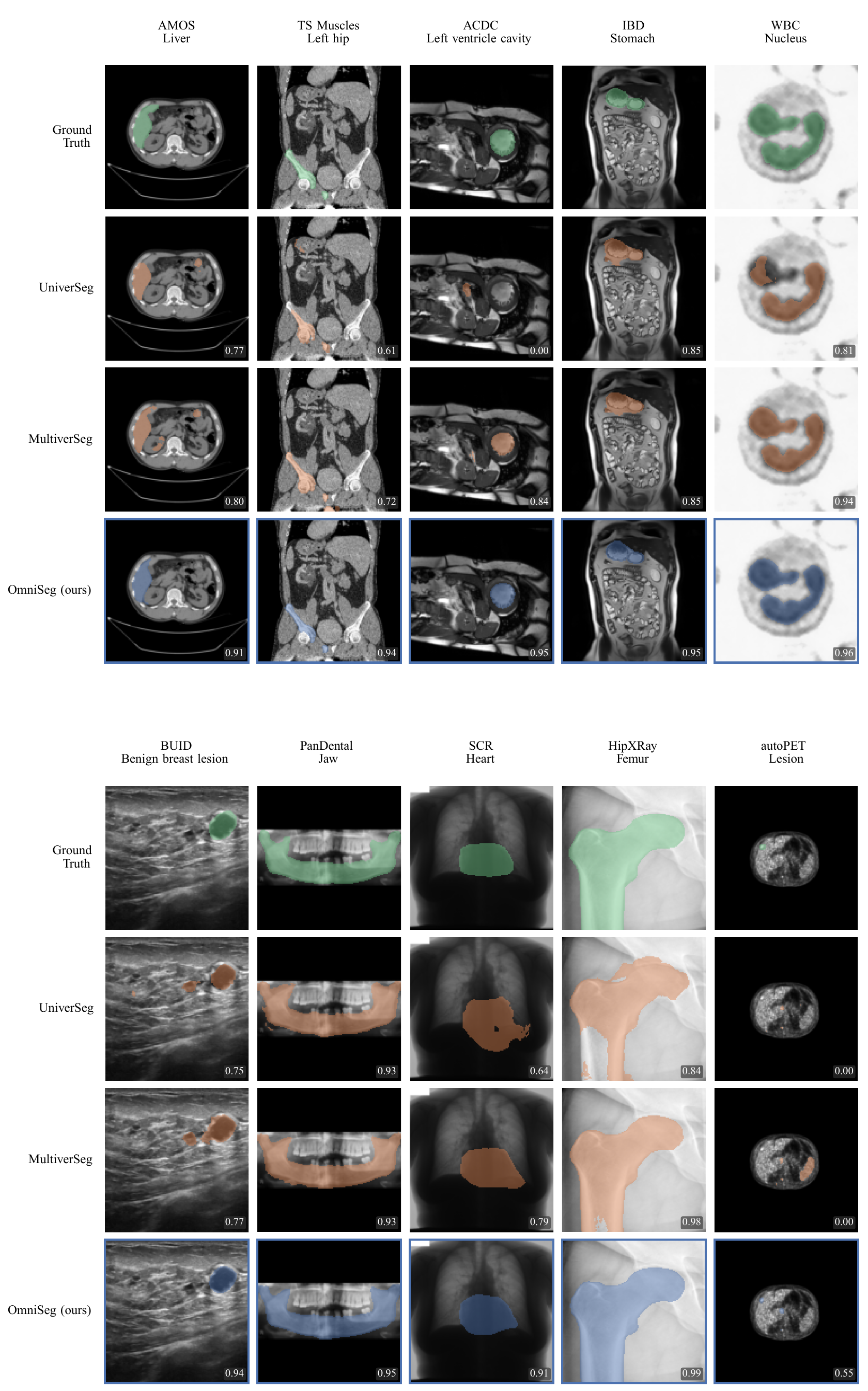}
    \caption{\textbf{Visual comparison of OmniSeg vs.\ baselines.}} 
    \label{fig:visu_compare_grid}
\end{figure}

\paragraph{Comparative qualitative results} We provide in \cref{fig:visu_compare_grid} the visual predictions for our model and two baselines for one example from each held-out test dataset, with context set size \(S=16\).
OmniSeg is less prone to smudges thanks to its stronger spatial awareness.

\begin{figure}
    \centering
    \includegraphics[width=\linewidth]{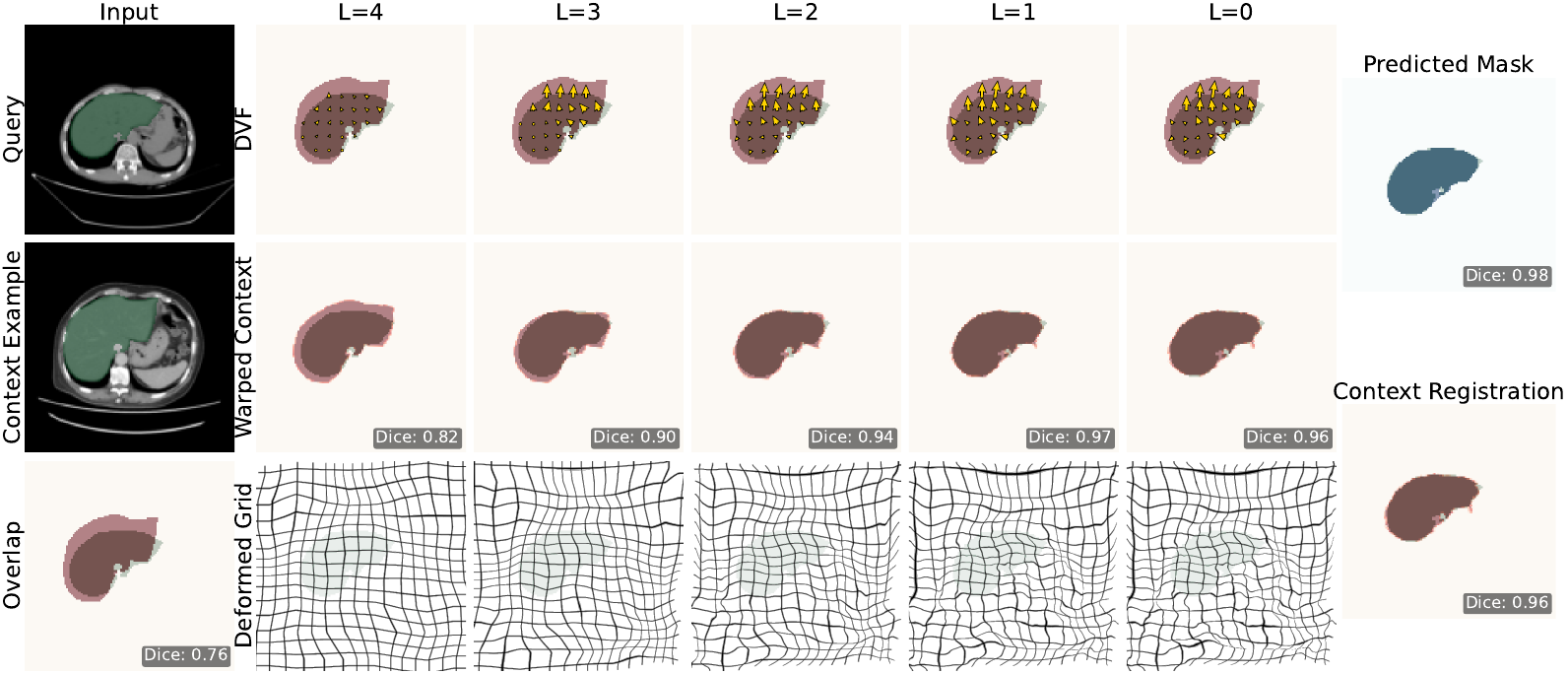}
    \vspace{0.5cm}
    \includegraphics[width=\linewidth]{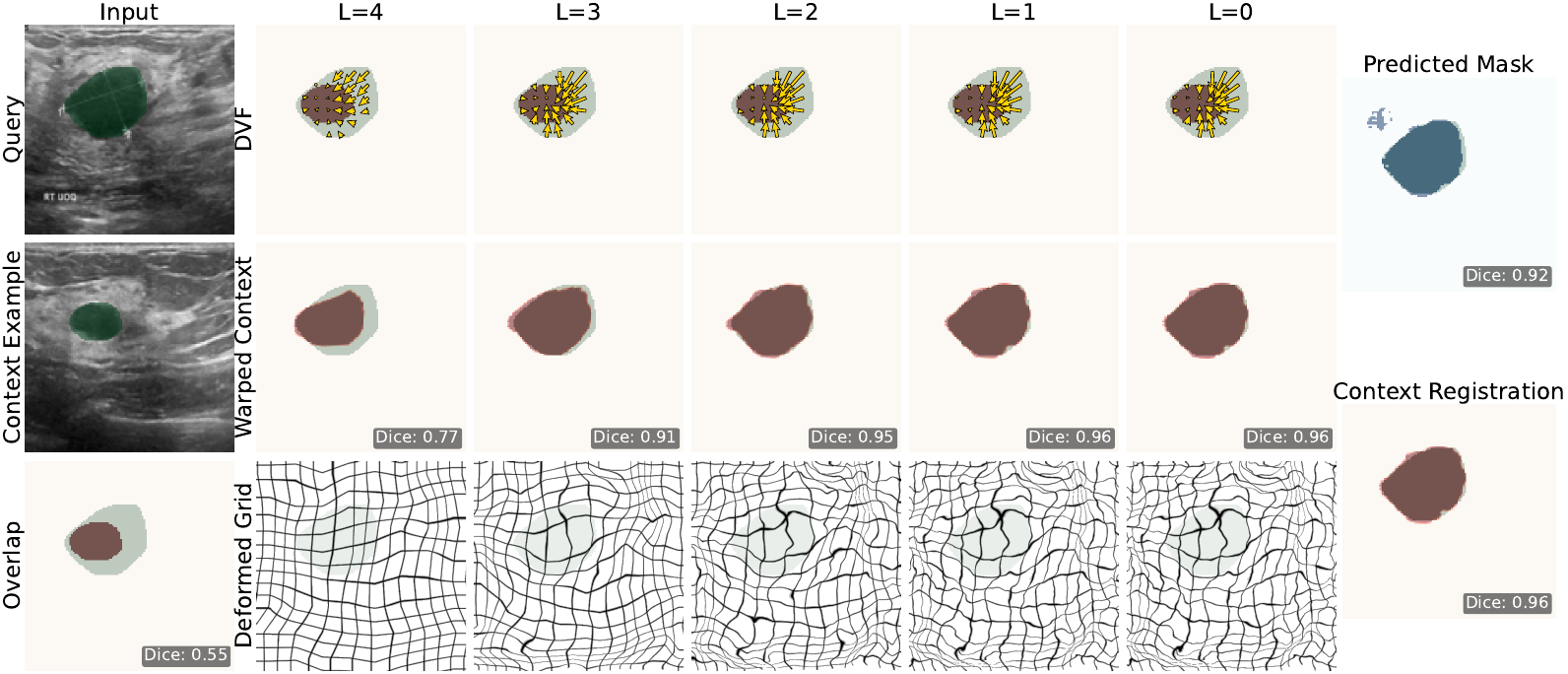}
    \vspace{0.5cm}
    \includegraphics[width=\linewidth]{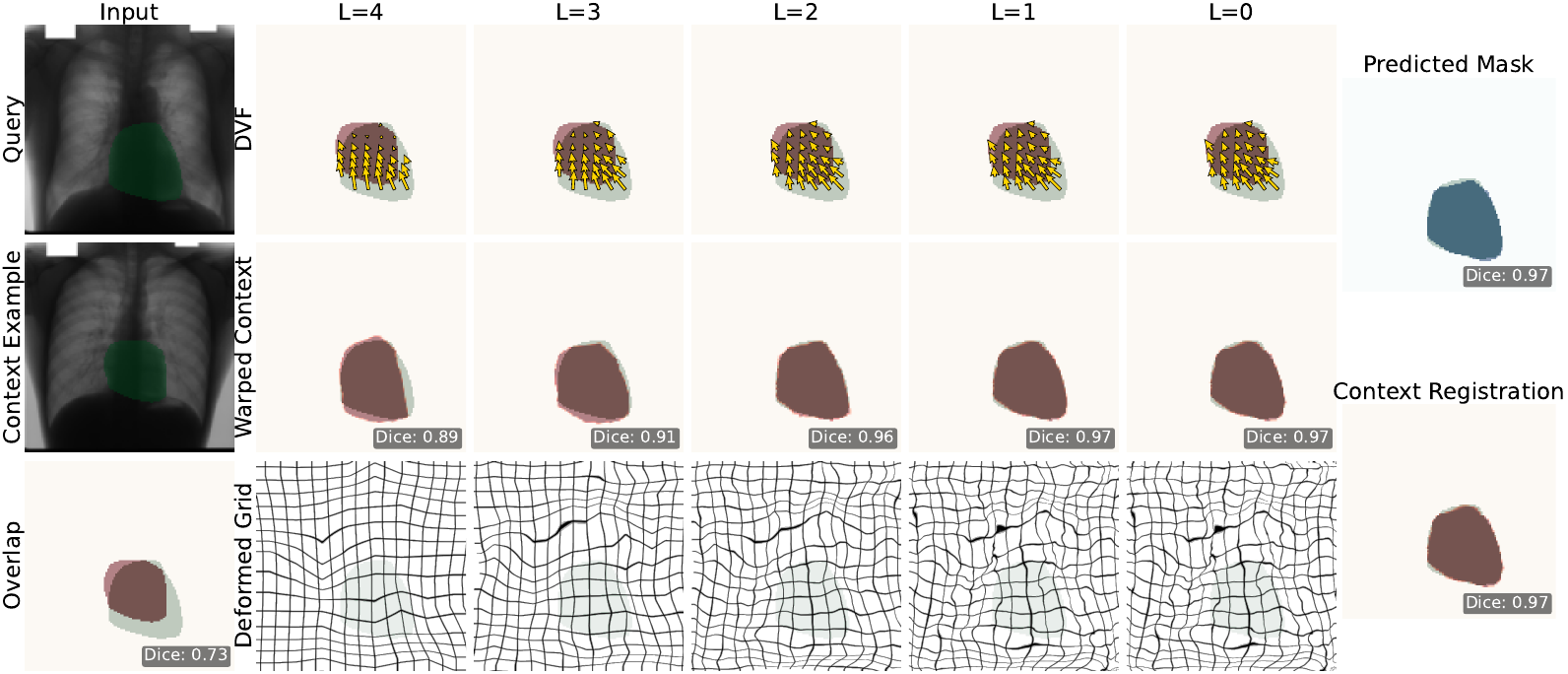}
    \caption{\textbf{Gradual registration of context onto query} for targets liver, lesion and heart for datasets AMOS, BUID and SCR, respectively. \textit{Top} row shows DVFs computed from feature maps in SRM, with context-query mask overlay. \textit{Middle} row overlaps warped context mask on query mask. \textit{Bottom} row shows the deformation grid.}
    \label{fig:gradual_registration}
\end{figure}

\paragraph{Deformation visualization} In \cref{fig:gradual_registration}, we provide a visualization of the gradual registration of the context on query along the decoder to extend \cref{fig:qualitative_analysis_deep_registration}. 
Context feature maps are registered onto query by SRM (\cref{eq:soft_registration}), guided by the registration loss (\cref{eq:loss_reg}), as visualized in the pixel space though their masks.

\section{General discussion}

\subsection{Societal impact and fairness}
\label{sec:societal}
By requiring only a handful of context examples rather than large annotated cohorts, OmniSeg could lower the annotation
burden for clinical deployment in settings where expert labels are scarce.
Being a multi-task model, OmniSeg can be leveraged for many use cases while capitalizing on shared user experiences
and integration processes. Realizing this benefit broadly depends on how
well the model generalizes beyond its training distribution. As detailed in \cref{sec:dataset_details}, our dataset,
though large and spanning 8 modalities, is compiled from publicly available sources acquired predominantly in North
American, Western European, and East Asian hospitals, and largely from adult patients. While our held-out evaluation
(\cref{sec:SOTA}) shows that OmniSeg generalizes to unseen sources, targets, and even an unseen modality, whether this
generalization extends to other demographics, age groups, or acquisition protocols typical of lower-resource settings
remains untested. Given that the reduced-annotation benefit of ICS would be most valuable precisely in such
under-represented settings, closing this evaluation gap is an important direction for future work to ensure the
technology benefits patients equitably.

\subsection{Environmental impact}
We coarsely estimate the total environmental footprint of the computations for this project at 3\,t\,CO\textsubscript{2}e, based 
on the energy performance of the cluster we used. This includes all training and experimentation related to the project,
including preliminary runs not reported in the final paper. For comparison, this roughly equates to two round-trip intercontinental flights\footnote{\url{https://icec.icao.int/calculator}}.

\subsection{Limitations}
\label{sec:limitations}

This study is restricted to 2D binary image segmentation at a resolution of \(128\times128\),
following previous work. Adaptations are probably needed to port this method to 3D, given the 
heavy computational cost induced by the local attention along this extra dimension.
Furthermore, OmniSeg adopts a registration paradigm to boost universal 
ICS performance. While this implicitly exploits the consistency of shapes across
medical segmentation tasks, this approach may not be well-suited when the topologies of the anatomical
targets vary substantially across subjects.
\clearpage{}%


\begin{thebibliography}{116}
\providecommand{\natexlab}[1]{#1}
\providecommand{\url}[1]{\texttt{#1}}
\expandafter\ifx\csname urlstyle\endcsname\relax
  \providecommand{\doi}[1]{doi: #1}\else
  \providecommand{\doi}{doi: \begingroup \urlstyle{rm}\Url}\fi

\bibitem[Ahmed et~al.(2020)Ahmed, Elmohr, Fuentes, Habra, Fisher, Perrier,
  Zhang, and Elsayes]{Adrenal-ACC-Ki67}
AA~Ahmed, MM~Elmohr, D~Fuentes, MA~Habra, SB~Fisher, ND~Perrier, M~Zhang, and
  KM~Elsayes.
\newblock Radiomic mapping model for prediction of ki-67 expression in
  adrenocortical carcinoma.
\newblock \emph{Clinical Radiology}, 75\penalty0 (6):\penalty0 479--e17, 2020.

\bibitem[Ahmed et~al.(2022)Ahmed, Ahmed, Baqai, and Umrani]{cysto_fluid_2022}
Zeeshan Ahmed, Munawar Ahmed, Attiya Baqai, and Fahim~Aziz Umrani.
\newblock Intraretinal cystoid fluid, 2022.
\newblock URL \url{https://www.kaggle.com/ds/2277068}.

\bibitem[Akinci~D'Antonoli et~al.(2025)Akinci~D'Antonoli, Berger, Indrakanti,
  Vishwanathan, Weiss, Jung, Berkarda, Rau, Reisert, K{\"u}stner, Walter,
  Merkle, Boll, Breit, Nicoli, Segeroth, Cyriac, Yang, and
  Wasserthal]{TotalSegmentatorMR}
Tugba Akinci~D'Antonoli, Lucas~K. Berger, Ashraya~K. Indrakanti, Nathan
  Vishwanathan, Jakob Weiss, Matthias Jung, Zeynep Berkarda, Alexander Rau,
  Marco Reisert, Thomas K{\"u}stner, Alexandra Walter, Elmar~M. Merkle,
  Daniel~T. Boll, Hanns-Christian Breit, Andrew~Phillip Nicoli, Martin
  Segeroth, Joshy Cyriac, Shan Yang, and Jakob Wasserthal.
\newblock Totalsegmentator mri: Robust sequence-independent segmentation of
  multiple anatomic structures in mri.
\newblock \emph{Radiology}, 314\penalty0 (2):\penalty0 e241613, 2025.
\newblock \doi{10.1148/radiol.241613}.
\newblock URL \url{https://doi.org/10.1148/radiol.241613}.
\newblock PMID: 39964271.

\bibitem[Al-Dhabyani et~al.(2020)Al-Dhabyani, Gomaa, Khaled, and
  Fahmy]{al2020dataset}
Walid Al-Dhabyani, Mohammed Gomaa, Hussien Khaled, and Aly Fahmy.
\newblock Dataset of breast ultrasound images.
\newblock \emph{Data in Brief}, 28:\penalty0 104863, 2020.

\bibitem[Antonelli et~al.(2022)Antonelli, Reinke, Bakas, Farahani,
  Kopp-Schneider, Landman, Litjens, Menze, Ronneberger, Summers,
  et~al.]{antonelli2022medical}
Michela Antonelli, Annika Reinke, Spyridon Bakas, Keyvan Farahani, Annette
  Kopp-Schneider, Bennett~A Landman, Geert Litjens, Bjoern Menze, Olaf
  Ronneberger, Ronald~M Summers, et~al.
\newblock The medical segmentation decathlon.
\newblock \emph{Nature communications}, 13\penalty0 (1):\penalty0 4128, 2022.

\bibitem[Bakas et~al.(2018)Bakas, Reyes, Jakab, Bauer, Rempfler, Crimi,
  et~al.]{brats18}
Spyridon Bakas, Mauricio Reyes, Andras Jakab, Stefan Bauer, Markus Rempfler,
  Alessandro Crimi, et~al.
\newblock Identifying the best machine learning algorithms for brain tumor
  segmentation, progression assessment, and overall survival prediction in the
  brats challenge.
\newblock \emph{arXiv preprint arXiv:1811.02629}, 2018.

\bibitem[Bakr et~al.(2018)Bakr, Gevaert, Echegaray, Ayers, Zhou, Shafiq, Zheng,
  Benson, Zhang, Leung, et~al.]{bakr2018radiogenomic}
Shaimaa Bakr, Olivier Gevaert, Sebastian Echegaray, Kelsey Ayers, Mu~Zhou,
  Majid Shafiq, Hong Zheng, Jalen~Anthony Benson, Weiruo Zhang, Ann~NC Leung,
  et~al.
\newblock A radiogenomic dataset of non-small cell lung cancer.
\newblock \emph{Scientific Data}, 5\penalty0 (1):\penalty0 1--9, 2018.

\bibitem[Bassi et~al.(2024)Bassi, Li, Tang, Isensee, Wang, Chen, Chou,
  Kirchhoff, Rokuss, Huang, Ye, He, Wald, Ulrich, Baumgartner, Roy, Maier-Hein,
  Jaeger, Ye, Xie, Zhang, Chen, Xia, Xing, Zhu, Sadegheih, Bozorgpour, Kumari,
  Azad, Merhof, Shi, Ma, Du, Bai, Huang, Zhao, Wang, Li, Gu, Dong, Yang,
  Mazurowski, Gupta, Wu, Zhuang, Chen, Roth, Xu, Blaschko, Decherchi, Cavalli,
  Yuille, and Zhou]{bassi2024touchstone}
Pedro~RAS Bassi, Wenxuan Li, Yucheng Tang, Fabian Isensee, Zifu Wang, Jieneng
  Chen, Yu-Cheng Chou, Yannick Kirchhoff, Maximilian Rokuss, Ziyan Huang, Jin
  Ye, Junjun He, Tassilo Wald, Constantin Ulrich, Michael Baumgartner, Saikat
  Roy, Klaus~H. Maier-Hein, Paul Jaeger, Yiwen Ye, Yutong Xie, Jianpeng Zhang,
  Ziyang Chen, Yong Xia, Zhaohu Xing, Lei Zhu, Yousef Sadegheih, Afshin
  Bozorgpour, Pratibha Kumari, Reza Azad, Dorit Merhof, Pengcheng Shi, Ting Ma,
  Yuxin Du, Fan Bai, Tiejun Huang, Bo~Zhao, Haonan Wang, Xiaomeng Li, Hanxue
  Gu, Haoyu Dong, Jichen Yang, Maciej~A. Mazurowski, Saumya Gupta, Linshan Wu,
  Jiaxin Zhuang, Hao Chen, Holger Roth, Daguang Xu, Matthew~B. Blaschko, Sergio
  Decherchi, Andrea Cavalli, Alan~L. Yuille, and Zongwei Zhou.
\newblock Touchstone benchmark: Are we on the right way for evaluating ai
  algorithms for medical segmentation?
\newblock \emph{Neural Information Processing Systems}, 2024.

\bibitem[Behboodi et~al.(2024)Behboodi, Carton, Chabanas, de~Ribaupierre,
  Solheim, Munkvold, Rivaz, Xiao, and Reinertsen]{behboodi2024open}
Bahareh Behboodi, Francois-Xavier Carton, Matthieu Chabanas, Sandrine
  de~Ribaupierre, Ole Solheim, Bodil~KR Munkvold, Hassan Rivaz, Yiming Xiao,
  and Ingerid Reinertsen.
\newblock Open access segmentations of intraoperative brain tumor ultrasound
  images.
\newblock \emph{Medical Physics}, 51\penalty0 (9):\penalty0 6525--6532, 2024.

\bibitem[Bernard et~al.(2018)Bernard, Lalande, Zotti, Cervenansky, Yang, Heng,
  Cetin, Lekadir, Camara, Ballester, et~al.]{ACDC}
Olivier Bernard, Alain Lalande, Clement Zotti, Frederick Cervenansky, Xin Yang,
  Pheng-Ann Heng, Irem Cetin, Karim Lekadir, Oscar Camara, Miguel
  Angel~Gonzalez Ballester, et~al.
\newblock Deep learning techniques for automatic mri cardiac multi-structures
  segmentation and diagnosis: is the problem solved?
\newblock \emph{IEEE Transactions on Medical Imaging}, 37\penalty0
  (11):\penalty0 2514--2525, 2018.

\bibitem[Bhatia et~al.(2022)Bhatia, Brunner, Öztürk, Kapoor, Rong, Mai,
  Thielert, Ali, Al-Maskari, Paetzold, et~al.]{SELMA3D-4}
Harsharan~Singh Bhatia, Andreas-David Brunner, Furkan Öztürk, Saketh Kapoor,
  Zhouyi Rong, Hongcheng Mai, Marvin Thielert, Mayar Ali, Rami Al-Maskari,
  Johannes~Christian Paetzold, et~al.
\newblock Spatial proteomics in three-dimensional intact specimens.
\newblock \emph{Cell}, 185\penalty0 (26):\penalty0 5040--5058, 2022.

\bibitem[Bilic et~al.(2023)Bilic, Christ, Li, Vorontsov, Ben-Cohen, Kaissis,
  Szeskin, Jacobs, Mamani, Chartrand, Lohöfer, Holch, Sommer, Hofmann,
  Hostettler, Lev-Cohain, Drozdzal, Amitai, Vivanti, Sosna, Ezhov, Sekuboyina,
  Navarro, Kofler, Paetzold, Shit, Hu, Lipková, Rempfler, Piraud, Kirschke,
  Wiestler, Zhang, Hülsemeyer, Beetz, Ettlinger, Antonelli, Bae, Bellver, Bi,
  Chen, Chlebus, Dam, Dou, Fu, Georgescu, i~Nieto, Gruen, Han, Heng, Hesser,
  Moltz, Igel, Isensee, Jäger, Jia, Kaluva, Khened, Kim, Kim, Kim, Kohl,
  Konopczynski, Kori, Krishnamurthi, Li, Li, Li, Li, Lowengrub, Ma, Maier-Hein,
  Maninis, Meine, Merhof, Pai, Perslev, Petersen, Pont-Tuset, Qi, Qi, Rippel,
  Roth, Sarasua, Schenk, Shen, Torres, Wachinger, Wang, Weninger, Wu, Xu, Yang,
  Yu, Yuan, Yue, Zhang, Cardoso, Bakas, Braren, Heinemann, Pal, Tang, Kadoury,
  Soler, {van Ginneken}, Greenspan, Joskowicz, and Menze]{LiTS}
Patrick Bilic, Patrick Christ, Hongwei~Bran Li, Eugene Vorontsov, Avi
  Ben-Cohen, Georgios Kaissis, Adi Szeskin, Colin Jacobs, Gabriel
  Efrain~Humpire Mamani, Gabriel Chartrand, Fabian Lohöfer, Julian~Walter
  Holch, Wieland Sommer, Felix Hofmann, Alexandre Hostettler, Naama Lev-Cohain,
  Michal Drozdzal, Michal~Marianne Amitai, Refael Vivanti, Jacob Sosna, Ivan
  Ezhov, Anjany Sekuboyina, Fernando Navarro, Florian Kofler, Johannes~C.
  Paetzold, Suprosanna Shit, Xiaobin Hu, Jana Lipková, Markus Rempfler, Marie
  Piraud, Jan Kirschke, Benedikt Wiestler, Zhiheng Zhang, Christian
  Hülsemeyer, Marcel Beetz, Florian Ettlinger, Michela Antonelli, Woong Bae,
  Míriam Bellver, Lei Bi, Hao Chen, Grzegorz Chlebus, Erik~B. Dam, Qi~Dou,
  Chi-Wing Fu, Bogdan Georgescu, Xavier~Giró i~Nieto, Felix Gruen, Xu~Han,
  Pheng-Ann Heng, Jürgen Hesser, Jan~Hendrik Moltz, Christian Igel, Fabian
  Isensee, Paul Jäger, Fucang Jia, Krishna~Chaitanya Kaluva, Mahendra Khened,
  Ildoo Kim, Jae-Hun Kim, Sungwoong Kim, Simon Kohl, Tomasz Konopczynski,
  Avinash Kori, Ganapathy Krishnamurthi, Fan Li, Hongchao Li, Junbo Li,
  Xiaomeng Li, John Lowengrub, Jun Ma, Klaus Maier-Hein, Kevis-Kokitsi Maninis,
  Hans Meine, Dorit Merhof, Akshay Pai, Mathias Perslev, Jens Petersen, Jordi
  Pont-Tuset, Jin Qi, Xiaojuan Qi, Oliver Rippel, Karsten Roth, Ignacio
  Sarasua, Andrea Schenk, Zengming Shen, Jordi Torres, Christian Wachinger,
  Chunliang Wang, Leon Weninger, Jianrong Wu, Daguang Xu, Xiaoping Yang, Simon
  Chun-Ho Yu, Yading Yuan, Miao Yue, Liping Zhang, Jorge Cardoso, Spyridon
  Bakas, Rickmer Braren, Volker Heinemann, Christopher Pal, An~Tang, Samuel
  Kadoury, Luc Soler, Bram {van Ginneken}, Hayit Greenspan, Leo Joskowicz, and
  Bjoern Menze.
\newblock The liver tumor segmentation benchmark (lits).
\newblock \emph{Medical Image Analysis}, 84:\penalty0 102680, 2023.

\bibitem[Bloch et~al.(2015)Bloch, Madabhushi, Huisman, Freymann, Kirby, Grauer,
  Enquobahrie, Jaffe, Clarke, and Farahani]{bloch2015nci}
Nathan Bloch, Anant Madabhushi, Henkjan Huisman, John Freymann, Justin Kirby,
  Michael Grauer, Andinet Enquobahrie, Carl Jaffe, Laurence Clarke, and Keyvan
  Farahani.
\newblock Nci-isbi 2013 challenge: Automated segmentation of prostate
  structures.
\newblock \emph{The Cancer Imaging Archive}, 2015.

\bibitem[Bowen et~al.(2018)Bowen, Yuh, Hippe, Wu, Partridge, Elias, Jia, Huang,
  Sandison, Nelson, et~al.]{bowen2018tumor}
Stephen~R Bowen, William~TC Yuh, Daniel~S Hippe, Wei Wu, Savannah~C Partridge,
  Saba Elias, Guang Jia, Zhibin Huang, George~A Sandison, Dennis Nelson, et~al.
\newblock Tumor radiomic heterogeneity: multiparametric functional imaging to
  characterize variability and predict response following cervical cancer
  radiation therapy.
\newblock \emph{Journal of Magnetic Resonance Imaging}, 47\penalty0
  (5):\penalty0 1388--1396, 2018.

\bibitem[Brahmi et~al.(2025)Brahmi, Jdey, and Drira]{brahmi2025panoramic}
W~Brahmi, I~Jdey, and F~Drira.
\newblock Panoramic dental xray dataset.
\newblock \emph{Kaggle}, 2025.

\bibitem[Brahmi \& Jdey(2024)Brahmi and Jdey]{brahmi2024automatic}
Walid Brahmi and Imen Jdey.
\newblock Automatic tooth instance segmentation and identification from
  panoramic x-ray images using deep cnn.
\newblock \emph{Multimedia Tools and Applications}, 83\penalty0 (18):\penalty0
  55565--55585, 2024.

\bibitem[Brahmi et~al.(2024)Brahmi, Jdey, and Drira]{brahmi2024exploring}
Walid Brahmi, Imen Jdey, and Fadoua Drira.
\newblock Exploring the role of convolutional neural networks (cnn) in dental
  radiography segmentation: A comprehensive systematic literature review.
\newblock \emph{Engineering Applications of Artificial Intelligence},
  133:\penalty0 108510, 2024.

\bibitem[Butoi* et~al.(2023)Butoi*, Ortiz*, Ma, Sabuncu, Guttag, and
  Dalca]{butoi2023universeg}
Victor~Ion Butoi*, Jose Javier~Gonzalez Ortiz*, Tianyu Ma, Mert~R. Sabuncu,
  John Guttag, and Adrian~V. Dalca.
\newblock Universeg: Universal medical image segmentation.
\newblock \emph{International Conference on Computer Vision}, 2023.

\bibitem[Candemir et~al.(2013)Candemir, Jaeger, Palaniappan, Musco, Singh, Xue,
  Karargyris, Antani, Thoma, and McDonald]{candemir2013lung}
Sema Candemir, Stefan Jaeger, Kannappan Palaniappan, Jonathan~P Musco, Rahul~K
  Singh, Zhiyun Xue, Alexandros Karargyris, Sameer Antani, George Thoma, and
  Clement~J McDonald.
\newblock Lung segmentation in chest radiographs using anatomical atlases with
  nonrigid registration.
\newblock \emph{IEEE transactions on medical imaging}, 33\penalty0
  (2):\penalty0 577--590, 2013.

\bibitem[Cao et~al.(2022)Cao, Wang, Chen, Jiang, Zhang, Tian, and
  Wang]{swinunet}
Hu~Cao, Yueyue Wang, Joy Chen, Dongsheng Jiang, Xiaopeng Zhang, Qi~Tian, and
  Manning Wang.
\newblock Swin-unet: Unet-like pure transformer for medical image segmentation.
\newblock In \emph{Proceedings of the European Conference on Computer Vision
  Workshops(ECCVW)}, 2022.

\bibitem[Carballal et~al.(2018)Carballal, Novoa, Fernandez-Lozano,
  Garc{\'\i}a-Guimaraes, Aldama-L{\'o}pez, Calvi{\~n}o-Santos,
  Vazquez-Rodriguez, and Pazos]{carballal2018automatic}
Adrian Carballal, Francisco~J Novoa, Carlos Fernandez-Lozano, Marcos
  Garc{\'\i}a-Guimaraes, Guillermo Aldama-L{\'o}pez, Ram{\'o}n
  Calvi{\~n}o-Santos, Jos{\'e}~Manuel Vazquez-Rodriguez, and Alejandro Pazos.
\newblock Automatic multiscale vascular image segmentation algorithm for
  coronary angiography.
\newblock \emph{Biomedical Signal Processing and Control}, 46:\penalty0 1--9,
  2018.

\bibitem[Chen et~al.(2024)Chen, Mei, Li, Lu, Yu, Wei, Luo, Xie, Adeli, Wang,
  Lungren, Zhang, Xing, Lu, Yuille, and Zhou]{CHEN2024103280}
Jieneng Chen, Jieru Mei, Xianhang Li, Yongyi Lu, Qihang Yu, Qingyue Wei,
  Xiangde Luo, Yutong Xie, Ehsan Adeli, Yan Wang, Matthew~P. Lungren, Shaoting
  Zhang, Lei Xing, Le~Lu, Alan Yuille, and Yuyin Zhou.
\newblock Transunet: Rethinking the u-net architecture design for medical image
  segmentation through the lens of transformers.
\newblock \emph{Medical Image Analysis}, 97:\penalty0 103280, 2024.
\newblock ISSN 1361-8415.
\newblock \doi{https://doi.org/10.1016/j.media.2024.103280}.
\newblock URL
  \url{https://www.sciencedirect.com/science/article/pii/S1361841524002056}.

\bibitem[Chowdhury et~al.(2020)Chowdhury, Rahman, Khandakar, Mazhar, Kadir,
  Mahbub, Islam, Khan, Iqbal, Al~Emadi, et~al.]{chowdhury2020can}
Muhammad~EH Chowdhury, Tawsifur Rahman, Amith Khandakar, Rashid Mazhar,
  Muhammad~Abdul Kadir, Zaid~Bin Mahbub, Khandakar~Reajul Islam,
  Muhammad~Salman Khan, Atif Iqbal, Nasser Al~Emadi, et~al.
\newblock Can ai help in screening viral and covid-19 pneumonia?
\newblock \emph{Ieee Access}, 8:\penalty0 132665--132676, 2020.

\bibitem[Clark et~al.(2013)Clark, Vendt, Smith, Freymann, Kirby, Koppel, Moore,
  Phillips, Maffitt, Pringle, et~al.]{TCIA}
Kenneth Clark, Bruce Vendt, Kirk Smith, John Freymann, Justin Kirby, Paul
  Koppel, Stephen Moore, Stanley Phillips, David Maffitt, Michael Pringle,
  et~al.
\newblock The cancer imaging archive (tcia): maintaining and operating a public
  information repository.
\newblock \emph{Journal of Digital Imaging}, 26\penalty0 (6):\penalty0
  1045--1057, 2013.

\bibitem[{CREMI}(2016)]{CREMI2016}
{CREMI}.
\newblock {Miccai challenge on circuit reconstruction from electron microscopy
  images}, 2016.
\newblock URL \url{https://cremi.org/}.
\newblock Accessed: 2020-10-27.

\bibitem[Cuttano et~al.(2026)Cuttano, Trivigno, Reich, Cremers, Masone, and
  Roth]{cuttano2026insid3}
Claudia Cuttano, Gabriele Trivigno, Christoph Reich, Daniel Cremers, Carlo
  Masone, and Stefan Roth.
\newblock {INSID3}: Training-free in-context segmentation with {DINOv3}.
\newblock In \emph{Proceedings of the IEEE/CVF Conference on Computer Vision
  and Pattern Recognition (CVPR)}, 2026.

\bibitem[Czolbe \& Dalca(2023)Czolbe and Dalca]{Czolbe_2023_CVPR}
Steffen Czolbe and Adrian~V Dalca.
\newblock Neuralizer: General neuroimage analysis without re-training.
\newblock In \emph{Proceedings of the IEEE/CVF conference on computer vision
  and pattern recognition}, pp.\  6217--6230, 2023.

\bibitem[Ding et~al.(2020)Ding, Li, Zhuang, and Huang]{Ding2020CrossModality}
Wangbin Ding, Lei Li, Xiahai Zhuang, and Liqin Huang.
\newblock Cross-modality multi-atlas segmentation using deep neural networks.
\newblock In \emph{Medical Image Computing and Computer Assisted Intervention
  -- MICCAI 2020}, volume 12263 of \emph{Lecture Notes in Computer Science},
  pp.\  243--253. Springer, 2020.
\newblock \doi{10.1007/978-3-030-59716-0_23}.
\newblock arXiv:2008.08946.

\bibitem[Dorent et~al.(2023)Dorent, Kujawa, Ivory, Bakas, Rieke, Joutard,
  Glocker, Cardoso, Modat, Batmanghelich, et~al.]{CrossMoDA}
Reuben Dorent, Aaron Kujawa, Marina Ivory, Spyridon Bakas, Nicola Rieke, Samuel
  Joutard, Ben Glocker, Jorge Cardoso, Marc Modat, Kayhan Batmanghelich, et~al.
\newblock Crossmoda 2021 challenge: Benchmark of cross-modality domain
  adaptation techniques for vestibular schwannoma and cochlea segmentation.
\newblock \emph{Medical Image Analysis}, 83:\penalty0 102628, 2023.

\bibitem[Duque et~al.(2024)Duque, Marquardt, Velikova, Lacourpaille, Nordez,
  Crouzier, Lee, Mateus, and Navab]{duque2024ultrasound}
Vanessa~Gonzalez Duque, Alexandra Marquardt, Yordanka Velikova, Lilian
  Lacourpaille, Antoine Nordez, Marion Crouzier, Hong~Joo Lee, Diana Mateus,
  and Nassir Navab.
\newblock Ultrasound segmentation analysis via distinct and completed
  anatomical borders.
\newblock \emph{International Journal of Computer Assisted Radiology and
  Surgery}, 19\penalty0 (7):\penalty0 1419--1427, 2024.

\bibitem[Engelson et~al.(2024)Engelson, Ehrhardt, Kepp, Niemeijer, and
  Handels]{engelson2024lnq}
Sofija Engelson, Jan Ehrhardt, Timo Kepp, Joshua Niemeijer, and Heinz Handels.
\newblock Lnq challenge 2023: Learning mediastinal lymph node segmentation with
  a probabilistic lymph node atlas.
\newblock \emph{arXiv preprint arXiv:2406.03984}, 2024.

\bibitem[Fedorov et~al.(2018)Fedorov, Schwier, Clunie, Herz, Pieper, Kikinis,
  Tempany, and Fennessy]{QIN-PROSTATE}
Andriy Fedorov, Michael Schwier, David Clunie, Christian Herz, Steve Pieper,
  Ron Kikinis, Clare Tempany, and Fiona Fennessy.
\newblock An annotated test-retest collection of prostate multiparametric mri.
\newblock \emph{Scientific Data}, 5\penalty0 (1):\penalty0 1--13, 2018.

\bibitem[Gao et~al.(2025)Gao, Liu, Li, Li, Chen, Zhou, and
  Metaxas]{Gao_2025_CVPR}
Yunhe Gao, Di~Liu, Zhuowei Li, Yunsheng Li, Dongdong Chen, Mu~Zhou, and
  Dimitris~N. Metaxas.
\newblock Show and segment: Universal medical image segmentation via in-context
  learning.
\newblock In \emph{Proceedings of the IEEE/CVF Conference on Computer Vision
  and Pattern Recognition (CVPR)}, pp.\  20830--20840, June 2025.

\bibitem[Gatidis et~al.(2022)Gatidis, Hepp, Fr{\"u}h, La~Foug{\`e}re, Nikolaou,
  Pfannenberg, Sch{\"o}lkopf, K{\"u}stner, Cyran, and Rubin]{autoPET-data}
Sergios Gatidis, Tobias Hepp, Marcel Fr{\"u}h, Christian La~Foug{\`e}re,
  Konstantin Nikolaou, Christina Pfannenberg, Bernhard Sch{\"o}lkopf, Thomas
  K{\"u}stner, Clemens Cyran, and Daniel Rubin.
\newblock A whole-body fdg-pet/ct dataset with manually annotated tumor
  lesions.
\newblock \emph{Scientific Data}, 9\penalty0 (1):\penalty0 601, 2022.

\bibitem[Gatidis et~al.(2024)Gatidis, Fr\"{u}h, Fabritius, Gu, Nikolaou,
  Fougère, Ye, He, Peng, Bi, Ma, Wang, Zhang, Huang, Heiliger, Marinov,
  Stiefelhagen, Egger, Kleesiek, Sibille, Xiang, Bendazzoli, Astaraki,
  Ingrisch, Cyran, and K\"{u}stner]{autoPET-summary}
Sergios Gatidis, Marcel Fr\"{u}h, Matthias~P. Fabritius, Sijing Gu, Konstantin
  Nikolaou, Christian~La Fougère, Jin Ye, Junjun He, Yige Peng, Lei Bi, Jun
  Ma, Bo~Wang, Jia Zhang, Yukun Huang, Lars Heiliger, Zdravko Marinov, Rainer
  Stiefelhagen, Jan Egger, Jens Kleesiek, Ludovic Sibille, Lei Xiang, Simone
  Bendazzoli, Mehdi Astaraki, Michael Ingrisch, Clemens~C. Cyran, and Thomas
  K\"{u}stner.
\newblock Results from the autopet challenge on fully automated lesion
  segmentation in oncologic pet/ct imaging.
\newblock \emph{Nature Machine Intelligence}, 6\penalty0 (11):\penalty0
  1396--1405, 2024.

\bibitem[Guo et~al.(2026)Guo, Gao, Ye, Gu, Zhou, Axel, and
  Metaxas]{guo2025kprismknowledgeguidedpromptintegrated}
Bangwei Guo, Yunhe Gao, Meng Ye, Difei Gu, Yang Zhou, Leon Axel, and
  Dimitris~N. Metaxas.
\newblock K-prism: A knowledge-guided and prompt integrated universal medical
  image segmentation model.
\newblock In \emph{The Fourteenth International Conference on Learning
  Representations}, 2026.
\newblock URL \url{https://openreview.net/forum?id=gvRf95K4im}.

\bibitem[Gut(2021)]{gut2021x}
Daniel Gut.
\newblock X-ray images of the hip joints.
\newblock \emph{Mendeley Data}, 1, 2021.

\bibitem[He \& Li(2025)He and Li]{He_2025_ICCV}
Yuting He and Shuo Li.
\newblock Vector contrastive learning for pixel-wise pretraining in medical
  vision.
\newblock In \emph{Proceedings of the IEEE/CVF International Conference on
  Computer Vision (ICCV)}, pp.\  19827--19837, October 2025.

\bibitem[He et~al.(2022)He, Ge, Qi, Chen, Wu, Coatrieux, Yang, and Li]{9842340}
Yuting He, Rongjun Ge, Xiaoming Qi, Yang Chen, Jiasong Wu, Jean-Louis
  Coatrieux, Guanyu Yang, and Shuo Li.
\newblock Learning better registration to learn better few-shot medical image
  segmentation: Authenticity, diversity, and robustness.
\newblock \emph{IEEE Transactions on Neural Networks and Learning Systems},
  pp.\  1--14, 2022.
\newblock \doi{10.1109/TNNLS.2022.3190452}.

\bibitem[Heller et~al.(2021)Heller, Isensee, Maier-Hein, Hou, Xie, Li, Nan, Mu,
  Lin, Han, et~al.]{heller2021state}
Nicholas Heller, Fabian Isensee, Klaus~H Maier-Hein, Xiaoshuai Hou, Chunmei
  Xie, Fengyi Li, Yang Nan, Guangrui Mu, Zhiyong Lin, Miofei Han, et~al.
\newblock The state of the art in kidney and kidney tumor segmentation in
  contrast-enhanced ct imaging: Results of the kits19 challenge.
\newblock \emph{Medical Image Analysis}, 67:\penalty0 101821, 2021.

\bibitem[Hernandez~Petzsche et~al.(2022)Hernandez~Petzsche, de~la Rosa,
  Hanning, Wiest, Valenzuela, Reyes, Meyer, Liew, Kofler, Ezhov,
  et~al.]{hernandez2022isles}
Moritz~R Hernandez~Petzsche, Ezequiel de~la Rosa, Uta Hanning, Roland Wiest,
  Waldo Valenzuela, Mauricio Reyes, Maria Meyer, Sook-Lei Liew, Florian Kofler,
  Ivan Ezhov, et~al.
\newblock Isles 2022: A multi-center magnetic resonance imaging stroke lesion
  segmentation dataset.
\newblock \emph{Scientific Data}, 9\penalty0 (1):\penalty0 762, 2022.

\bibitem[Hu et~al.(2025{\natexlab{a}})Hu, Peng, Yang, Guo, Shang, Shi, Ye, and
  Ma]{hu2025neuroverse3d}
Jiesi Hu, Hanyang Peng, Yanwu Yang, Xutao Guo, Yang Shang, Pengcheng Shi,
  Chenfei Ye, and Ting Ma.
\newblock Neuroverse3d: Developing in-context learning universal model for
  neuroimaging in 3d.
\newblock In \emph{Proceedings of the IEEE/CVF International Conference on
  Computer Vision}, pp.\  21721--21731, 2025{\natexlab{a}}.

\bibitem[Hu et~al.(2025{\natexlab{b}})Hu, Liao, Zhen, Fu, and Xia]{hu2025ccv}
Shishuai Hu, Zehui Liao, Liangli Zhen, Huazhu Fu, and Yong Xia.
\newblock Cycle context verification for in-context medical image segmentation.
\newblock In \emph{Medical Image Computing and Computer Assisted Intervention
  -- MICCAI 2025}, volume 15960 of \emph{Lecture Notes in Computer Science},
  pp.\  141--151. Springer, 2025{\natexlab{b}}.
\newblock \doi{10.1007/978-3-032-04927-8_14}.

\bibitem[Isensee et~al.(2025)Isensee, Rokuss, Krämer, Dinkelacker, Ravindran,
  Stritzke, Hamm, Wald, Langenberg, Ulrich, Deissler, Floca, and
  Maier-Hein]{isensee2025nninteractiveredefining3dpromptable}
Fabian Isensee, Maximilian Rokuss, Lars Krämer, Stefan Dinkelacker, Ashis
  Ravindran, Florian Stritzke, Benjamin Hamm, Tassilo Wald, Moritz Langenberg,
  Constantin Ulrich, Jonathan Deissler, Ralf Floca, and Klaus Maier-Hein.
\newblock nninteractive: Redefining 3d promptable segmentation, 2025.
\newblock URL \url{https://arxiv.org/abs/2503.08373}.

\bibitem[Jaeger et~al.(2013)Jaeger, Karargyris, Candemir, Folio, Siegelman,
  Callaghan, Xue, Palaniappan, Singh, Antani, et~al.]{jaeger2013automatic}
Stefan Jaeger, Alexandros Karargyris, Sema Candemir, Les Folio, Jenifer
  Siegelman, Fiona Callaghan, Zhiyun Xue, Kannappan Palaniappan, Rahul~K Singh,
  Sameer Antani, et~al.
\newblock Automatic tuberculosis screening using chest radiographs.
\newblock \emph{IEEE transactions on medical imaging}, 33\penalty0
  (2):\penalty0 233--245, 2013.

\bibitem[Ji et~al.(2022)Ji, Bai, GE, Yang, Zhu, Zhang, Li, Zhanng, Ma, Wan, and
  Luo]{ji2022amos}
Yuanfeng Ji, Haotian Bai, Chongjian GE, Jie Yang, Ye~Zhu, Ruimao Zhang, Zhen
  Li, Lingyan Zhanng, Wanling Ma, Xiang Wan, and Ping Luo.
\newblock {AMOS}: A large-scale abdominal multi-organ benchmark for versatile
  medical image segmentation.
\newblock In \emph{Thirty-sixth Conference on Neural Information Processing
  Systems Datasets and Benchmarks Track}, 2022.

\bibitem[Kaltenecker et~al.(2024)Kaltenecker, Al-Maskari, Negwer, Hoeher,
  Kofler, Zhao, Todorov, Rong, Paetzold, Wiestler, et~al.]{SELMA3D-1}
Doris Kaltenecker, Rami Al-Maskari, Moritz Negwer, Luciano Hoeher, Florian
  Kofler, Shan Zhao, Mihail Todorov, Zhouyi Rong, Johannes~Christian Paetzold,
  Benedikt Wiestler, et~al.
\newblock Virtual reality-empowered deep-learning analysis of brain cells.
\newblock \emph{Nature Methods}, 21\penalty0 (7):\penalty0 1306--1315, 2024.

\bibitem[Kavur et~al.(2021)Kavur, Gezer, Bar{\i}{\c{s}}, Aslan, Conze, Groza,
  Pham, Chatterjee, Ernst, {\"O}zkan, et~al.]{kavur2021chaos}
A~Emre Kavur, N~Sinem Gezer, Mustafa Bar{\i}{\c{s}}, Sinem Aslan, Pierre-Henri
  Conze, Vladimir Groza, Duc~Duy Pham, Soumick Chatterjee, Philipp Ernst,
  Sava{\c{s}} {\"O}zkan, et~al.
\newblock Chaos challenge-combined (ct-mr) healthy abdominal organ
  segmentation.
\newblock \emph{Medical Image Analysis}, 69:\penalty0 101950, 2021.

\bibitem[Kirillov et~al.(2023)Kirillov, Mintun, Ravi, Mao, Rolland, Gustafson,
  Xiao, Whitehead, Berg, Lo, et~al.]{kirillov2023segment}
Alexander Kirillov, Eric Mintun, Nikhila Ravi, Hanzi Mao, Chloe Rolland, Laura
  Gustafson, Tete Xiao, Spencer Whitehead, Alexander~C Berg, Wan-Yen Lo, et~al.
\newblock Segment anything.
\newblock In \emph{Proceedings of the IEEE/CVF international conference on
  computer vision}, pp.\  4015--4026, 2023.

\bibitem[Kiser et~al.(2021)Kiser, Barman, Stieb, Fuller, and
  Giancardo]{kiser2021novel}
Kendall~J Kiser, Arko Barman, Sonja Stieb, Clifton~D Fuller, and Luca
  Giancardo.
\newblock Novel autosegmentation spatial similarity metrics capture the time
  required to correct segmentations better than traditional metrics in a
  thoracic cavity segmentation workflow.
\newblock \emph{Journal of Digital Imaging}, 34:\penalty0 541--553, 2021.

\bibitem[Kr{\"o}nke et~al.(2022)Kr{\"o}nke, Eilers, Dimova, K{\"o}hler,
  Buschner, Schweiger, Konstantinidou, Makowski, Nagarajah, Navab,
  et~al.]{kronke2022tracked}
Markus Kr{\"o}nke, Christine Eilers, Desislava Dimova, Melanie K{\"o}hler,
  Gabriel Buschner, Lilit Schweiger, Lemonia Konstantinidou, Marcus Makowski,
  James Nagarajah, Nassir Navab, et~al.
\newblock Tracked 3d ultrasound and deep neural network-based thyroid
  segmentation reduce interobserver variability in thyroid volumetry.
\newblock \emph{Plos one}, 17\penalty0 (7):\penalty0 e0268550, 2022.

\bibitem[Kuijf et~al.(2019)Kuijf, Biesbroek, De~Bresser, Heinen, Andermatt,
  Bento, Berseth, Belyaev, Cardoso, Casamitjana, et~al.]{kuijf2019standardized}
Hugo~J Kuijf, J~Matthijs Biesbroek, Jeroen De~Bresser, Rutger Heinen, Simon
  Andermatt, Mariana Bento, Matt Berseth, Mikhail Belyaev, M~Jorge Cardoso,
  Adria Casamitjana, et~al.
\newblock Standardized assessment of automatic segmentation of white matter
  hyperintensities and results of the wmh segmentation challenge.
\newblock \emph{IEEE Transactions on Medical Imaging}, 38\penalty0
  (11):\penalty0 2556--2568, 2019.

\bibitem[Ku{\c{s}} \& Aydin(2024)Ku{\c{s}} and Aydin]{MedSegBench}
Zeki Ku{\c{s}} and Musa Aydin.
\newblock Medsegbench: A comprehensive benchmark for medical image segmentation
  in diverse data modalities.
\newblock \emph{Scientific Data}, 11\penalty0 (1), November 2024.
\newblock ISSN 2052-4463.
\newblock \doi{10.1038/s41597-024-04159-2}.
\newblock URL \url{http://dx.doi.org/10.1038/s41597-024-04159-2}.

\bibitem[Leclerc et~al.(2019)Leclerc, Smistad, Pedrosa, {\O}stvik, Cervenansky,
  Espinosa, Espeland, Berg, Jodoin, Grenier, et~al.]{leclerc2019deep}
Sarah Leclerc, Erik Smistad, Joao Pedrosa, Andreas {\O}stvik, Frederic
  Cervenansky, Florian Espinosa, Torvald Espeland, Erik Andreas~Rye Berg,
  Pierre-Marc Jodoin, Thomas Grenier, et~al.
\newblock Deep learning for segmentation using an open large-scale dataset in
  2d echocardiography.
\newblock \emph{IEEE transactions on medical imaging}, 38\penalty0
  (9):\penalty0 2198--2210, 2019.

\bibitem[Li et~al.(2024{\natexlab{a}})Li, Qu, Chen, Bassi, Shi, Lai, Yu, Xue,
  Chen, Lin, et~al.]{li2024abdomenatlas}
Wenxuan Li, Chongyu Qu, Xiaoxi Chen, Pedro~RAS Bassi, Yijia Shi, Yuxiang Lai,
  Qian Yu, Huimin Xue, Yixiong Chen, Xiaorui Lin, et~al.
\newblock Abdomenatlas: A large-scale, detailed-annotated, \& multi-center
  dataset for efficient transfer learning and open algorithmic benchmarking.
\newblock \emph{Medical Image Analysis}, pp.\  103285, 2024{\natexlab{a}}.

\bibitem[Li et~al.(2024{\natexlab{b}})Li, Yuille, and Zhou]{segTransfer}
Wenxuan Li, Alan Yuille, and Zongwei Zhou.
\newblock How well do supervised models transfer to 3d image segmentation?
\newblock In \emph{The Twelfth International Conference on Learning
  Representations}, 2024{\natexlab{b}}.

\bibitem[Li et~al.(2023)Li, Fu, Gayo, Yang, Min, Saeed, Yan, Wang, Noble,
  Emberton, Clarkson, Huisman, Barratt, Prisacariu, and
  Hu]{li2023crossinstitution}
Yiwen Li, Yunguan Fu, Iani J. M.~B. Gayo, Qianye Yang, Zhe Min, Shaheer~U.
  Saeed, Wen Yan, Yipei Wang, J.~Alison Noble, Mark Emberton, Matthew~J.
  Clarkson, Henkjan Huisman, Dean~C. Barratt, Victor~A. Prisacariu, and Yipeng
  Hu.
\newblock Prototypical few-shot segmentation for cross-institution male pelvic
  structures with spatial registration.
\newblock \emph{Medical Image Analysis}, 90:\penalty0 102935, 2023.
\newblock \doi{10.1016/j.media.2023.102935}.

\bibitem[Li et~al.(2026)Li, Hu, Yang, Peng, Ye, Cao, Yuan, and
  Ma]{li2026unimedsegunifiedincontextlearning}
Yunzhou Li, Jiesi Hu, Yanwu Yang, Hanyang Peng, Chenfei Ye, Jianfeng Cao,
  Yixuan Yuan, and Ting Ma.
\newblock Unimedseg: Unified in-context learning for multi-paradigm 2d/3d
  medical image segmentation, 2026.
\newblock URL \url{https://arxiv.org/abs/2607.12896}.

\bibitem[Lin et~al.(2017)Lin, Goyal, Girshick, He, and
  Doll{\'a}r]{lin2017focal}
Tsung-Yi Lin, Priya Goyal, Ross Girshick, Kaiming He, and Piotr Doll{\'a}r.
\newblock Focal loss for dense object detection.
\newblock In \emph{Proceedings of the IEEE international conference on computer
  vision}, pp.\  2980--2988, 2017.

\bibitem[Lin et~al.(2021)Lin, Wei, Petkova, Wu, Ahmed, Zou, Wendt,
  Boulanger-Weill, Wang, Dhanyasi, et~al.]{lin2021nucmm}
Zudi Lin, Donglai Wei, Mariela~D Petkova, Yuelong Wu, Zergham Ahmed, Silin Zou,
  Nils Wendt, Jonathan Boulanger-Weill, Xueying Wang, Nagaraju Dhanyasi, et~al.
\newblock Nucmm dataset: 3d neuronal nuclei instance segmentation at sub-cubic
  millimeter scale.
\newblock In \emph{International Conference on Medical Image Computing and
  Computer-Assisted Intervention}, pp.\  164--174. Springer, 2021.

\bibitem[Litjens et~al.(2014)Litjens, Toth, Van De~Ven, Hoeks, Kerkstra,
  Van~Ginneken, Vincent, Guillard, Birbeck, Zhang,
  et~al.]{litjens2014evaluation}
Geert Litjens, Robert Toth, Wendy Van De~Ven, Caroline Hoeks, Sjoerd Kerkstra,
  Bram Van~Ginneken, Graham Vincent, Gwenael Guillard, Neil Birbeck, Jindang
  Zhang, et~al.
\newblock Evaluation of prostate segmentation algorithms for mri: the promise12
  challenge.
\newblock \emph{Medical image analysis}, 18\penalty0 (2):\penalty0 359--373,
  2014.

\bibitem[Luo et~al.(2025)Luo, Fu, Zhong, Liu, Han, Astaraki, Bendazzoli,
  Toma-Dasu, Ye, Chen, Xia, Su, Ye, He, Xing, Wang, Zhu, Yang, Fang, Wang, Lee,
  Park, Chun, Ulrich, Maier-Hein, Ndipenoch, Miron, Li, Zhang, Chen, Bai,
  Huang, An, Wang, Huang, Gu, Zhou, Zhou, Zhang, Liao, Wang, and
  Zhang]{SegRap2023}
Xiangde Luo, Jia Fu, Yunxin Zhong, Shuolin Liu, Bing Han, Mehdi Astaraki,
  Simone Bendazzoli, Iuliana Toma-Dasu, Yiwen Ye, Ziyang Chen, Yong Xia,
  Yanzhou Su, Jin Ye, Junjun He, Zhaohu Xing, Hongqiu Wang, Lei Zhu, Kaixiang
  Yang, Xin Fang, Zhiwei Wang, Chan~Woong Lee, Sang~Joon Park, Jaehee Chun,
  Constantin Ulrich, Klaus~H. Maier-Hein, Nchongmaje Ndipenoch, Alina Miron,
  Yongmin Li, Yimeng Zhang, Yu~Chen, Lu~Bai, Jinlong Huang, Chengyang An,
  Lisheng Wang, Kaiwen Huang, Yunqi Gu, Tao Zhou, Mu~Zhou, Shichuan Zhang,
  Wenjun Liao, Guotai Wang, and Shaoting Zhang.
\newblock Segrap2023: A benchmark of organs-at-risk and gross tumor volume
  segmentation for radiotherapy planning of nasopharyngeal carcinoma.
\newblock \emph{Medical Image Analysis}, 101:\penalty0 103447, 2025.

\bibitem[Ma et~al.(2021)Ma, Wang, An, Ge, Yu, Chen, Zhu, Dong, He, He, Cao,
  Zhu, Nie, and Yang]{MP-COVID-19-SegBenchmark}
Jun Ma, Yixin Wang, Xingle An, Cheng Ge, Ziqi Yu, Jianan Chen, Qiongjie Zhu,
  Guoqiang Dong, Jian He, Zhiqiang He, Tianjia Cao, Yuntao Zhu, Ziwei Nie, and
  Xiaoping Yang.
\newblock Towards data-efficient learning: A benchmark for covid-19 ct lung and
  infection segmentation.
\newblock \emph{Medical Physics}, 48\penalty0 (3):\penalty0 1197--1210, 2021.
\newblock \doi{https://doi.org/10.1002/mp.14676}.

\bibitem[Ma et~al.(2022{\natexlab{a}})Ma, Zhang, Gu, An, Wang, Ge, Wang, Zhang,
  Wang, Xu, Gou, Thaler, Payer, {\v{S}}tern, Henderson, McSweeney, Green,
  Jackson, McIntosh, Nguyen, Qayyum, Conze, Huang, Zhou, Fan, Xiong, Dong, Zhu,
  He, and Yang]{FLARE21-MIA}
Jun Ma, Yao Zhang, Song Gu, Xingle An, Zhihe Wang, Cheng Ge, Congcong Wang, Fan
  Zhang, Yu~Wang, Yinan Xu, Shuiping Gou, Franz Thaler, Christian Payer, Darko
  {\v{S}}tern, Edward~G.A. Henderson, Dónal~M. McSweeney, Andrew Green, Price
  Jackson, Lachlan McIntosh, Quoc-Cuong Nguyen, Abdul Qayyum, Pierre-Henri
  Conze, Ziyan Huang, Ziqi Zhou, Deng-Ping Fan, Huan Xiong, Guoqiang Dong,
  Qiongjie Zhu, Jian He, and Xiaoping Yang.
\newblock Fast and low-gpu-memory abdomen ct organ segmentation: The flare
  challenge.
\newblock \emph{Medical Image Analysis}, 82:\penalty0 102616,
  2022{\natexlab{a}}.

\bibitem[Ma et~al.(2022{\natexlab{b}})Ma, Zhang, Gu, Zhu, Ge, Zhang, An, Wang,
  Wang, Liu, Cao, Zhang, Liu, Wang, Li, He, and Yang]{Ma-2021-AbdomenCT-1K}
Jun Ma, Yao Zhang, Song Gu, Cheng Zhu, Cheng Ge, Yichi Zhang, Xingle An,
  Congcong Wang, Qiyuan Wang, Xin Liu, Shucheng Cao, Qi~Zhang, Shangqing Liu,
  Yunpeng Wang, Yuhui Li, Jian He, and Xiaoping Yang.
\newblock Abdomenct-1k: Is abdominal organ segmentation a solved problem?
\newblock \emph{IEEE Transactions on Pattern Analysis and Machine
  Intelligence}, 44\penalty0 (10):\penalty0 6695--6714, 2022{\natexlab{b}}.

\bibitem[Ma et~al.(2024)Ma, He, Li, Han, You, and
  Wang]{maSegmentAnythingMedical2024}
Jun Ma, Yuting He, Feifei Li, Lin Han, Chenyu You, and Bo~Wang.
\newblock Segment anything in medical images.
\newblock \emph{Nature Communications}, 15\penalty0 (1):\penalty0 654, January
  2024.
\newblock ISSN 2041-1723.
\newblock \doi{10.1038/s41467-024-44824-z}.

\bibitem[Ma et~al.(2025)Ma, Yang, Kim, Chen, Baharoon, Fallahpour, Asakereh,
  Lyu, and Wang]{ma2025medsam2segment3dmedical}
Jun Ma, Zongxin Yang, Sumin Kim, Bihui Chen, Mohammed Baharoon, Adibvafa
  Fallahpour, Reza Asakereh, Hongwei Lyu, and Bo~Wang.
\newblock Medsam2: Segment anything in 3d medical images and videos, 2025.
\newblock URL \url{https://arxiv.org/abs/2504.03600}.

\bibitem[Ma et~al.(2026)Ma, Kim, Zhou, and Wang]{BiomedSegFM}
Jun Ma, Sumin Kim, Yuyin Zhou, and Bo~Wang (eds.).
\newblock \emph{Foundation Models for {3D} Biomedical Image Segmentation},
  volume~1 of \emph{Lecture Notes in Computer Science}, 2026. Springer~Cham.
\newblock ISBN 978-3-032-23495-7.
\newblock \doi{10.1007/978-3-032-23496-4}.
\newblock eBook ISBN: 978-3-032-23496-4.

\bibitem[Marzola et~al.(2021)Marzola, Van~Alfen, Doorduin, and
  Meiburger]{marzola2021deep}
Francesco Marzola, Nens Van~Alfen, Jonne Doorduin, and Kristen~M Meiburger.
\newblock Deep learning segmentation of transverse musculoskeletal ultrasound
  images for neuromuscular disease assessment.
\newblock \emph{Computers in biology and medicine}, 135:\penalty0 104623, 2021.

\bibitem[Meku{\v{c}} et~al.(2020)Meku{\v{c}}, Bohak, Hudoklin, Kim, Romih, Kim,
  and Marolt]{ZerovnikMekuc2020}
Manca~{\v{Z}}erovnik Meku{\v{c}}, Ciril Bohak, Samo Hudoklin, Byeong~Hak Kim,
  Rok Romih, Min~Young Kim, and Matija Marolt.
\newblock Automatic segmentation of mitochondria and endolysosomes in
  volumetric electron microscopy data.
\newblock \emph{Computers in Biology and Medicine}, 119:\penalty0 103693, 2020.
\newblock ISSN 0010-4825.
\newblock \doi{https://doi.org/10.1016/j.compbiomed.2020.103693}.
\newblock URL
  \url{https://www.sciencedirect.com/science/article/pii/S0010482520300792}.

\bibitem[Menze et~al.(2014)Menze, Jakab, Bauer, Kalpathy-Cramer, Farahani,
  Kirby, Burren, Porz, Slotboom, Wiest, et~al.]{brats14}
Bjoern~H Menze, Andras Jakab, Stefan Bauer, Jayashree Kalpathy-Cramer, Keyvan
  Farahani, Justin Kirby, Yuliya Burren, Nicole Porz, Johannes Slotboom, Roland
  Wiest, et~al.
\newblock The multimodal brain tumor image segmentation benchmark (brats).
\newblock \emph{IEEE Transactions on Medical Imaging}, 34\penalty0
  (10):\penalty0 1993--2024, 2014.

\bibitem[Milletari et~al.(2016)Milletari, Navab, and Ahmadi]{softdice}
Fausto Milletari, Nassir Navab, and Seyed-Ahmad Ahmadi.
\newblock V-net: Fully convolutional neural networks for volumetric medical
  image segmentation.
\newblock In \emph{2016 fourth international conference on 3D vision (3DV)},
  pp.\  565--571. Ieee, 2016.

\bibitem[Min et~al.(2021)Min, Kang, and Cho]{min2021hypercorrelation}
Juhong Min, Dahyun Kang, and Minsu Cho.
\newblock Hypercorrelation squeeze for few-shot segmentation.
\newblock In \emph{Proceedings of the IEEE/CVF International Conference on
  Computer Vision (ICCV)}, 2021.

\bibitem[Morshid et~al.(2019)Morshid, Elsayes, Khalaf, Elmohr, Yu, Kaseb,
  Hassan, Mahvash, Wang, Hazle, and Fuentes]{HCC-TACE}
Ahmed Morshid, Khaled~M. Elsayes, Ahmed~M. Khalaf, Mohamed~M. Elmohr, Jian Yu,
  Ahmed~O. Kaseb, Mohamed Hassan, Armeen Mahvash, Zeshan Wang, John~D. Hazle,
  and David Fuentes.
\newblock A machine learning model to predict hepatocellular carcinoma response
  to transcatheter arterial chemoembolization.
\newblock \emph{Radiology: Artificial Intelligence}, 1\penalty0 (5):\penalty0
  e180021, 2019.

\bibitem[Myronenko et~al.(2023)Myronenko, Yang, He, and Xu]{myronenko2023aorta}
Andriy Myronenko, Dong Yang, Yufan He, and Daguang Xu.
\newblock Aorta segmentation from 3d ct in miccai seg. a. 2023 challenge.
\newblock In \emph{MICCAI Challenge on Segmentation of the Aorta}, pp.\
  13--18. Springer, 2023.

\bibitem[Ouyang et~al.(2022)Ouyang, Biffi, Chen, Kart, Qiu, and
  Rueckert]{9709261}
Cheng Ouyang, Carlo Biffi, Chen Chen, Turkay Kart, Huaqi Qiu, and Daniel
  Rueckert.
\newblock Self-supervised learning for few-shot medical image segmentation.
\newblock \emph{IEEE Transactions on Medical Imaging}, 41\penalty0
  (7):\penalty0 1837--1848, 2022.
\newblock \doi{10.1109/TMI.2022.3150682}.

\bibitem[Pace et~al.(2024)Pace, Contreras, Romanowicz, Ghelani, Rahaman, Zhang,
  Gao, Jubair, Yeh, Golland, et~al.]{pace2024hvsmr}
Danielle~F Pace, Hannah~TM Contreras, Jennifer Romanowicz, Shruti Ghelani, Imon
  Rahaman, Yue Zhang, Patricia Gao, Mohammad~Imrul Jubair, Tom Yeh, Polina
  Golland, et~al.
\newblock Hvsmr-2.0: A 3d cardiovascular mr dataset for whole-heart
  segmentation in congenital heart disease.
\newblock \emph{Scientific Data}, 11\penalty0 (1):\penalty0 721, 2024.

\bibitem[Petit et~al.(2021)Petit, Thome, Rambour, Themyr, Collins, and
  Soler]{Petit21}
Olivier Petit, Nicolas Thome, Clement Rambour, Loic Themyr, Toby Collins, and
  Luc Soler.
\newblock U-net transformer: Self and cross attention for medical image
  segmentation.
\newblock In \emph{International Workshop on Machine Learning in Medical
  Imaging}, pp.\  267--276. Springer, 2021.

\bibitem[Podobnik et~al.(2023)Podobnik, Strojan, Peterlin, Ibragimov, and
  Vrtovec]{podobnik2023han}
Ga{\v{s}}per Podobnik, Primo{\v{z}} Strojan, Primo{\v{z}} Peterlin, Bulat
  Ibragimov, and Toma{\v{z}} Vrtovec.
\newblock Han-seg: The head and neck organ-at-risk ct and mr segmentation
  dataset.
\newblock \emph{Medical physics}, 50\penalty0 (3):\penalty0 1917--1927, 2023.

\bibitem[Qin et~al.(2019)Qin, Chen, Zheng, Gu, Shen, Yang, Huang, Zhu, and
  Yang]{qin2019airwaynet}
Yulei Qin, Mingjian Chen, Hao Zheng, Yun Gu, Mali Shen, Jie Yang, Xiaolin
  Huang, Yue-Min Zhu, and Guang-Zhong Yang.
\newblock Airwaynet: a voxel-connectivity aware approach for accurate airway
  segmentation using convolutional neural networks.
\newblock In \emph{International conference on medical image computing and
  computer-assisted intervention}, pp.\  212--220. Springer, 2019.

\bibitem[Rahman et~al.(2021)Rahman, Khandakar, Qiblawey, Tahir, Kiranyaz,
  Kashem, Islam, Al~Maadeed, Zughaier, Khan, et~al.]{rahman2021exploring}
Tawsifur Rahman, Amith Khandakar, Yazan Qiblawey, Anas Tahir, Serkan Kiranyaz,
  Saad Bin~Abul Kashem, Mohammad~Tariqul Islam, Somaya Al~Maadeed, Susu~M
  Zughaier, Muhammad~Salman Khan, et~al.
\newblock Exploring the effect of image enhancement techniques on covid-19
  detection using chest x-ray images.
\newblock \emph{Computers in biology and medicine}, 132:\penalty0 104319, 2021.

\bibitem[Rakic et~al.(2024)Rakic, Wong, Ortiz, Cimini, Guttag, and
  Dalca]{Rakic_2024_CVPR}
Marianne Rakic, Hallee~E. Wong, Jose Javier~Gonzalez Ortiz, Beth~A. Cimini,
  John~V. Guttag, and Adrian~V. Dalca.
\newblock Tyche: Stochastic in-context learning for medical image segmentation.
\newblock In \emph{Proceedings of the IEEE/CVF Conference on Computer Vision
  and Pattern Recognition (CVPR)}, pp.\  11159--11173, June 2024.

\bibitem[Rokuss et~al.(2026)Rokuss, Langenberg, Kirchhoff, Isensee, Hamm,
  Ulrich, Regnery, Bauer, Katsigiannopulos, Norajitra, and
  Maier-Hein]{rokuss2026voxtell}
Maximilian Rokuss, Moritz Langenberg, Yannick Kirchhoff, Fabian Isensee,
  Benjamin Hamm, Constantin Ulrich, Sebastian Regnery, Lukas Bauer, Efthimios
  Katsigiannopulos, Tobias Norajitra, and Klaus Maier-Hein.
\newblock Voxtell: Free-text promptable universal 3d medical image
  segmentation.
\newblock In \emph{Proceedings of the IEEE/CVF Conference on Computer Vision
  and Pattern Recognition}, pp.\  37538--37557, 2026.

\bibitem[Ronneberger et~al.(2015)Ronneberger, Fischer, and
  Brox]{ronneberger2015u}
Olaf Ronneberger, Philipp Fischer, and Thomas Brox.
\newblock U-net: Convolutional networks for biomedical image segmentation.
\newblock In \emph{International Conference on Medical image computing and
  computer-assisted intervention}, pp.\  234--241. Springer, 2015.

\bibitem[Roth et~al.(2014)Roth, Lu, Seff, Cherry, Hoffman, Wang, Liu, Turkbey,
  and Summers]{CTLymphNodes}
Holger~R Roth, Le~Lu, Ari Seff, Kevin~M Cherry, Joanne Hoffman, Shijun Wang,
  Jiamin Liu, Evrim Turkbey, and Ronald~M Summers.
\newblock A new 2.5 d representation for lymph node detection using random sets
  of deep convolutional neural network observations.
\newblock In \emph{Medical Image Computing and Computer-Assisted
  Intervention--MICCAI 2014: 17th International Conference, Boston, MA, USA,
  September 14-18, 2014, Proceedings, Part I 17}, pp.\  520--527, 2014.

\bibitem[Roth et~al.(2022)Roth, Xu, Tor-D{\'\i}ez, Jacob, Zember, Molto, Li,
  Xu, Turkbey, Turkbey, et~al.]{roth2022rapid}
Holger~R Roth, Ziyue Xu, Carlos Tor-D{\'\i}ez, Ramon~Sanchez Jacob, Jonathan
  Zember, Jose Molto, Wenqi Li, Sheng Xu, Baris Turkbey, Evrim Turkbey, et~al.
\newblock Rapid artificial intelligence solutions in a pandemic - the
  covid-19-20 lung ct lesion segmentation challenge.
\newblock \emph{Medical Image Analysis}, 82:\penalty0 102605, 2022.

\bibitem[Sim{\'e}oni et~al.(2025)Sim{\'e}oni, Vo, Seitzer, Baldassarre, Oquab,
  Jose, Khalidov, Szafraniec, Yi, Ramamonjisoa, et~al.]{simeoni2025dinov3}
Oriane Sim{\'e}oni, Huy~V Vo, Maximilian Seitzer, Federico Baldassarre, Maxime
  Oquab, Cijo Jose, Vasil Khalidov, Marc Szafraniec, Seungeun Yi, Micha{\"e}l
  Ramamonjisoa, et~al.
\newblock Dinov3.
\newblock \emph{arXiv preprint arXiv:2508.10104}, 2025.

\bibitem[Simpson et~al.(2010)Simpson, Antonelli, Bakas, Bilello, Farahani,
  Van~Ginneken, Kopp-Schneider, Landman, Litjens, Menze,
  et~al.]{simpson2019large}
Amber~L Simpson, Michela Antonelli, Spyridon Bakas, Michel Bilello, Keyvan
  Farahani, Bram Van~Ginneken, Annette Kopp-Schneider, Bennett~A Landman, Geert
  Litjens, Bjoern Menze, et~al.
\newblock A large annotated medical image dataset for the development and
  evaluation of segmentation algorithms.
\newblock \emph{arXiv preprint arXiv:1902.09063}, 2010.

\bibitem[Staal et~al.(2004)Staal, Abr{\`a}moff, Niemeijer, Viergever, and
  Van~Ginneken]{staal2004ridge}
Joes Staal, Michael~D Abr{\`a}moff, Meindert Niemeijer, Max~A Viergever, and
  Bram Van~Ginneken.
\newblock Ridge-based vessel segmentation in color images of the retina.
\newblock \emph{IEEE transactions on medical imaging}, 23\penalty0
  (4):\penalty0 501--509, 2004.

\bibitem[St{\o}verud et~al.(2024)St{\o}verud, Bouget, Pedersen, Leira,
  Amundsen, Lang{\o}, and Hofstad]{stoverud2024aeropath}
Karen-Helene St{\o}verud, David Bouget, Andre Pedersen, H{\aa}kon~Olav Leira,
  Tore Amundsen, Thomas Lang{\o}, and Erlend~Fagertun Hofstad.
\newblock Aeropath: An airway segmentation benchmark dataset with challenging
  pathology and baseline method.
\newblock \emph{Plos one}, 19\penalty0 (10):\penalty0 e0311416, 2024.

\bibitem[Sun et~al.(2026)Sun, Ren, and Zhang]{sun2026trainingfreeCD}
Sujun Sun, Mingwu Ren, and Haofeng Zhang.
\newblock Training-free cross-domain few-shot segmentation via robust semantic
  representation and matching.
\newblock \emph{arXiv preprint arXiv:2606.24297}, 2026.

\bibitem[Svoboda et~al.(2009)Svoboda, Kozubek, and
  Stejskal]{svoboda2009generation}
David Svoboda, Michal Kozubek, and Stanislav Stejskal.
\newblock Generation of digital phantoms of cell nuclei and simulation of image
  formation in 3d image cytometry.
\newblock \emph{Cytometry Part A: The Journal of the International Society for
  Advancement of Cytometry}, 75\penalty0 (6):\penalty0 494--509, 2009.

\bibitem[Todorov et~al.(2020)Todorov, Paetzold, Schoppe, Tetteh, Shit, Efremov,
  Todorov-V{\""o}lgyi, D{\""u}ring, Dichgans, Piraud, et~al.]{SELMA3D-2}
Mihail~Ivilinov Todorov, Johannes~Christian Paetzold, Oliver Schoppe, Giles
  Tetteh, Suprosanna Shit, Velizar Efremov, Katalin Todorov-V{\""o}lgyi, Marco
  D{\""u}ring, Martin Dichgans, Marie Piraud, et~al.
\newblock Machine learning analysis of whole mouse brain vasculature.
\newblock \emph{Nature methods}, 17\penalty0 (4):\penalty0 442--449, 2020.

\bibitem[van~der Graaf et~al.(2024)van~der Graaf, van Hooff, Buckens, Rutten,
  van Susante, Kroeze, de~Kleuver, van Ginneken, and Lessmann]{spider}
Jasper~W van~der Graaf, Miranda~L van Hooff, Constantinus~FM Buckens, Matthieu
  Rutten, Job~LC van Susante, Robert~Jan Kroeze, Marinus de~Kleuver, Bram van
  Ginneken, and Nikolas Lessmann.
\newblock Lumbar spine segmentation in mr images: a dataset and a public
  benchmark.
\newblock \emph{Scientific Data}, 11\penalty0 (1):\penalty0 264, 2024.

\bibitem[Van~Ginneken et~al.(2006)Van~Ginneken, Stegmann, and
  Loog]{van2006segmentation}
Bram Van~Ginneken, Mikkel~B Stegmann, and Marco Loog.
\newblock Segmentation of anatomical structures in chest radiographs using
  supervised methods: a comparative study on a public database.
\newblock \emph{Medical image analysis}, 10\penalty0 (1):\penalty0 19--40,
  2006.

\bibitem[Vitale et~al.(2020)Vitale, Orlando, Iarussi, and
  Larrabide]{vitale2020improving}
Santiago Vitale, Jos{\'e}~Ignacio Orlando, Emmanuel Iarussi, and Ignacio
  Larrabide.
\newblock Improving realism in patient-specific abdominal ultrasound simulation
  using cyclegans.
\newblock \emph{International journal of computer assisted radiology and
  surgery}, 15\penalty0 (2):\penalty0 183--192, 2020.

\bibitem[Wahid et~al.(2024)Wahid, Dede, Naser, and Fuller]{HNTSMRG}
Kareem Wahid, Cem Dede, Mohamed Naser, and Clifton Fuller.
\newblock Training dataset for hntsmrg 2024 challenge, 2024.
\newblock URL \url{https://doi.org/10.5281/zenodo.11199559}.

\bibitem[Wang et~al.(2019)Wang, Liew, Zou, Zhou, and Feng]{Wang_2019_ICCV}
Kaixin Wang, Jun~Hao Liew, Yingtian Zou, Daquan Zhou, and Jiashi Feng.
\newblock Panet: Few-shot image semantic segmentation with prototype alignment.
\newblock In \emph{The IEEE International Conference on Computer Vision
  (ICCV)}, October 2019.

\bibitem[Wang et~al.(2023)Wang, Zhang, Cao, Wang, Shen, and
  Huang]{wang2023seggptsegmentingcontext}
Xinlong Wang, Xiaosong Zhang, Yue Cao, Wen Wang, Chunhua Shen, and Tiejun
  Huang.
\newblock Seggpt: Towards segmenting everything in context.
\newblock In \emph{2023 IEEE/CVF International Conference on Computer Vision
  (ICCV)}, pp.\  1130--1140. IEEE, 2023.

\bibitem[Wasserthal et~al.(2023)Wasserthal, Breit, Meyer, Pradella, Hinck,
  Sauter, Heye, Boll, Cyriac, Yang, et~al.]{wasserthal2023totalsegmentator}
Jakob Wasserthal, Hanns-Christian Breit, Manfred~T Meyer, Maurice Pradella,
  Daniel Hinck, Alexander~W Sauter, Tobias Heye, Daniel~T Boll, Joshy Cyriac,
  Shan Yang, et~al.
\newblock Totalsegmentator: robust segmentation of 104 anatomic structures in
  ct images.
\newblock \emph{Radiology: Artificial Intelligence}, 5\penalty0 (5), 2023.

\bibitem[Wei et~al.(2021)Wei, Lee, Li, Lu, Bae, Liu, Zhang, dos Santos, Lin,
  Uram, et~al.]{wei2021axonem}
Donglai Wei, Kisuk Lee, Hanyu Li, Ran Lu, J~Alexander Bae, Zequan Liu, Lifu
  Zhang, M{\'a}rcia dos Santos, Zudi Lin, Thomas Uram, et~al.
\newblock Axonem dataset: 3d axon instance segmentation of brain cortical
  regions.
\newblock In \emph{Medical Image Computing and Computer Assisted
  Intervention--MICCAI 2021: 24th International Conference, Strasbourg, France,
  September 27--October 1, 2021, Proceedings, Part I 24}, pp.\  175--185.
  Springer, 2021.

\bibitem[Wong et~al.(2024)Wong, Rakic, Guttag, and
  Dalca]{wongScribblePrompt2024}
Hallee~E. Wong, Marianne Rakic, John Guttag, and Adrian~V. Dalca.
\newblock Scribbleprompt: Fast and flexible interactive segmentation for any
  biomedical image.
\newblock \emph{European Conference on Computer Vision (ECCV)}, 2024.

\bibitem[Wong et~al.(2025)Wong, Ortiz, Guttag, and Dalca]{wong2025multiverseg}
Hallee~E. Wong, Jose Javier~Gonzalez Ortiz, John Guttag, and Adrian~V. Dalca.
\newblock Multiverseg: Scalable interactive segmentation of biomedical imaging
  datasets with in-context guidance.
\newblock \emph{International Conference on Computer Vision}, 2025.

\bibitem[Wu \& Xu(2024)Wu and Xu]{wuOnePromptSegmentAll2024}
Junde Wu and Min Xu.
\newblock One-{{Prompt}} to {{Segment All Medical Images}}.
\newblock In \emph{Proceedings of the {{IEEE}}/{{CVF Conference}} on {{Computer
  Vision}} and {{Pattern Recognition}}}, pp.\  11302--11312, 2024.

\bibitem[Yang et~al.(2018)Yang, Veeraraghavan, Armato~III, Farahani, Kirby,
  Kalpathy-Kramer, van Elmpt, Dekker, Han, Feng, et~al.]{LCTSC}
Jinzhong Yang, Harini Veeraraghavan, Samuel~G Armato~III, Keyvan Farahani,
  Justin~S Kirby, Jayashree Kalpathy-Kramer, Wouter van Elmpt, Andre Dekker,
  Xiao Han, Xue Feng, et~al.
\newblock Autosegmentation for thoracic radiation treatment planning: a grand
  challenge at aapm 2017.
\newblock \emph{Medical physics}, 45\penalty0 (10):\penalty0 4568--4581, 2018.

\bibitem[Yang et~al.(2025)Yang, Musio, Ma, Juchler, Paetzold, Al-Maskari,
  H{\"o}her, Li, Hamamci, Sekuboyina, et~al.]{topcowchallenge}
Kaiyuan Yang, Fabio Musio, Yihui Ma, Norman Juchler, Johannes~C Paetzold, Rami
  Al-Maskari, Luciano H{\"o}her, Hongwei~Bran Li, Ibrahim~Ethem Hamamci, Anjany
  Sekuboyina, et~al.
\newblock Benchmarking the cow with the topcow challenge: Topology-aware
  anatomical segmentation of the circle of willis for cta and mra.
\newblock \emph{ArXiv}, pp.\  arXiv--2312, 2025.

\bibitem[Yu et~al.(2022)Yu, Zheng, Zhang, Zhang, Sun, and Yang]{yu2022break}
Weihao Yu, Hao Zheng, Minghui Zhang, Hanxiao Zhang, Jiayuan Sun, and Jie Yang.
\newblock Break: Bronchi reconstruction by geodesic transformation and skeleton
  embedding.
\newblock In \emph{2022 IEEE 19th International Symposium on Biomedical Imaging
  (ISBI)}, pp.\  1--5, 2022.

\bibitem[Zhang et~al.(2023)Zhang, Wu, Zhang, Qin, Zheng, Tang, Arnold, Pei, Yu,
  Nan, et~al.]{zhang2023multi}
Minghui Zhang, Yangqian Wu, Hanxiao Zhang, Yulei Qin, Hao Zheng, Wen Tang,
  Corey Arnold, Chenhao Pei, Pengxin Yu, Yang Nan, et~al.
\newblock Multi-site, multi-domain airway tree modeling.
\newblock \emph{Medical Image Analysis}, 90:\penalty0 102957, 2023.

\bibitem[Zhang et~al.(2025)Zhang, Yu, Zhu, Aly, Gao, Gu, and
  Xue]{zhang2025atlassegfm}
Ziyu Zhang, Yi~Yu, Simeng Zhu, Ahmed Aly, Yunhe Gao, Ning Gu, and Yuan Xue.
\newblock Atlas is your perfect context: One-shot customization for
  generalizable foundational medical image segmentation.
\newblock \emph{arXiv preprint arXiv:2512.18176}, 2025.

\bibitem[Zhao et~al.(2020)Zhao, Todorov, Cai, Rami, Steinke, Kemter, Mai, Rong,
  Warmer, Stanic, et~al.]{SELMA3D-3}
Shan Zhao, Mihail~Ivilinov Todorov, Ruiyao Cai, AI-Maskari Rami, Hanno Steinke,
  Elisabeth Kemter, Hongcheng Mai, Zhouyi Rong, Martin Warmer, Karen Stanic,
  et~al.
\newblock Cellular and molecular probing of intact human organs.
\newblock \emph{Cell}, 180\penalty0 (4):\penalty0 796--812, 2020.

\bibitem[Zhao et~al.(2025)Zhao, Zhang, Wu, Zhang, Zhou, Zhang, Wang, and
  Xie]{SAT2025}
Ziheng Zhao, Yao Zhang, Chaoyi Wu, Xiaoman Zhang, Xiao Zhou, Ya~Zhang, Yanfeng
  Wang, and Weidi Xie.
\newblock Large-vocabulary segmentation for medical images with text prompts.
\newblock \emph{npj Digital Medicine}, 8\penalty0 (1):\penalty0 566, 2025.
\newblock ISSN 2398-6352.
\newblock \doi{10.1038/s41746-025-01964-w}.
\newblock URL \url{https://www.nature.com/articles/s41746-025-01964-w}.

\bibitem[Zheng et~al.(2021)Zheng, Qin, Gu, Xie, Yang, Sun, and
  Yang]{zheng2021alleviating}
Hao Zheng, Yulei Qin, Yun Gu, Fangfang Xie, Jie Yang, Jiayuan Sun, and
  Guang-Zhong Yang.
\newblock Alleviating class-wise gradient imbalance for pulmonary airway
  segmentation.
\newblock \emph{IEEE transactions on medical imaging}, 40\penalty0
  (9):\penalty0 2452--2462, 2021.

\bibitem[Zheng et~al.(2023)Zheng, Peng, Hou, Lyu, Wang, Mi, Qiao, Wan, and
  Yu]{zheng2023nis3d}
Wei Zheng, Cheng Peng, Zeyuan Hou, Boyu Lyu, Mengfan Wang, Xuelong Mi, Shuoxuan
  Qiao, Yinan Wan, and Guoqiang Yu.
\newblock Nis3d: A completely annotated benchmark for dense 3d nuclei image
  segmentation.
\newblock \emph{Advances in Neural Information Processing Systems},
  36:\penalty0 4741--4752, 2023.

\bibitem[Zheng et~al.(2018)Zheng, Wang, Wang, and Liu]{Zheng2018}
Xin Zheng, Yong Wang, Guoyou Wang, and Jianguo Liu.
\newblock Fast and robust segmentation of white blood cell images by
  self-supervised learning.
\newblock \emph{Micron}, 107:\penalty0 55--71, 2018.
\newblock \doi{https://doi.org/10.1016/j.micron.2018.01.010}.
\newblock URL
  \url{https://www.sciencedirect.com/science/article/pii/S0968432817303037}.

\bibitem[Zhong et~al.(2025)Zhong, Huang, Feng, Lin, Wang, Lu, Cao, Li, and
  Huang]{zhong2025comprehensive}
Zhangnan Zhong, Li~Huang, Shi-Ting Feng, Haiwei Lin, Xinyue Wang, Baolan Lu,
  Kangyang Cao, Xuehua Li, and Bingsheng Huang.
\newblock A comprehensive dataset of magnetic resonance enterography images
  with intestinal segment annotations.
\newblock \emph{Scientific Data}, 12\penalty0 (1):\penalty0 425, 2025.

\bibitem[Zhou et~al.(2025)Zhou, Zhou, Xi, Liu, Peng, Carlson, and
  Tu]{zhou2025efsmedseg}
Yanjie Zhou, Feng Zhou, Fengjun Xi, Yong Liu, Yun Peng, David~E. Carlson, and
  Liyun Tu.
\newblock Efficient few-shot medical image segmentation via self-supervised
  variational autoencoder.
\newblock \emph{Medical Image Analysis}, 104:\penalty0 103637, 2025.
\newblock \doi{10.1016/j.media.2025.103637}.

\end{thebibliography}
\end{document}